\pdfoutput=1
\documentclass[11pt]{article}

\usepackage[utf8]{inputenc}
\usepackage[T1]{fontenc}
\usepackage[margin=0.95in]{geometry}
\usepackage{amsmath,amssymb,amsfonts,mathtools}
\usepackage{booktabs}
\usepackage{multirow}
\usepackage{array}
\usepackage{graphicx}
\usepackage{comment}
\usepackage[dvipsnames]{xcolor}
\usepackage{enumitem}
\usepackage{hyperref}
\usepackage{xurl}
\usepackage{adjustbox}
\usepackage{pgfplots}
\usepackage{pifont}
\pgfplotsset{compat=1.17}
\usepgfplotslibrary{groupplots}
\usepackage{placeins}

\graphicspath{{figures/}}

\hypersetup{
    colorlinks=true,
    linkcolor=blue!60!black,
    citecolor=blue!60!black,
    urlcolor=blue!60!black
}

\newif\ifshowedits
\newif\ifshowcomments
\newif\ifanonymous

\showeditsfalse
\showcommentsfalse
\anonymousfalse

\ifshowcomments
  \usepackage[colorinlistoftodos, textsize=footnotesize]{todonotes}
\else
  \usepackage[disable]{todonotes}
\fi

\ifshowedits
  
\else
  
\fi

\definecolor{Amber}{HTML}{FFBF00}

\makeatletter
\newcommand{\authorbreak}{%
  \end{tabular}\par\vspace{1.1em}\begin{tabular}[t]{c}%
}
\makeatother

\title{\textbf{Self-Critic Reinforcement Learning:\\Learning to Critique Transfers to Generation}}
\ifanonymous
\hypersetup{
  pdftitle={Self-Critic Reinforcement Learning: Learning to Critique Transfers to Generation},
  pdfauthor={Anonymous Authors}
}
\author{
  \textbf{Anonymous Authors} \\[4pt]
  Paper under double-blind review
}
\else
\hypersetup{
  pdftitle={Self-Critic Reinforcement Learning: Learning to Critique Transfers to Generation},
  pdfauthor={Jun Qin, Moustafa Alzantot, Zhen Lin, Chu-Cheng Lin, Yunting Song}
}
\author{
  \textbf{Jun Qin}\thanks{Corresponding author: \texttt{junqin@google.com}.} \\
  Google \\
  Mountain View, CA 94043 \\
  \texttt{junqin@google.com}
  \and
  \textbf{Moustafa Alzantot} \\
  Google \\
  Mountain View, CA 94043 \\
  \texttt{mfarid@google.com}
  \and
  \textbf{Zhen Lin} \\
  Google \\
  Mountain View, CA 94043 \\
  \texttt{zhenphdmit@google.com}
  \authorbreak
  \textbf{Chu-Cheng Lin} \\
  Google \\
  Mountain View, CA 94043 \\
  \texttt{kitsing@google.com}
  \and
  \textbf{Yunting Song} \\
  Google \\
  Mountain View, CA 94043 \\
  \texttt{ytsong@google.com}
}
\fi
\date{December 2026}

\begin{document}

\maketitle

\begin{abstract}
Post-training for large language models (LLMs) usually relies on external supervision signals from stronger teacher models, reward models, or output verifiers.
In this paper, we ask whether a single model $\pi_\theta$ can drive its own improvement by judging the quality of its own output against a set of well-defined rubrics. We introduce \emph{Self-Critic Reinforcement Learning} (Self-Critic RL), an online framework that trains $\pi_\theta$ on structured rubric critiques, either in critic-only mode (zero gradient on answers) or jointly with on-policy answer generation. We observe that training the model on the critic task alone directly translates into single-pass quality improvement at serving time.
While online critiques require more training compute than offline Direct Preference Optimization (DPO) or outcome-only Group Relative Policy Optimization (GRPO), serving runs a single standard critic-free forward pass.
On competition mathematics, label-free critic-only grading of original versus automatically corrupted self-solutions raises Qwen3-1.7B accuracy on AIME 2024--2026 from 41.3\% to 47.2\% without reference answers or answer-token gradients, whereas ground-truth GRPO yields no gain. These transferred gains hold on held-out AIME 2024+2025, HMMT~2025, and post-release Math Prize for Girls problems alongside deeper self-verification (with cross-model checks on Gemma-4-E2B-it and Qwen3-4B in the appendix).
On open-ended preference alignment (HelpSteer2), critic-only rubric grading matches DPO's final-checkpoint length-controlled quality in domain and matches DPO overall out of domain on MT-Bench while outperforming it on MT-Bench Coding. It uses 15--17\% fewer serving tokens than DPO on Qwen3-1.7B and writes 10.3--11.5\% shorter visible answers on Gemma-4-E2B-it, though DPO retains an edge on out-of-domain benchmarks AlpacaEval~2.0 and MuSiQue exact match.
On multi-hop question answering (MuSiQue, Qwen3-4B-Thinking-2507), label-free critic-only grading matches supervised GRPO on short contexts without gold labels. Full-context joint Self-Critic RL matches GRPO in domain with fuller visible explanations and outperforms it out of domain across MT-Bench, AlpacaEval~2.0, and HelpSteer2. Across the benchmarks, it raises pooled win rate by $1.8$~pp and cuts serving tokens by 3.4--5.6\% overall and 11.7--14.4\% on MT-Bench.
Paired error analyses show that these serving-time savings come from rubric critique pruning unproductive reasoning loops and cap-truncations without sacrificing answer quality.
\end{abstract}

\tableofcontents
\newpage

\section{Introduction}
\label{sec:intro}

\begin{figure}[tbp]
  \centering
  \includegraphics[width=\textwidth]{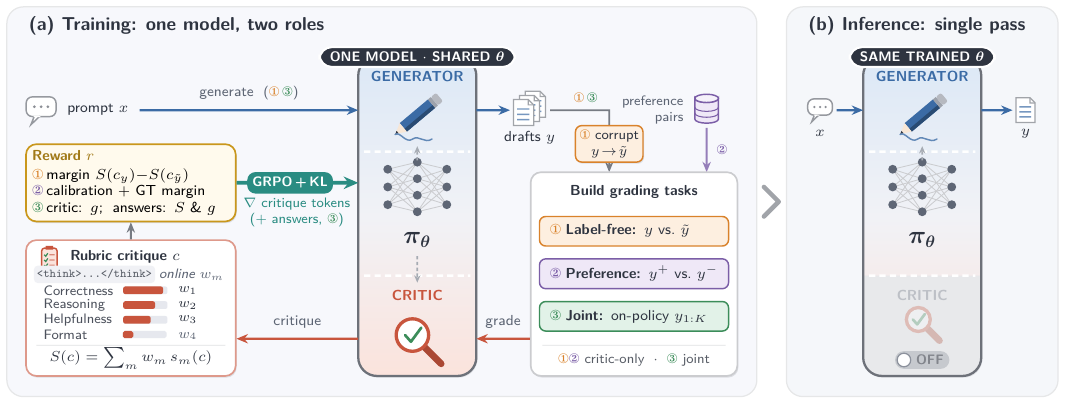}
  \caption{\textbf{Overview of Self-Critic RL.}
  \textbf{(a)} A single policy $\pi_\theta$ with shared weights $\theta$ acts as both
  \emph{generator} and \emph{rubric critic}, trained with GRPO and a KL penalty under
  three grading modes: \ding{172} label-free grading of a self-draft $y$ and an
  auto-corrupted copy $\tilde y$; \ding{173} human preference pairs $(y^{+}, y^{-})$
  with no answer rollouts; and \ding{174} joint on-policy generation with an
  exact-match verifier $g$. Modes \ding{172}--\ding{173} update only critique tokens;
  mode \ding{174} also updates answer tokens. Each critique scores rubrics $s_m(c)$,
  which are combined with online-learned weights $w_m$ that prioritize substantive criteria
  over surface cues such as formatting.
  \textbf{(b)} At inference, the critic is disabled and the trained $\pi_\theta$
  runs a single standard pass.}
  \label{fig:overview}
\end{figure}
Post-training reasoning reinforcement learning (RL) and alignment have become the primary drivers of capability gains in modern large language models (LLMs)~\cite{shao2024deepseekmath,deepseek2025r1,qwen3,ouyang2022training,rafailov2023direct}. Yet current post-training methods rely on separate paradigms that keep evaluation outside the generator. 

On reasoning tasks, outcome-supervised Verifiable RL (e.g., GRPO / RLVR)~\cite{shao2024deepseekmath,deepseek2025r1,jin2025searchr1} normalizes programmatic pass/fail rewards across $K$ rollouts per prompt. While effective when gold labels are clean and pass rates are well-calibrated, outcome-only GRPO suffers from several practical limitations: it requires ground-truth reference answers, gives zero gradient when all $K$ rollouts fail or succeed identically, cannot distinguish a near-correct proof with one slip from a hallucinated derivation, and can overfit to terse task formatting at the expense of out-of-domain (OOD) instruction following. On open-ended tasks, offline preference optimization (e.g., DPO, IPO, SimPO)~\cite{rafailov2023direct,azar2024general,meng2024simpo} avoids training a separate reward model. However, these methods distribute likelihood shifts across entire token sequences without diagnosing why one response beats another. They provide no interpretable critique at inference time and are vulnerable to length bias and inflated reasoning traces over multi-epoch training~\cite{singhal2023long,park2024disentangling}. Moreover, they cannot be applied directly to single-rollout verifiable tasks without pre-constructed preference pairs.

Generative Reward Models (GenRMs)~\cite{zhang2024generative,ankner2024critique,mahan2024generative} address explicit evaluation by training LLMs to emit chain-of-thought (CoT) critiques and rubric scores prior to a scalar verdict, which substantially improves reward-model accuracy. Yet standalone GenRMs treat the critic as an external judge rather than exploiting the shared representation space between auditing solutions and generating solutions.

Most closely related to our shared-parameter setting is the emerging paradigm of \emph{on-policy self-distillation}. Building on on-policy distillation from an external teacher (GKD)~\cite{agarwal2024onpolicy}, these methods use a single model $\pi_\theta$ as both student and self-teacher, minimizing per-token divergence on the student's own rollouts against a teacher view of $\pi_\theta$ conditioned on privileged context---such as verified reference solutions (OPSD)~\cite{zhao2026opsd}, expert demonstrations (SDFT)~\cite{shenfeld2026sdft}, environment feedback or successful rollouts (SDPO)~\cite{hubotter2026sdpo}, or in-context prompts and experiential traces (OPCD)~\cite{ye2026opcd}. Recent label-free variants similarly condition the self-teacher on conciseness instructions to compress reasoning traces (CRISP)~\cite{sang2026crisp} or on majority-voted self-consistency pseudo-solutions (U-OPSD)~\cite{li2026uopsd}. Although on-policy self-distillation converts privileged context into dense token-level supervision without an external teacher, every variant still optimizes \emph{answer tokens directly} via distribution matching and---outside prompt-conditioned compression or majority voting---still relies on reference solutions, demonstrations, or environment feedback. None trains the policy to produce explicit rubric-based critiques, nor tests whether optimizing verification skill alone (with zero gradient on answer tokens) transfers into stronger single-pass reasoning and more token-efficient generation.

In this paper, we ask whether training a single shared-parameter model $\pi_\theta$ via online RL to critique responses against explicit rubrics transfers directly into stronger problem solving and generation, even when answer tokens receive zero gradient.
To answer this question, we develop \textbf{Self-Critic Reinforcement Learning (Self-Critic RL)} (Figure~\ref{fig:overview}), a unified framework built on \texttt{verl}~\cite{sheng2024hybridflow}, and evaluate it across three domains summarized in Table~\ref{tab:three_domains_overview}: competition mathematics (AIME and Math Prize for Girls), open-ended preference alignment (HelpSteer2~\cite{wang2024helpsteer2,wang2024helpsteer2pref}), and multi-hop grounded QA (MuSiQue~\cite{trivedi2022musique}).

\paragraph{Evaluation axes and compute accounting.} We evaluate Self-Critic RL along two axes: label-free reasoning accuracy, and serving-time token efficiency on open-ended alignment and OOD instruction following. First, on verifiable reasoning tasks, standard RLVR requires verified reference answers~\cite{shao2024deepseekmath,deepseek2025r1}, so we test how much accuracy Self-Critic RL gains without ground-truth labels. Second, on open-ended alignment and OOD instruction following, serving cost and latency grow linearly with generated tokens per response, most of which reasoning models spend inside internal thinking traces~\cite{chen2024overthinking,sui2025stop}. Because Self-Critic RL disables all critic paths at test time and runs a single standard forward pass, reductions in generated tokens translate directly into inference-time savings. During training, however, online Self-Critic RL requires more compute than offline DPO or outcome-only GRPO. Specifically, training takes roughly $\sim$2.3--2.4$\times$ the wall-clock per step of GRPO on Math, $\sim$55--65$\times$ the wall-clock of DPO on HelpSteer2, and $2$--$3\times$ the rollouts per step of GRPO on MuSiQue. Alongside accuracy and quality, we report explicit training costs and every negative or mixed finding in Sections~\ref{sec:rollouts}--\ref{sec:discussion} and Appendix~\ref{app:math_budget}.

\paragraph{Contributions.} Our primary technical and empirical contributions are:

\begin{enumerate}
\item \textbf{Shared-Parameter Self-Critic RL Paradigm (Section~\ref{sec:methodology}):} We introduce an online RL framework that trains the answering model itself to critique responses against explicit rubrics, supporting both a critic-only mode with zero gradient on answers and a joint generator-and-critic mode. Disabling all critic paths at serving time isolates how verification skill transfers to single-pass generation purely through shared weights and reasoning.
    \item \textbf{Rubric Design and Stabilization Principles (Sections~\ref{sec:rubrics}--\ref{sec:weight_estimation}, \ref{sec:discussion}):} Across all three domains, shared-parameter self-critique breaks under two recurring failure modes. First, easy-to-score formatting or process rubrics hijack the grading reward, inflating scores on wrong answers or over-compressing responses. We resolve this with substantive rubrics, grounded multi-hop checklists, and prior-anchored online rubric weighting, including our Composite Single-Side preference metric. Second, training suffers from within-role variance collapse, truncation gaming, and approval-rate drift. In joint training, truncation penalties and class-balanced critic advantages stabilize learning without an external gold verifier buffer.
    \item \textbf{Label-Free Reasoning Transfer and Its Boundary (Sections~\ref{sec:exp_math}, \ref{sec:musique_short}):} On competition math, zero-label critic-only training grades clean versus corrupted copies of the model's own drafts and raises Qwen3-1.7B AIME 2024--2026 accuracy from 41.3\% to 47.2\% ($+5.86$~pp over ground-truth GRPO), whereas GRPO and format or length controls stall. These gains carry over to held-out AIME 2024+2025, HMMT~2025, and post-release Math Prize for Girls problems, and the same label-free setup matches supervised GRPO on short-context MuSiQue with Qwen3-4B-Thinking-2507. Cross-model checks on Gemma-4-E2B-it~\cite{gemma4} show that math gains require verification headroom.
    \item \textbf{Serving-Time Token Efficiency and Cost Trade-Offs (Sections~\ref{sec:exp_helpsteer}, \ref{sec:musique_8k}--\ref{sec:musique_ood}):} Without continuous length penalties, explicit rubric critique cuts Qwen3-1.7B serving tokens by 15--17\% over DPO on HelpSteer2 at matched MT-Bench quality and stronger MT-Bench Coding. On full-context MuSiQue, joint training outperforms GRPO out of domain by 1.8 points in pooled win rate and cuts serving tokens by 3.4--5.6\% overall and 11.7--14.4\% on MT-Bench. Probing and paired error analyses show these savings come from pruning unproductive reasoning loops rather than visible explanations. We also report training compute, the KL frontier, and where DPO or Gemma-4 diverges.

\end{enumerate}

\section{Literature Review}
\label{sec:related_work}

\paragraph{Reinforcement Learning with Verifiable Rewards (RLVR) and GRPO.}
For domains with programmatic verifiers, DeepSeekMath introduced Group Relative Policy Optimization (GRPO)~\cite{shao2024deepseekmath}, which replaces the learned value critic of PPO with the empirical mean and standard deviation of rewards across $K$ sampled rollouts per prompt. DeepSeek-R1~\cite{deepseek2025r1} and Qwen3~\cite{qwen3} demonstrated that scaling GRPO with native \texttt{<think>...</think>} reasoning traces unlocks emergent self-verification and long chain-of-thought reasoning on competition mathematics (AIME, HMMT) and multi-hop reasoning~\cite{jin2025searchr1,trivedi2022musique,yang2018hotpotqa}. Nevertheless, outcome-only GRPO provides no gradient signal when all $K$ rollouts fail or succeed identically ($\sigma_G = 0$), is vulnerable to noisy ground-truth annotations in large-scale synthetic corpora such as OpenThoughts~\cite{openthoughts2025}, relies strictly on ground-truth labels, and---as our MuSiQue OOD study demonstrates---can overfit toward terse task formatting at the expense of general instruction-following quality.

\paragraph{Label-Free Reinforcement Learning and On-Policy Self-Distillation.}
Because RLVR needs a reference answer for every training problem, several recent methods replace the verifier with signals the model produces itself: TTRL~\cite{zuo2025ttrl} rewards agreement with the majority-voted answer of the model's own samples, Intuitor~\cite{zhao2025intuitor} rewards the model's confidence in its own outputs (self-certainty), and format-only or even random rewards improve some models~\cite{shao2025spurious}; our math study uses two such format-only rewards as label-free controls. In parallel, on-policy self-distillation extends external-teacher on-policy distillation (GKD)~\cite{agarwal2024onpolicy} by turning the policy itself into a context-conditioned teacher over its own rollouts: OPSD~\cite{zhao2026opsd} conditions on verified reference solutions, SDFT~\cite{shenfeld2026sdft} on expert demonstrations, SDPO~\cite{hubotter2026sdpo} on rich environment feedback or successful rollouts, and OPCD~\cite{ye2026opcd} on system prompts or experiential traces, while label-free variants condition on conciseness instructions (CRISP)~\cite{sang2026crisp} or majority-voted pseudo-solutions (U-OPSD)~\cite{li2026uopsd}. All of these methods update the model's \emph{answers} directly via proxy rewards or teacher logits. In its label-free mode, Self-Critic RL takes a different route: it never updates answers at all, and trains the model to \emph{grade} clean versus automatically corrupted copies of its own solutions, so its supervision comes from a known corruption rather than from labels, votes, confidence, or privileged context.

\paragraph{Reinforcement Learning from Human Feedback (RLHF) and Direct Preference Optimization.}
Classical RLHF aligns language models by fitting a scalar Bradley--Terry reward model on human preference pairs and optimizing the policy via PPO with a KL penalty toward a reference model~\cite{christiano2017deep,ouyang2022training,bai2022training}. To eliminate the instability and memory overhead of maintaining separate reward and value networks, Direct Preference Optimization (DPO)~\cite{rafailov2023direct} expresses the optimal policy in closed form via the implicit reward $r_{\text{DPO}}(x,y) = \beta \log \frac{\pi_\theta(y\mid x)}{\pi_{\text{ref}}(y\mid x)}$, inspiring generalizations such as IPO~\cite{azar2024general}, KTO~\cite{ethayarajh2024kto}, and reference-free SimPO~\cite{meng2024simpo}. Multi-attribute datasets such as HelpSteer2~\cite{wang2024helpsteer2} and HelpSteer2-Preference~\cite{wang2024helpsteer2pref} complement pairwise rankings with fine-grained human ratings across helpfulness, correctness, coherence, complexity, and verbosity. However, as shown in our DPO baseline analyses, sequence-level preference optimization provides no explicit critique capability, inflates \texttt{<think>} reasoning traces at inference time, and often trades off multi-turn reasoning (e.g., MT-Bench Coding) against surface stylistic alignment.

\paragraph{Inference-Time Token Efficiency, Length Bias, and Overthinking.}
Reasoning models spend most of their inference budget inside long chain-of-thought traces, and recent studies document systematic \emph{overthinking}, where models keep reasoning long after the answer is settled~\cite{chen2024overthinking,sui2025stop}. On the alignment side, RLHF and DPO are known to inflate response length~\cite{singhal2023long,park2024disentangling}, which motivated length-controlled evaluation~\cite{dubois2024length} and explicit length rewards in RL, such as the Kimi k1.5 length penalty~\cite{kimi2025k15}, which our math study uses as a control (length-penalized GRPO). Unlike explicit brevity rewards, Self-Critic RL never adds a continuous length penalty to generation: on HelpSteer2 and on out-of-domain evaluations of MuSiQue-trained policies, shorter \texttt{<think>} traces and fewer generated tokens at inference time emerge as a side effect of structured rubric critique training, even though online critique generation increases compute on the training side.

\paragraph{Generative Reward Models (GenRMs), Rubric/Checklist Rewards, and Rubric-Based LLM-as-a-Judge.}
Evaluating open-ended generation increasingly relies on LLM-as-a-Judge protocols such as MT-Bench~\cite{zheng2023judging} and Length-Controlled AlpacaEval~2.0~\cite{dubois2024length}. Recent work on Generative Verifiers~\cite{zhang2024generative}, Critique-out-Loud (CLoud)~\cite{ankner2024critique}, Generative Reward Models (GenRMs)~\cite{mahan2024generative}, and rubric-based RL rewards~\cite{gunjal2025rubrics} shows that decomposing evaluation into natural-language critiques or explicit criteria outperforms scalar classification heads. Likewise, LLM-as-a-Verifier~\cite{kwok2026llmverifier} formulates verification as a training-free scaling axis---computing continuous expected scores over scoring-token logits and scaling across score granularity, repeated evaluation, and criteria decomposition to supply dense external feedback for candidate ranking and RL. Concurrently, Soft-RLVR and Soft-SVeRL~\cite{dash2026softsverl} extend RLVR to partially verifiable instruction following (IFEval) by decomposing each prompt offline into atomic Yes/No checklist items and scoring responses with an external LLM verifier (Soft-RLVR) or the shared policy itself (Soft-SVeRL), characterizing the gradient MSE trade-off between $1/K$ variance reduction and partial-credit bias. Unlike standalone GenRMs, Soft-RLVR's external verifiers, or training-free external evaluators such as LLM-as-a-Verifier, Self-Critic RL trains the critic inside $\pi_\theta$ itself---including in a \emph{critic-only} mode where answer tokens receive zero gradient---and optimizes rubric weights online rather than averaging binary prompt checklists equally (see Section~\ref{sec:comparison_soft_sverl} for a detailed comparison with Soft-SVeRL).

\paragraph{Self-Correction, Self-Verification, and Reward Inflation.}
Prompting LLMs to critique and refine their own outputs has been explored in Constitutional AI~\cite{bai2022constitutional}, Self-Refine~\cite{madaan2023selfrefine}, and Reflexion~\cite{shinn2023reflexion}, while SCoRe~\cite{kumar2024score} trains multi-turn self-correction via RL against ground-truth verifiers. Most closely related to joint generation and self-verification in RLVR, RISE (\emph{Trust, But Verify})~\cite{liu2025trust} simultaneously trains an LLM to solve problems and verify its own on-policy solutions within a single online RL loop supervised by a rule-based outcome verifier, improving both mathematical accuracy and self-verification behavior; unlike RISE, Self-Critic RL also operates in a label-free \emph{critic-only} mode (zero answer-token gradients and no outcome verifier), extends to open-ended multi-attribute preference alignment via online rubric weighting, and evaluates inference-time token efficiency and OOD transfer. Also closely related is \textbf{ICRL} (\emph{Learning to Internalize Self-Critique with Reinforcement Learning})~\cite{lin2026icrl}, which jointly trains a solver and a critic on a shared backbone with role-wise group advantage estimation so critique-guided successes carry over to unassisted single-pass inference; unlike Self-Critic RL's zero-answer-gradient critic-only transfer, label-free corruption discrimination, and online-weighted structured rubrics, ICRL transfers feedback directly onto solver tokens via a distribution-calibration re-weighting ratio ($w = \pi(y \mid q)/\pi(y \mid q,c)$) and relies on verifiable outcome/environment rewards to score both solver revisions and actionable critic gains (Section~\ref{sec:comparison_icrl}). In the non-verifiable regime, Self-Rewarding Language Models~\cite{yuan2024selfrewarding} and Meta-Rewarding Language Models~\cite{wu2024metarewarding} prompt the policy as an LLM-as-a-Judge to score its own responses and construct preference pairs for iterative offline DPO, improving both instruction following and reward modeling across rounds---whereas Self-Critic RL trains structured rubric critiques online with GRPO and transfers verification skill into single-pass generation even without updating answer tokens. However, optimizing a generator online against a learned or shared-parameter verifier notoriously invites \emph{reward hacking}~\cite{skalse2022defining}, \emph{length inflation}~\cite{singhal2023long}, and what Soft-SVeRL~\cite{dash2026softsverl} terms \emph{always-yes collapse}, where gradient coupling drives a shared verifier to approve nearly every item ($\hat{p}_k \to 1$, dropping IFEval by $\sim$19 points without stabilization). Soft-SVeRL mitigates this via supervised verifier co-training on a gold-labeled buffer plus on-policy replay and a log-partition Yes-rate penalty on failed consensus items. Self-Critic RL takes two complementary routes: in Math and HelpSteer2, it eliminates generator--verifier gradient coupling altogether by updating \emph{only} critique tokens; in joint MuSiQue training ($\alpha=0.5$), it stabilizes shared-parameter RL without an external gold verifier buffer via unscored/truncation penalties ($r_{\text{unscored}}=-1.0$), per-question group baselines, unanswered gating, and post-normalization class-balanced critic advantages (Section~\ref{sec:losses}).

\section{Methodology: The Unified Self-Critic RL Framework}
\label{sec:methodology}

Let $\pi_\theta$ denote a causal language model initialized from a pre-trained reasoning checkpoint that supports explicit internal reasoning. Self-Critic RL trains $\pi_\theta$ using Group Relative Policy Optimization (GRPO)~\cite{shao2024deepseekmath} in two complementary modes within one shared-parameter engine:
(i)~\emph{critic-only (grading-only) mode} (Cases~I, II, and~IIIa), where gradients update only structured critique tokens and the graded responses never receive gradient; and
(ii)~\emph{joint generator + self-critic mode} (Case~IIIb), where $\pi_\theta$ generates on-policy answers, grades them with a structured rubric, and updates on both answer and critique tokens with class-balanced critic advantages.
At test time, all self-critic paths are turned off and $\pi_\theta$ runs standard single-pass generation. Table~\ref{tab:three_domains_overview} summarizes how the framework is instantiated across our three domains.

\begin{table}[tbp]
\centering
\caption{Overview of the three Self-Critic RL case studies implemented within our \texttt{verl}~\cite{sheng2024hybridflow}-based framework.}
\label{tab:three_domains_overview}
\vspace{4pt}
\footnotesize
\renewcommand{\arraystretch}{1.15}
\begin{tabular}{@{} >{\raggedright\arraybackslash}p{0.13\textwidth} >{\raggedright\arraybackslash}p{0.26\textwidth} >{\raggedright\arraybackslash}p{0.255\textwidth} >{\raggedright\arraybackslash}p{0.275\textwidth} @{}}
\toprule
\textbf{Dimension} & \textbf{Case I: Competition Math} & \textbf{Case II: HelpSteer2 Preference} & \textbf{Case III: MuSiQue Multi-Hop QA} \\
\midrule
\textbf{Base Model} & \path{Qwen/Qwen3-1.7B}~\cite{qwen3} (LoRA $r{=}64, \alpha{=}128$); \path{Gemma-4-E2B-it}~\cite{gemma4} check & \path{Qwen/Qwen3-1.7B} (Full FT); \path{Gemma-4-E2B-it}~\cite{gemma4} check & \path{Qwen/Qwen3-4B-Thinking-2507} (Full FT) \\
\textbf{Training Data} & OpenThoughts math; $16 \times 8$ answers/step, 80 steps & \texttt{helpsteer2-pref} pairs, 3 epochs & Short-ctx ($3{,}889$, 150 steps); Full 8k ($9{,}985$, 2 ep.\ = 312 steps) \\
\textbf{Evaluation} & AIME 2024--2026 ($90 \times 12$); AIME 24+25 held out; HMMT/MPFG & Pref.\ (352 pairs), HS2 (351), MT-Bench, AlpacaEval~2, OOD MuSiQue (579 val / 445 test) & MuSiQue Val (579) \& Test (445); Probe (4,632); 3-suite OOD (1,316 items/model) \\
\textbf{Training Modes} & Label-free Clean/Damaged grading (optional confident-majority answer reward in Appendix~\ref{app:math_gemma}) & Pairwise $(y^{+}, y^{-})$ critic-only & (a)~Label-free Clean/Noisy critic-only (discriminative); (b)~Joint gen+critic ($\alpha{=}0.5$) \\
\textbf{Rubric Weighting} & Online EMA with KL to uniform (+ wrong-step reward) & Composite Single-Side (CSS) prior + online simplex/EMA & Grounded 4-gate checklist (\texttt{R7A}); 6-rubric online correlation EMA (\texttt{ema}) \\
\textbf{Primary Baselines} & GRPO (+ 4 GRPO-family controls on Qwen; 3 seeds) \& Untrained & 9-run DPO $\beta$ sweep ($\beta \in [0.001, 1]$) \& Base & Supervised Exact-Match GRPO (2 seeds short-ctx; 3 seeds 8k) \& Base \\
\textbf{Evaluation Axis} & Label-free problem-solving gains (no ground-truth labels in training) & Inference-time token efficiency (fewer tokens / response) & Label-free parity (short-ctx); OOD quality \& inference token efficiency (8k) \\
\bottomrule
\end{tabular}
\end{table}

\subsection{Grading Task Formulations}
\label{sec:grading_tasks}

Self-Critic RL treats evaluating candidate responses with explicit rubric justifications as a reasoning-intensive generation task. Depending on what supervision is available in a domain, we formulate three grading task paradigms:

\paragraph{Paradigm 1: Label-Free Clean-vs.-Corrupted Discriminative Auditing.}
When ground-truth labels are unavailable or withheld, we construct self-supervised contrastive grading pairs on the fly:
\begin{enumerate}
    \item The policy generates a clean candidate solution $y_i^{\text{clean}} \sim \pi_\theta(\cdot \mid x_i)$.
    \item A domain-specific cognitive mutator $\mathcal{M}_{\text{cog}}$ perturbs a copy of $y_i^{\text{clean}}$ to produce a plausible but flawed solution $y_i^{\text{noisy}} = \mathcal{M}_{\text{cog}}(x_i, y_i^{\text{clean}})$:
    \begin{itemize}
        \item For mathematical reasoning, $\mathcal{M}_{\text{cog}}$ applies five targeted arithmetic and algebraic corruption strategies (e.g., sign inversion in intermediate equations, off-by-one coefficient perturbation, operation swap, and final boxed-value perturbation) while preserving surface formatting.
        \item For multi-hop question answering, $\mathcal{M}_{\text{cog}}$ applies five context-aware corruption strategies, replacing a year with another year from the same context passage (e.g., $1960 \to 2014$) or substituting a named entity with a co-occurring distractor entity of the same semantic type.
    \end{itemize}
    \item The policy grades both $y_i^{\text{clean}}$ and $y_i^{\text{noisy}}$ independently using the rubric grading prompt, yielding scores $s_i^{\text{clean}}$ and $s_i^{\text{noisy}}$, and is rewarded for maximizing the discriminative margin $\Delta s_i = s_i^{\text{clean}} - s_i^{\text{noisy}}$. Draft tokens are discarded after critique generation and receive zero gradient, so only critique tokens are updated.  We apply this paradigm to competition mathematics and short-context multi-hop QA.
\end{enumerate}

\paragraph{Paradigm 2: Pairwise Preference and Multi-Attribute Critique.}
Each training example provides a conversation prompt $x_i$, a human-chosen response $y_i^{+}$, a human-rejected response $y_i^{-}$, and normalized ground-truth human attribute ratings $\boldsymbol{g}_i^{+}, \boldsymbol{g}_i^{-} \in [0, 1]^M$. The model independently critiques both $(x_i, y_i^{+})$ and $(x_i, y_i^{-})$ without knowing which response is chosen or rejected, producing $K$ chosen critiques $\{c_{i,k}^{+}\}_{k=1}^{K}$ and $K$ rejected critiques $\{c_{i,k}^{-}\}_{k=1}^{K}$. Only these critique tokens receive gradient. We apply this paradigm to open-ended preference alignment on HelpSteer2.

\paragraph{Paradigm 3: Joint On-Policy Generation and Verifier-Anchored Self-Critique.}
When exact-match verifiers are available and we wish to test whether structured rubric critique stabilizes and regularizes full-data RL relative to outcome-only GRPO, $\pi_\theta$ executes a two-stage rollout at every step:
(1)~sample $K$ candidate answers $\{y_{i,k}\}_{k=1}^{K} \sim \pi_\theta(\cdot \mid x_i)$ for each question $x_i$; and
(2)~prompt the same policy $\pi_\theta$ to grade each answer $y_{i,k}$ with a structured checklist or multi-rubric critique $c_{i,k}$, yielding critic score $s_{i,k}$.
Critiques are trained against exact-match (or alias-aware) ground truth, while answer rows receive a blended generator reward combining $s_{i,k}$ with strict exact match, and both answer and critique sequences are updated within the same GRPO batch using separate advantage groups (Section~\ref{sec:losses}). We apply this joint mode to full-context MuSiQue with $\alpha = 0.5$.

\subsection{Grading Rubrics and Prompt Architectures}
\label{sec:rubrics}

Across all domains, the critic first generates an internal reasoning trace (\texttt{<think>...</think>} and/or \texttt{<critic>...</critic>}) and then outputs structured rubric scores $s_m(c) \in [0, 1]$ for $m \in \{1, \dots, M\}$. Our experiments reveal that rubric design determines whether grading rewards substantive correctness or gets distracted by surface cues. Rather than using a generic equal-weighted rubric list for every task, Self-Critic RL follows three architectural principles instantiated per domain in Sections~\ref{sec:exp_math}--\ref{sec:exp_musique}:

\begin{enumerate}
    \item \textbf{Down-weighting non-discriminative surface rubrics.} Surface formatting checks, such as whether an answer uses expected delimiters, often saturate early and sit near chance at separating correct from wrong drafts. Including them in an equal average dilutes substantive mathematical or logical criteria, so uninformative formatting rubrics should be down-weighted relative to substantive accuracy criteria. We apply online rubric reweighting in competition mathematics, detailed in Section~\ref{sec:math_method}.
    \item \textbf{Unilateral decomposition for bidirectional traits.} In multi-attribute preference alignment, traits such as verbosity have an ideal midpoint and cannot be scored monotonically from low to high. We decompose two-sided traits into paired unilateral rubrics, such as separate checks for being overly terse versus overly wordy, score each attribute on a discrete ordinal grid with an inline justification, and aggregate all attributes via a substance-weighted linear score $S(c; \boldsymbol{w}) = \sum_{m=1}^{M} w_m s_m(c)$. We instantiate this as the Composite Single-Side metric on HelpSteer2 in Section~\ref{sec:hs2_setup}.
    \item \textbf{Conjunctive grounded checklists over partial-credit averages.} When $M - 1$ rubrics grade fluency or presentation and only one grades final-answer correctness, a polished wrong solution still collects high partial credit, an instance of the partial-credit relaxation gap~\cite{dash2026softsverl}. To eliminate this flattery floor on grounded reasoning tasks, we replace additive averages with a conjunctive audit checklist that requires step-by-step evidence extraction and alternative-answer falsification before emitting a strict binary verdict. We instantiate this checklist on MuSiQue in Section~\ref{sec:musique_setup}.
\end{enumerate}

\subsection{Loss Functions, Reward Design, and Advantage Normalization}
\label{sec:losses}

We now state the exact reward functions and policy gradient objectives across all three cases.

\subsubsection{Cases I \& IIIa (Math Grader Training \& Discriminative MuSiQue): Label-Free Discriminative Margin Loss}
In label-free clean-vs.-corrupted training, let $s_i^{\text{clean}}$ and $s_i^{\text{noisy}}$ denote the critic's rubric scores on the clean draft $y_i^{\text{clean}}$ and mutated draft $y_i^{\text{noisy}}$, with margin $\Delta s_i = s_i^{\text{clean}} - s_i^{\text{noisy}}$. Both critiques are rewarded by the shared discrimination margin minus formatting and rubber-stamping penalties:
\begin{align}
r_i^{\text{clean}} &= \Delta s_i - P_{\text{inv}}\,\mathbb{I}\!\left[c_i^{\text{clean}} \text{ unparseable}\right], \label{eq:discrim_clean} \\
r_i^{\text{noisy}} &= \Delta s_i - P_{\text{inv}}\,\mathbb{I}\!\left[c_i^{\text{noisy}} \text{ unparseable}\right] - P_{\text{rubber}}\,\mathbb{I}\!\left[s_i^{\text{noisy}} \ge 1.0\right], \label{eq:discrim_noisy}
\end{align}
where $P_{\text{inv}} = 2.0$ and $P_{\text{rubber}} = 2.0$. Because both rows of pair $i$ carry the same margin $\Delta s_i$, centering across the pair would cancel $\Delta s_i$ to zero. Instead, all $B$ clean critiques in the batch share one role-level GRPO group $G^{\text{clean}}$ and all $B$ noisy critiques share a second group $G^{\text{noisy}}$.

\paragraph{Wrong-Step Reward (Math).} Because the damaged copy is constructed, the set $\mathcal{D}_i$ of lines that the damage changed is known from the line-by-line difference between $y_i^{\text{clean}}$ and $y_i^{\text{noisy}}$. Our final math grader adds
\begin{equation}
\begin{aligned}
r_i^{\text{noisy}} &\mathrel{+}= 0.5\,\mathbb{I}\!\left[\text{reported mistake in } c_i^{\text{noisy}} \text{ points to a line in } \mathcal{D}_i\right], \\
r_i^{\text{clean}} &\mathrel{-}= 0.25\,\mathbb{I}\!\left[c_i^{\text{clean}} \text{ reports a mistake and } s_i^{\text{clean}} < 1\right],
\end{aligned}
\label{eq:math_wrongstep}
\end{equation}
where a reported mistake (the \texttt{Identified Mistakes} field) points to a changed line if it quotes that line, its changed part with a little context, or a number introduced by the damage. Like the margin, this reward needs no ground truth.

\paragraph{Confident-Majority Answer Reward (Math, Gemma).} In the optional answer-reward part of Case~I, the 8 answers to a problem are grouped by mathematical equivalence of their final answers; if the largest group holds at least 5 of the 8, each answer receives $r = \mathbb{I}[\text{its final answer is in the largest group}]$, and otherwise the problem contributes no answer reward.

\paragraph{The Within-Role Variance-Collapse Bug and Its Mechanism.}
Equations~\eqref{eq:discrim_clean}--\eqref{eq:discrim_noisy} coupled with within-role GRPO normalization $A_{i} = (r_i - \mu_G)/(\sigma_G + 10^{-6})$ expose an important optimization pathology when corruptions are mastered early. In full-fine-tuning discriminative MuSiQue self-critic training, $\bar{s}_{\text{clean}} \to 0.98$ and $\bar{s}_{\text{noisy}} \to 0.03$ by Step~50 ($\overline{\Delta s} \to +0.94$). Once $\Delta s_i \approx 1$ for $>98\%$ of pairs, the within-role standard deviation $\sigma_{G^{\text{noisy}}}$ collapses toward zero, causing the $\sim 1\%$ of noisy rows that trigger $P_{\text{rubber}} = 2.0$ to be amplified into \textbf{$-14.88\sigma$ advantage outliers} (minimum advantage $-14.88$ vs.\ maximum $+0.24$, rising $71\%$ in gradient norm while policy entropy drops $40\%$). In math grader training, using LoRA ($r=64, \alpha=128$) and harder algebraic mutations keeps the clean--noisy variance non-degenerate over all 80 steps.

\subsubsection{Case II (HelpSteer2): Hybrid Calibration and GT-Margin Consistency}
Let $s_{i,k}^{+} = S_{\text{CSS}}(c_{i,k}^{+}; \boldsymbol{w})$ and $s_{i,k}^{-} = S_{\text{CSS}}(c_{i,k}^{-}; \boldsymbol{w})$ denote the aggregated Composite Single-Side (CSS) scores for the $k$-th rollout on chosen response $y_i^{+}$ and rejected response $y_i^{-}$, with valid-rollout group means $\bar{s}_i^{+}$ and $\bar{s}_i^{-}$. Let $g_i^{+} = \langle \boldsymbol{w}, \boldsymbol{g}_i^{+} \rangle$ and $g_i^{-} = \langle \boldsymbol{w}, \boldsymbol{g}_i^{-} \rangle$ be the ground-truth weighted CSS scores with margin $\Delta g_i = g_i^{+} - g_i^{-}$.

\paragraph{Critic Reward.}
Each format-valid critique receives a convex combination of pointwise calibration ($w_{\text{cal}} = 0.20$) and pairwise ground-truth margin consistency ($w_{\text{con}} = 0.80$):
\begin{align}
r_{i,k}^{\text{cal}, \pm} &= (1 - w_{\text{attr}})\!\left(1 - \bigl(s_{i,k}^{\pm} - g_i^{\pm}\bigr)^2\right) + \frac{w_{\text{attr}}}{M}\sum_{m=1}^{M}\left(1 - \bigl(s_m(c_{i,k}^{\pm}) - g_{i,m}^{\pm}\bigr)^2\right), \label{eq:hs2_cal} \\
r_{i,k}^{\text{con}, +} &= 1 - \min\!\left(1, \left(\frac{(s_{i,k}^{+} - \bar{s}_i^{-}) - \Delta g_i}{\max(|\Delta g_i|, \delta_{\min})}\right)^{\!2}\right), \qquad
r_{i,k}^{\text{con}, -} = 1 - \min\!\left(1, \left(\frac{(\bar{s}_i^{+} - s_{i,k}^{-}) - \Delta g_i}{\max(|\Delta g_i|, \delta_{\min})}\right)^{\!2}\right), \label{eq:hs2_con}
\end{align}
where $\delta_{\min} = 0.25$ prevents division by small margins, and $w_{\text{attr}} = 0.10$ anchors all $M=6$ individual single-side rubrics in $\mathcal{R}_{\text{CSS}}$ to their respective single-side HelpSteer2 human ratings. The total critic reward is:
\begin{equation}
R_{\text{HS2}}(c_{i,k}^{\pm}) = w_{\text{cal}}\,r_{i,k}^{\text{cal},\pm} + w_{\text{con}}\,r_{i,k}^{\text{con},\pm},
\label{eq:hs2_stage1_total}
\end{equation}
while malformed critiques ($s_{i,k}^{\pm} < 0$) receive a strict dominance penalty $R_{\text{invalid}} < \min_{\text{valid}} R$ so format-invalid outputs always receive negative GRPO advantages.

\subsubsection{Case IIIb (Joint MuSiQue Self-Critic): Truncation-Safe Verifier Blending and Class-Balanced Critic Advantages}
In full-data joint MuSiQue training, each sampled answer $y_{i,k}$ carries strict exact-match label $g_{i,k} \in \{0, 1\}$, an alias-aware critic label $\tilde{g}_{i,k} \in \{0, 1\}$ (exact match against the gold answer \emph{or} official MuSiQue answer aliases, so valid surface forms are not penalized as critic false positives while keeping $g_{i,k}$ strict for fair comparison with GRPO), an answered indicator $a_{i,k} \in \{0, 1\}$ (whether a final \texttt{<answer>} span was extracted), and a parsed critic score $s_{i,k} \in [0, 1]$.

\paragraph{Critic and Generator Rewards.}
A critique is treated as \emph{unscored} if no score parses \emph{or} if its length reaches the grading token cap (cap-truncated). Setting $r_{\text{unscored}} = -1.0$ eliminates the cap-truncation gaming bug where missing scores defaulted to $s_{i,k} = 0$ and collected maximal reward $+1.0$ on wrong answers:
\begin{equation}
r_{i,k}^{\text{critic}} =
\begin{cases}
r_{\text{unscored}} & \text{if } c_{i,k} \text{ is unparseable or cap-truncated}, \\
1 - p_{\text{fp}}\,(s_{i,k} - \tilde{g}_{i,k}) & \text{if scored and } s_{i,k} > \tilde{g}_{i,k}, \\
1 - (\tilde{g}_{i,k} - s_{i,k}) & \text{if scored and } s_{i,k} \le \tilde{g}_{i,k},
\end{cases}
\label{eq:qa_joint_critic}
\end{equation}
while the generator reward blends the critic score with strict exact match ($\alpha = 0.5$) whenever the critique is scored and the answer is complete, falling back to $g_{i,k}$ for unscored critiques and gating or mildly penalizing unanswered rollouts:
\begin{equation}
r_{i,k}^{\text{gen}} =
\begin{cases}
r_{\text{unans}} & \text{if } a_{i,k} = 0 \text{ (with } r_{\text{unans}} = 0 \text{ under gating, or } -0.1 \text{ in the \texttt{pen} arm)}, \\
g_{i,k} & \text{if } a_{i,k} = 1 \text{ and } c_{i,k} \text{ is unscored}, \\
\alpha\,s_{i,k} + (1 - \alpha)\,g_{i,k} & \text{if } a_{i,k} = 1 \text{ and } c_{i,k} \text{ is scored}.
\end{cases}
\label{eq:qa_joint_gen}
\end{equation}

\paragraph{Per-Question Critic Group Baseline and Post-Normalization Class Balancing.}
Answer rows keep their per-question GRPO group of size $K=8$; critiques for the $K$ answers of question $i$ form a separate per-question group so critiques are reinforced only for beating siblings on the same question. Crucially, to prevent critic approval-rate drift (analogous to Soft-SVeRL's \emph{always-yes collapse}~\cite{dash2026softsverl}; Section~\ref{sec:comparison_soft_sverl}) as the generator's base rate shifts across training, post-normalization class balancing rescales each scored critique's GRPO advantage $A_{i,k}^{\text{critic}}$ \emph{after} per-group centering and standard-deviation normalization by inverse batch class frequency:
\begin{equation}
\tilde{A}_{i,k}^{\text{critic}} = w_{i,k}\,A_{i,k}^{\text{critic}}, \qquad
w_{i,k} =
\begin{cases}
\dfrac{0.5}{\hat{p}} & \text{if scored and } \tilde{g}_{i,k} = 1, \\[6pt]
\dfrac{0.5}{1 - \hat{p}} & \text{if scored and } \tilde{g}_{i,k} = 0, \\[4pt]
1 & \text{if unscored},
\end{cases}
\label{eq:qa_class_weight}
\end{equation}
where $\hat{p} = \text{clip}(\bar{\tilde{g}}_{\text{scored}}, 0.1, 0.9)$ is the clipped positive rate among scored critiques in the batch. Weighting \emph{after} normalization prevents per-group standard-deviation normalization from canceling class weights inside single-label (all-correct or all-wrong) groups---where the zero-mean group baseline is preserved---while intentionally reweighting positive versus negative critiques on mixed-label groups (yielding a nonzero weighted group sum whenever $\hat{p} \neq 0.5$) so that with $p_{\text{fp}} = 1.0$ the batch critic objective aligns with balanced accuracy $\tfrac{1}{2}(\text{TPR} + \text{TNR})$, driving the Epoch-2 calibration gap from $+0.175$ down to $+0.009$ without requiring an external gold verifier buffer or partition-penalty hyperparameter.

\subsubsection{Unified KL-Regularized GRPO Actor Objective}
Across all three domains, given group-normalized advantages $A_{g}$ for each active training sequence $g \in \mathcal{B}_{\text{train}}$, the actor parameters $\theta$ are updated by minimizing the clipped GRPO surrogate objective with a low-variance per-token KL penalty toward the frozen reference policy $\pi_{\text{ref}}$:
\begin{equation}
\begin{aligned}
\mathcal{L}_{\text{Actor}}(\theta) = -\frac{1}{|\mathcal{B}_{\text{train}}|} \sum_{g \in \mathcal{B}_{\text{train}}} \frac{1}{|g|} \sum_{t=1}^{|g|} \Biggl[&\min\!\Bigl(\rho_{g,t}(\theta) A_g, \, \text{clip}\bigl(\rho_{g,t}(\theta), 1-\epsilon_{\text{clip}}, 1+\epsilon_{\text{clip}}\bigr) A_g\Bigr) \\
&- \beta_{\text{KL}}\,\mathbb{D}_{\text{KL}}^{\text{low-var}}\!\bigl(\pi_\theta(\cdot\mid g_{<t}) \parallel \pi_{\text{ref}}(\cdot\mid g_{<t})\bigr)\Biggr],
\end{aligned}
\label{eq:grpo_kl_loss}
\end{equation}
where $\mathbb{D}_{\text{KL}}^{\text{low-var}}(\pi_\theta \parallel \pi_{\text{ref}}) = \frac{\pi_{\text{ref}}}{\pi_\theta} - \log\frac{\pi_{\text{ref}}}{\pi_\theta} - 1 \ge 0$. We use $\beta_{\text{KL}} = 0.1$ for math (Section~\ref{sec:math_setup}), $\beta_{\text{KL}} \in [0.01, 0.30]$ for the main \texttt{Qwen3-1.7B} HelpSteer2 runs (Section~\ref{sec:hs2_setup}), and $\beta_{\text{KL}} = 0.001$ for MuSiQue (Section~\ref{sec:exp_musique}).

\subsection{Online Grading Rubric Weight Estimation}
\label{sec:weight_estimation}

Fixing rubric weights heuristically either under-utilizes discriminative rubrics or allows easy-to-calibrate superficial rubrics (such as formatting or verbosity) to dominate the aggregate score. We therefore optimize the active rubric weight vector $\boldsymbol{w} \in \Delta^{M_{\text{act}}-1}$ online at every training step.

At step $t$, all format-valid critiques in the current batch are first scored using the previous step's weights $\boldsymbol{w}^{(t-1)}$. We then parameterize candidate weights on the probability simplex via softmax logits $\boldsymbol{w}(\boldsymbol{z}) = \text{softmax}(\boldsymbol{z})$ initialized at $\boldsymbol{z}^{(0)} = \log(\boldsymbol{w}^{(t-1)} + 10^{-8})$ and run $N_{\text{Adam}} = 50$ steps of Adam ($\text{lr} = 0.05$) to solve:
\begin{equation}
\hat{\boldsymbol{w}}^{(t)} = \arg\max_{\boldsymbol{w} \in \Delta^{M_{\text{act}}-1}} \Biggl\{ \mathcal{J}_{\text{critic}}\!\left(\boldsymbol{w}; \mathcal{B}^{(t)}\right) - \lambda_H \sum_{m=1}^{M_{\text{act}}} w_m \log \frac{w_m}{w_{\text{prior}, m}} \Biggr\},
\label{eq:simplex_opt}
\end{equation}
followed by an exponential moving average (EMA) update with $\alpha_{\text{EMA}} = 0.10$:
\begin{equation}
\boldsymbol{w}^{(t)} \leftarrow \frac{(1 - \alpha_{\text{EMA}})\,\boldsymbol{w}^{(t-1)} + \alpha_{\text{EMA}}\,\hat{\boldsymbol{w}}^{(t)}}{\bigl\|(1 - \alpha_{\text{EMA}})\,\boldsymbol{w}^{(t-1)} + \alpha_{\text{EMA}}\,\hat{\boldsymbol{w}}^{(t)}\bigr\|_1}.
\label{eq:ema_update}
\end{equation}
The learned weights $\boldsymbol{w}^{(t)}$ are persisted alongside every checkpoint and used directly at evaluation time. We study three instantiations across our domains:
\begin{enumerate}[leftmargin=1.8em]
    \item \textbf{Label-Free Smooth Pairwise Ranking Fit} (Math): Without ground-truth ratings, we maximize $\mathcal{J}_{\text{critic}}(\boldsymbol{w}) = \frac{1}{B}\sum_{i=1}^B \frac{\tanh(\beta_{\text{rank}}\, \Delta_i(\boldsymbol{w}) / \sigma(\boldsymbol{w}))}{\tanh(\beta_{\text{rank}})} - \lambda_{\text{pref}}\frac{1}{B}\sum_{i=1}^{B}\log\bigl(1 + e^{-\beta_{\text{rank}}\,\Delta_i(\boldsymbol{w})}\bigr)$ where $\Delta_i(\boldsymbol{w}) = \boldsymbol{w}^\top(\boldsymbol{s}_i^{\text{clean}} - \boldsymbol{s}_i^{\text{noisy}})$ is the pairwise clean--noisy margin, $\sigma(\boldsymbol{w}) = \max\bigl(\operatorname{std}_{i=1}^{B}(\Delta_i(\boldsymbol{w})),\, 0.1\bigr)$ is the clamped batch standard deviation of margins, $\beta_{\text{rank}}=4.0$, $\lambda_{\text{pref}}=0.5$, and $\boldsymbol{w}_{\text{prior}} = \text{Unif}(1/6)$. Our \texttt{Qwen3-1.7B} math grader (Section~\ref{sec:math_method}) uses this smooth pairwise-ranking EMA objective with $\lambda_H = 1.0$.
    \item \textbf{GT-Calibrated \& Margin-Consistent Simplex Fit with the Composite Single-Side (CSS) Prior (HelpSteer2)}: $\mathcal{J}_{\text{critic}}(\boldsymbol{w})$ is the batch mean of the calibration + GT-margin consistency objective (Eqs.~\ref{eq:hs2_cal}--\ref{eq:hs2_con}), regularized ($\lambda_H = 0.10$) toward the substance-weighted CSS prior over all six single-side rubrics:
    \[
    \boldsymbol{w}_{\text{prior}}^{\text{CSS}} = \bigl(\underbrace{0.35}_{\text{Help}},\; \underbrace{0.25}_{\text{Corr}},\; \underbrace{0.15}_{\text{Coh}},\; \underbrace{0.15}_{\text{Comp}},\; \underbrace{0.05}_{\text{Concise}},\; \underbrace{0.05}_{\text{Wordy}}\bigr),
    \]
    anchoring $60\%$ of the prior mass on core substance (\texttt{Helpfulness + Correctness}), $15\%$ each on \texttt{Coherence} and \texttt{Complexity}, and capping the two unilateral verbosity rubrics (\texttt{Concise + Wordy}) at $10\%$ combined. Across the 28 runs of Section~\ref{sec:exp_helpsteer}, the online EMA weights end at Helpfulness $0.29$--$0.39$, Correctness $0.19$--$0.23$, Coherence $0.14$--$0.16$, Complexity $0.16$--$0.21$, and Concise+Wordy $0.09$--$0.15$.
    \item \textbf{Online Correlation-Based EMA Rubric Weights} (MuSiQue EMA arm): On the 6-item default QA rubric $\mathcal{R}_{\text{QA}}^{\text{6-rub}}$, non-negative weights are updated online via an EMA of each rubric's batch correlation with ground-truth correctness. As Section~\ref{sec:musique_8k} shows, without a substance-anchored prior this shifts weight onto answer-span precision and formatting in Epoch~1 and over-compresses responses in Epoch~2.
\end{enumerate}

\subsection{Rollout Topology, Training Cost vs.\ Inference Efficiency, and Policy Transfer}
\label{sec:rollouts}

\paragraph{Rollout topology and training-side compute.}
Because Self-Critic RL generates online critiques during training, it always requires \emph{more} rollouts and compute on the \textbf{training side} than outcome-only GRPO or offline DPO:
\begin{itemize}[leftmargin=1.5em]
    \item \textbf{Competition Math (grading-only, $16 \times 8 = 128$ answers/step)}: each step generates $128$ clean answers ($L_{\max}^{\text{ans}} = 32{,}768$), mutates them into $128$ noisy copies on CPU, and generates $256$ critiques ($L_{\max}^{\text{grade}} = 16{,}384$), discarding the $128$ answer sequences before the policy update ($3\times$ the generations per step of GRPO, costing $\sim$2.3--2.4$\times$ the wall-clock per step; Appendix~\ref{app:math_budget}).
    \item \textbf{HelpSteer2 (critic-only, $B=64, K=8$)}: the vLLM rollout engine generates $64 \times 8 \times 2 = 1{,}024$ critiques per step ($L_{\max}^{\text{grade}} = 8{,}192$ tokens) and zero answer rollouts, costing $\sim$55--65$\times$ more training wall-clock than offline DPO on \texttt{Qwen3-1.7B} ($\sim$39--41$\times$ on \texttt{Gemma-4-E2B-it}).
    \item \textbf{MuSiQue ($B=64, K=8$)}: in label-free discriminative critic-only training, $512$ drafts produce $512$ clean + $512$ mutated critiques ($3\times$ the rollouts of GRPO), with gradients restricted exclusively to the $1{,}024$ critique sequences; in joint Self-Critic training (8k budget), each step generates $512$ on-policy answers plus $512$ critiques ($1{,}024$ sequences total, $2\times$ the rollouts per step of outcome-only GRPO) and updates on both.
\end{itemize}

\paragraph{Inference-side execution and why grading transfers to generation.}
Crucially, at \textbf{inference time}, every self-critic path is disabled: the trained policy $\pi_\theta$ answers prompts in a single standard forward/generation pass with zero extra critic calls. Across all three case studies, structured rubric critique shapes direct generation because the critic and the answering policy share parameters $\theta$ and both deliberate inside \texttt{<think>...</think>}: gradient updates on critiques sharpen internal representations for (i)~detecting algebraic, arithmetic, and logical slips during hard mathematical problem solving (Case~I, where we believe grading practice carries over into more self-checking while solving, consistent with higher accuracy and more frequent re-checking), and (ii)~verifying evidence and calibrating response depth without aimless \texttt{<think>} rumination on open-ended alignment and out-of-domain instruction following (Cases~II and~III). Consequently, Self-Critic RL delivers \textbf{two distinct inference-time benefits} at the cost of additional training-side compute: stronger label-free mathematical problem solving in Case~I, and \textbf{inference-side token efficiency} (fewer generated tokens per response at test time) in Cases~II and~III.

\FloatBarrier
\section{Case Study I: Label-Free Mathematical Problem Solving}
\label{sec:exp_math}
\providecommand{\running}{\textcolor{red}{[running]}}
\providecommand{\mtodo}[1]{\textcolor{red}{[TODO: #1]}}

Our first case study asks whether a model can substantially improve its competition mathematical problem solving when \emph{no ground-truth labels are used anywhere in training}, and how the result compares with outcome-supervised GRPO, which needs a verified answer for every training problem.

\subsection{Method: Grader Training on Damaged Copies}
\label{sec:math_method}

For every sampled answer, $\mathcal{M}_{\text{cog}}$ (Section~\ref{sec:grading_tasks}) creates a \emph{damaged copy} by injecting a subtle arithmetic or algebraic error. The same model grades both copies with the six-rubric math prompt (Section~\ref{sec:rubrics}) and is rewarded for scoring the clean copy above the damaged one: the margin $s_{\text{clean}} - s_{\text{noisy}}$, minus penalties for invalid critiques and for giving the damaged copy a full score (Eqs.~\ref{eq:discrim_clean}--\ref{eq:discrim_noisy}). Our method adds two components on top of the basic grader score:
\begin{itemize}[leftmargin=1.5em]
    \item \textbf{Learned rubric weights.} The grader score $s$ is a weighted sum of the six rubric scores; the weights are re-fitted at every step to the clean--damaged score margin and smoothed with an EMA and a KL pull ($\lambda_H = 1.0$) toward uniform weights (Section~\ref{sec:weight_estimation}).
    \item \textbf{Wrong-step reward.} Because we construct the damaged copy, we know which lines the damage changed (from the line-by-line difference between the two copies). The grader receives $+0.5$ when the mistake it reports under \texttt{Identified Mistakes} points to a changed line, and $-0.25$ when it reports a mistake in the clean copy and scores it below full marks (Eq.~\ref{eq:math_wrongstep}).
\end{itemize}
Only critique tokens are trained; the model's answers are never rewarded. Cross-model checks on \texttt{Gemma-4-E2B-it}---including an optional label-free confident-majority answer reward used when the starting grader is already strong---and \texttt{Qwen3-4B} are reported in Appendices~\ref{app:math_gemma} and~\ref{app:math_q4b}.

\paragraph{Math grading rubrics and diagnostic AUROC analysis.}
For mathematical problem solving, the grader audits a candidate solution across $M=6$ rubrics:
\[
\begin{aligned}
\mathcal{R}_{\text{Math}} = \bigl\{&\underbrace{\text{Problem Understanding}}_{r_1},\; \underbrace{\text{Logic \& Equations}}_{r_2},\; \underbrace{\text{Arithmetic}}_{r_3}, \\
&\underbrace{\text{Reasoning Transparency}}_{r_4},\; \underbrace{\text{Formatting Correctness}}_{r_5},\; \underbrace{\text{Final Answer Accuracy}}_{r_6}\bigr\},
\end{aligned}
\]
followed by \texttt{Identified Mistakes: <summary>} and $\text{Final Score: }\backslash\text{boxed}\{s\}$. To test how well each rubric separates correct from incorrect solutions, we graded $1{,}080$ solutions generated by the untrained \texttt{Qwen3-1.7B} model across AIME 2024/2025/2026 ($446$ correct, $634$ wrong) and measured the pairwise discrimination probability (AUROC, where $0.50 = \text{chance}$):
\begin{center}
\begin{adjustbox}{max width=\textwidth}
\small
\begin{tabular}{lc}
\toprule
\textbf{Critic Scoring Rule on 1,080 Base-Model AIME Solutions} & \textbf{Pairwise Discrimination (AUROC)} \\
\midrule
Extracted $\backslash\text{boxed}\{\text{Final Score}\}$ alone & $0.697$ \\
Rubric 5 (\texttt{Formatting Correctness}: is final answer in $\backslash\text{boxed}\{\}$?) alone & $0.544$ \\
Equal-weight average of all 6 rubrics ($r_1, \dots, r_6$) & $0.725$ \\
\bottomrule
\end{tabular}
\end{adjustbox}
\end{center}
Two findings stand out: (1)~explicitly averaging the parsed rubric scores outperforms the model's self-reported $\backslash\text{boxed}\{\}$ summary score ($0.725$ vs.\ $0.697$, $+2.8\text{ pp}$), and (2)~Rubric~5 (\texttt{Formatting Correctness}) is nearly uninformative ($0.544$) because almost every candidate solution encloses its final number in $\backslash\text{boxed}\{\}$ regardless of mathematical correctness. Rather than hand-picking rubrics, our math grader therefore scores with the parsed rubric scores and learns their weights online from the clean--damaged margin (Section~\ref{sec:weight_estimation}), so that uninformative rubrics such as Rubric~5 cannot dominate the score; it falls back to the $\backslash\text{boxed}\{\}$ score only if the six rubric lines fail to parse.

\subsection{Experimental Setup}
\label{sec:math_setup}

\paragraph{Common training setup.} Every method fine-tunes \texttt{Qwen/Qwen3-1.7B} (thinking mode on) with LoRA (rank 64, $\alpha=128$, all linear layers) on OpenThoughts math problems~\cite{openthoughts2025} (\path{siyanzhao/Openthoughts_math_30k_opsd}, the subset released with OPSD~\cite{zhao2026opsd}) for 80 steps. Each step samples 16 problems $\times$ 8 answers (128 answers per step; 1,280 problems over training), with learning rate $10^{-5}$ (5 warm-up steps, cosine decay), gradient clipping 0.1, a low-variance KL loss ($\beta_{\text{KL}} = 0.1$, Eq.~\ref{eq:grpo_kl_loss}), training temperature 1.0, and answers of up to 32,768 tokens. Each method is trained with 3 independent seeds on 4 GPUs (A100-80GB or H100-80GB). Appendix~\ref{app:math_gemma} uses the same recipe for a cross-model check on \texttt{Gemma-4-E2B-it}.

\paragraph{Baselines.}
\begin{itemize}[leftmargin=1.5em]
    \item \textbf{GRPO}~\cite{shao2024deepseekmath}: reward 1 if the last \texttt{\textbackslash boxed\{\}} answer matches the reference under \texttt{math\_verify}, else 0.
    \item \textbf{GRPO + exact format}: a label-free control in the spirit of spurious-reward RLVR~\cite{shao2025spurious}---reward 1 if the answer contains a non-empty \texttt{\textbackslash boxed\{\}} and is not truncated, else 0.
    \item \textbf{GRPO + format 16K}: like the exact-format control, but answers of 16,384 tokens or more also receive 0 (label-free).
    \item \textbf{GRPO + length penalty}: the GRPO reward plus the Kimi k1.5 length reward~\cite{kimi2025k15} over the 8 answers to each problem, from step 1. \textbf{GRPO + delayed length penalty}: the same length reward from step 41 onward.
\end{itemize}

The two format-only controls address the known effect that format-only rewards can raise the math scores of \texttt{Qwen} models~\cite{shao2025spurious}; the two length-penalty controls serve the accuracy-vs.-token-limit analysis (Figure~\ref{fig:math_tokenlimit}).

\paragraph{Evaluation.} We test on AIME 2024, 2025, and 2026 (30 problems each; 90 in total) with 12 samples per problem ($T=1.0$, top-p 0.95, up to 38,912 new tokens, thinking on), grade the last \texttt{\textbackslash boxed\{\}} with \texttt{math\_verify}\footnote{\url{https://github.com/huggingface/Math-Verify}}, and report avg@12, the percentage of correct answers over all 12 samples per problem. Our main results use the final step-80 checkpoint, which involves no checkpoint selection. Appendix~\ref{app:math_ckpt} adds two selected checkpoints: the best step on a quick AIME 2026 check (``AIME26-picked''; scored on AIME 2024+2025 only, because AIME 2026 was used to pick it) and the best step on AMC 2023 (``AMC23-picked''; held out). AIME 2024+2025 (60 problems) is never used to pick a checkpoint and is therefore a clean test for all three choices. Tables report the mean $\pm$ SD over 3 seeds; differences use a paired bootstrap over problems of the seed means, with 95\% intervals. Section~\ref{sec:math_newsets} adds newer competitions with the same sampling and grading.

\subsection{No Ground-Truth Labels Needed}
\label{sec:math_labelfree}

The ``GT labels?'' column of Table~\ref{tab:math_scores} records which methods need ground-truth labels. GRPO and both length-penalty variants reward an answer only if \texttt{math\_verify} matches it to the problem's reference answer, so every training problem must come with a verified label. The two format-only controls need no labels, but their reward checks only the format of an answer. Our method needs no labels for a different reason: the grader's reward is computed entirely from the model's own critiques of two copies of its own solution---the clean copy and a copy into which $\mathcal{M}_{\text{cog}}$ has injected an error.
\begin{itemize}[leftmargin=1.5em]
    \item \textbf{The supervision is a known damage.} Whether or not the original solution is correct, the damaged copy should not score higher than its source, and we know where the damage was injected; so the grader can be rewarded for the margin $s_{\text{clean}} - s_{\text{noisy}}$ and for locating the damaged step without knowing the answer.
    \item \textbf{No ground-truth label enters anywhere.} No reference answer, external verifier, or human judgment enters any reward, and the rubric weights are fitted to the clean--damaged score margin rather than to labels (Section~\ref{sec:weight_estimation}). The \texttt{Qwen3-1.7B} method never rewards answers; the \texttt{Gemma-4-E2B-it} variant in Appendix~\ref{app:math_gemma} additionally rewards answers that a confident majority of the model's own samples agree on---a self-consistency signal, not a label. Reference answers are used only to score the test sets.
    \item \textbf{Caveat.} All methods train on the same OpenThoughts problems, which do come with reference answers; our method simply never reads them. We have not yet trained on a genuinely unlabeled problem pool.
\end{itemize}

\subsection{Improved Problem-Solving Accuracy on \texttt{Qwen3-1.7B}}
\label{sec:math_results}

\begin{table}[tbp]
\centering
\caption{\textbf{Case~I problem-solving accuracy} (\texttt{Qwen3-1.7B}, final step-80 checkpoint, 3 training seeds): avg@12 in \% (each problem answered 12 times), mean $\pm$ SD over seeds; the untrained model is a single model. ``GT labels?'' indicates whether any training reward uses reference answers. AIME 2024+2025 is never used for checkpoint selection. Bold = best per column.}
\label{tab:math_scores}
\vspace{4pt}
\begin{adjustbox}{max width=\textwidth}
\begin{tabular}{lcccccc}
\toprule
 & & \multicolumn{3}{c}{\textbf{AIME, per year (30 problems each)}} & \multicolumn{2}{c}{\textbf{AIME, combined}} \\
\cmidrule(lr){3-5} \cmidrule(lr){6-7}
\textbf{Method} & \textbf{\shortstack{GT\\labels?}} & \textbf{2024} & \textbf{2025} & \textbf{2026} & \textbf{\shortstack{2024--2026\\(90)}} & \textbf{\shortstack{2024+2025\\(60, held out)}} \\
\midrule
Untrained & -- & 49.44 & 36.94 & 37.50 & 41.30 & 43.19 \\
\midrule
GRPO & Yes & 50.37\,{\scriptsize$\pm$1.42} & 35.37\,{\scriptsize$\pm$2.26} & 38.15\,{\scriptsize$\pm$1.12} & 41.30\,{\scriptsize$\pm$0.61} & 42.87\,{\scriptsize$\pm$0.45} \\
GRPO + length penalty & Yes & 46.20\,{\scriptsize$\pm$2.81} & 33.52\,{\scriptsize$\pm$1.25} & 37.41\,{\scriptsize$\pm$1.40} & 39.04\,{\scriptsize$\pm$0.23} & 39.86\,{\scriptsize$\pm$0.87} \\
GRPO + delayed length penalty & Yes & 46.11\,{\scriptsize$\pm$3.41} & 34.54\,{\scriptsize$\pm$2.70} & 37.32\,{\scriptsize$\pm$1.53} & 39.32\,{\scriptsize$\pm$1.39} & 40.32\,{\scriptsize$\pm$2.13} \\
GRPO + format 16K & No & 50.37\,{\scriptsize$\pm$1.70} & 35.19\,{\scriptsize$\pm$0.16} & 39.44\,{\scriptsize$\pm$0.74} & 41.67\,{\scriptsize$\pm$0.83} & 42.78\,{\scriptsize$\pm$0.91} \\
GRPO + exact format & No & 48.70\,{\scriptsize$\pm$1.97} & 35.65\,{\scriptsize$\pm$2.36} & 38.52\,{\scriptsize$\pm$1.05} & 40.96\,{\scriptsize$\pm$1.32} & 42.18\,{\scriptsize$\pm$2.09} \\
\midrule
\textbf{Ours} (grader training) & No & \textbf{53.70}\,{\scriptsize$\pm$0.85} & \textbf{43.06}\,{\scriptsize$\pm$0.28} & \textbf{44.72}\,{\scriptsize$\pm$1.27} & \textbf{47.16}\,{\scriptsize$\pm$0.54} & \textbf{48.38}\,{\scriptsize$\pm$0.40} \\
\bottomrule
\end{tabular}
\end{adjustbox}
\end{table}

\begin{table}[tbp]
\centering
\caption{\textbf{Case~I differences} in pp at step 80 (\texttt{Qwen3-1.7B}). Paired bootstrap over problems of the 3-seed means, 95\% intervals: all twelve intervals (against GRPO, the four GRPO-family controls, and the single untrained model) exclude zero. For the untrained row, all 3 training seeds also score above the untrained model.}
\label{tab:math_diff}
\vspace{4pt}
\small
\begin{adjustbox}{max width=\textwidth}
\begin{tabular}{lcc}
\toprule
\textbf{Comparison (step 80)} & \textbf{AIME 2024--2026 (90)} & \textbf{AIME 2024+2025 (60, held out)} \\
\midrule
Ours $-$ GRPO & +5.86 [+3.70, +8.12] & +5.51 [+2.69, +8.47] \\
Ours $-$ GRPO + length penalty & +8.12 [+5.65, +10.68] & +8.52 [+5.46, +11.99] \\
Ours $-$ GRPO + delayed length penalty & +7.84 [+5.43, +10.34] & +8.06 [+5.05, +11.30] \\
Ours $-$ GRPO + format 16K & +5.49 [+3.52, +7.56] & +5.60 [+3.15, +8.38] \\
Ours $-$ GRPO + exact format & +6.20 [+4.20, +8.36] & +6.20 [+3.80, +8.89] \\
Ours $-$ untrained & +5.86 [+3.09, +8.77] \enspace {\small (3/3 seeds higher)} & +5.19 [+1.85, +8.89] \enspace {\small (3/3 seeds higher)} \\
\bottomrule
\end{tabular}
\end{adjustbox}
\end{table}

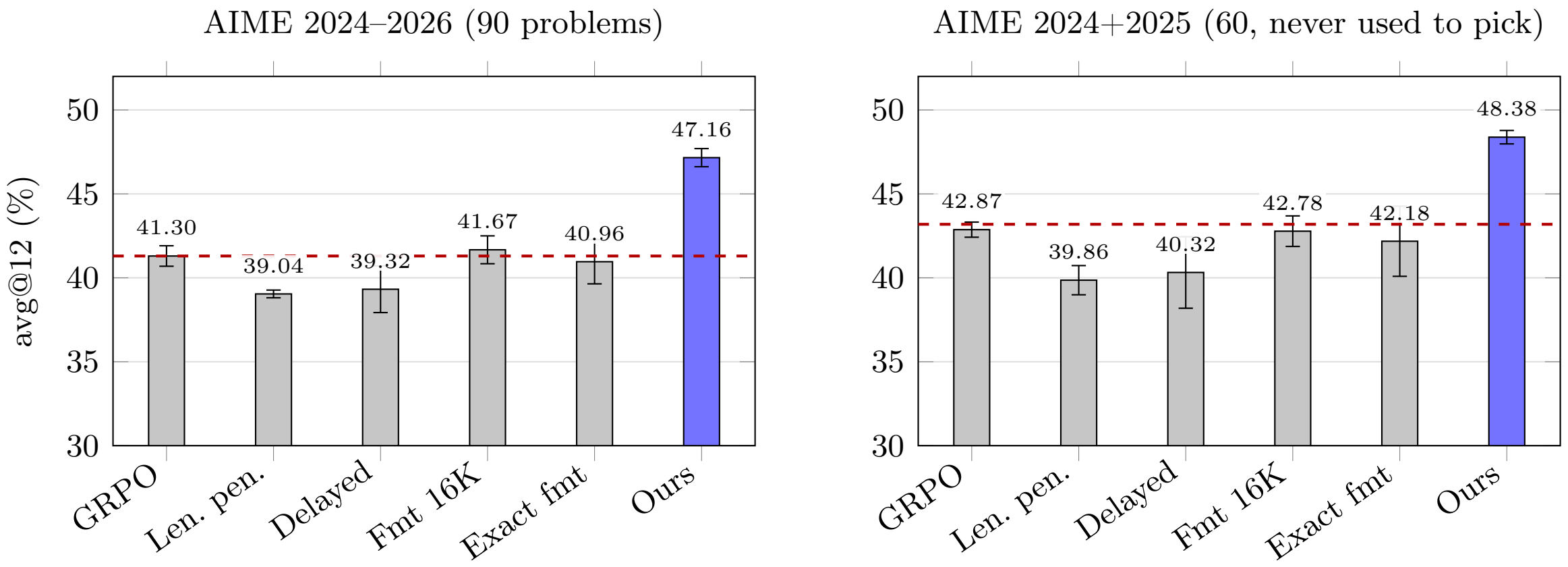
\begin{figure}[tbp]
\centering
\begin{tikzpicture}
\begin{groupplot}[group style={group size=2 by 1, horizontal sep=1.6cm},
  width=0.47\textwidth, height=5.2cm, ybar, /pgf/bar width=10pt, ymin=30, ymax=52,
  xtick={GRPO,Len.\ pen.,Delayed,Fmt 16K,Exact fmt,Ours}, symbolic x coords={GRPO,Len.\ pen.,Delayed,Fmt 16K,Exact fmt,Ours}, x tick label style={rotate=35, anchor=east},
  x tick label style={font=\footnotesize}, ylabel style={font=\footnotesize}, yticklabel style={font=\footnotesize},
  enlarge x limits=0.1, ymajorgrids, grid style={gray!25},
  nodes near coords, every node near coord/.append style={font=\tiny, yshift=5pt, fill=white, fill opacity=0.92, text opacity=1, inner sep=0.8pt, /pgf/number format/.cd, fixed, fixed zerofill, precision=2},
  nodes near coords align={vertical},
  error bars/y dir=both, error bars/y explicit]
\nextgroupplot[title={\footnotesize AIME 2024--2026 (90 problems)}, ylabel={avg@12 (\%)}]
\addplot[fill=gray!45, draw=black, bar shift=0pt] coordinates {(GRPO,41.30) +- (0,0.61) (Len.\ pen.,39.04) +- (0,0.23) (Delayed,39.32) +- (0,1.39) (Fmt 16K,41.67) +- (0,0.83) (Exact fmt,40.96) +- (0,1.32)};
\addplot[fill=blue!55, draw=black, bar shift=0pt] coordinates {(Ours,47.16) +- (0,0.54)};
\draw[dashed, red!70!black, thick] ({rel axis cs:0,0} |- {axis cs:GRPO,41.30}) -- ({rel axis cs:1,0} |- {axis cs:GRPO,41.30});
\nextgroupplot[title={\footnotesize AIME 2024+2025 (60, never used to pick)}]
\addplot[fill=gray!45, draw=black, bar shift=0pt] coordinates {(GRPO,42.87) +- (0,0.45) (Len.\ pen.,39.86) +- (0,0.87) (Delayed,40.32) +- (0,2.13) (Fmt 16K,42.78) +- (0,0.91) (Exact fmt,42.18) +- (0,2.09)};
\addplot[fill=blue!55, draw=black, bar shift=0pt] coordinates {(Ours,48.38) +- (0,0.40)};
\draw[dashed, red!70!black, thick] ({rel axis cs:0,0} |- {axis cs:GRPO,43.19}) -- ({rel axis cs:1,0} |- {axis cs:GRPO,43.19});
\end{groupplot}
\end{tikzpicture}
\caption{\textbf{Case~I accuracy at step 80} (\texttt{Qwen3-1.7B}; bars = mean of 3 training seeds, error bars = $\pm$1 SD; dashed red line = the untrained model, one model: 41.30\% and 43.19\%). Gray: GRPO and the four GRPO-family controls (GRPO and the two length-penalty variants use ground-truth labels; the two format controls do not); blue: our label-free grader training. The y-axis starts at 30\%.}
\label{fig:math_bars}
\end{figure}

Tables~\ref{tab:math_scores} and~\ref{tab:math_diff} and Figure~\ref{fig:math_bars} summarize the step-80 results.
\begin{enumerate}[leftmargin=1.8em]
    \item \textbf{Ground-truth GRPO does not move the model.} After 80 steps, GRPO scores $41.30 \pm 0.61\%$ on the 90 problems---exactly the untrained model's 41.30\%---and $42.87 \pm 0.45\%$ vs.\ 43.19\% on AIME 2024+2025. None of the four GRPO-family controls does better: the length penalty is significantly \emph{worse} than GRPO ($-2.25$ pp), the delayed length penalty is worse as well ($-1.98$ pp), and the two label-free format rewards are statistically indistinguishable from GRPO.
    \item \textbf{Label-free grader training adds about 6 points.} Our method reaches $47.16 \pm 0.54\%$ on the 90 problems, \textbf{+5.86 pp} over GRPO and the untrained model, and $48.38 \pm 0.40\%$ on the held-out AIME 2024+2025, \textbf{+5.51 pp} over GRPO and \textbf{+5.19 pp} over the untrained model; against the four GRPO-family controls the gains are +5.49 to +8.12 pp on the 90 problems. All twelve paired 95\% intervals in Table~\ref{tab:math_diff}---against GRPO, all four GRPO-family controls, and the untrained model---exclude zero, meaning our method is significantly better than both the untrained model and every baseline. All 3 of our runs score above the untrained model on both test sets, and each of them (lowest: 46.76\%) also scores above every one of the 15 baseline runs (5 methods $\times$ 3 seeds; highest: 42.50\%) on the 90 problems.
    \item \textbf{Gains on every test year.} Our method improves over the untrained model on each year separately: AIME 2024 by +4.3 pp (53.70\% vs.\ 49.44\%), AIME 2025 by +6.1 pp (43.06\% vs.\ 36.94\%), and AIME 2026 by +7.2 pp (44.72\% vs.\ 37.50\%), whereas GRPO stays within 1.6 pp of the untrained model on every year. Because the step-80 checkpoint involves no selection, these gains are not an artifact of picking checkpoints on the test set.
    \item \textbf{Robust to checkpoint selection.} The gains over GRPO also hold at the test-selected AIME26-picked checkpoint (+6.81 pp, scored on AIME 2024+2025) and at the held-out AMC23-picked checkpoint (+4.81 pp); all six comparisons with GRPO (3 checkpoint choices $\times$ 2 test sets) are significant (Appendix~\ref{app:math_ckpt}). Appendix~\ref{app:math_ablation} shows how each component of the grader training contributes.
\end{enumerate}

\paragraph{Consistency with published baselines.} OPSD~\cite{zhao2026opsd}, which trains \texttt{Qwen3-1.7B} on the same OpenThoughts subset and also reports avg@12 at temperature 1.0 with a 38K-token limit, reports 51.5\%/36.7\% (untrained) and 51.1\%/38.3\% (GRPO, peak within 500 steps) on AIME 2024/2025, close to our 49.44\%/36.94\% and 50.37\%/35.37\%: in both studies, outcome-supervised GRPO barely moves this model. OPSD itself reaches 57.2\%/43.9\% at its best checkpoint, but it distills from the model conditioned on verified reference solutions---exactly the labels our method does without.

\begin{figure}[tbp]
\centering
\begin{tikzpicture}
\begin{axis}[width=0.9\textwidth, height=7cm, xmin=4, xmax=39, ymin=0, ymax=50,
  xlabel={Token limit per answer (thousands)}, ylabel={AIME 2024--2026 accuracy (\%)},
  legend pos=south east, legend style={font=\footnotesize}, ymajorgrids, xmajorgrids, grid style={gray!20},
  tick label style={font=\footnotesize}, label style={font=\footnotesize}]
\addplot[draw=none, fill=blue!20, forget plot] coordinates {(4.000,1.9) (4.362,3.3) (4.757,3.9) (5.187,4.8) (5.657,5.9) (6.169,7.3) (6.727,8.3) (7.336,10.1) (8.000,11.8) (8.724,13.6) (9.514,16.9) (10.375,20.7) (11.314,23.1) (12.338,26.1) (13.454,29.1) (14.672,31.6) (16.000,34.5) (17.448,37.3) (19.027,39.6) (20.749,41.0) (22.627,43.0) (24.675,44.3) (26.909,45.5) (29.344,46.6) (32.000,47.1) (34.896,47.5) (38.055,47.7) (38.912,47.7) (38.912,46.7) (38.055,46.7) (34.896,46.5) (32.000,45.5) (29.344,44.6) (26.909,43.9) (24.675,42.5) (22.627,40.6) (20.749,38.8) (19.027,37.0) (17.448,35.9) (16.000,32.9) (14.672,31.0) (13.454,27.7) (12.338,23.9) (11.314,20.7) (10.375,17.7) (9.514,15.3) (8.724,12.0) (8.000,10.4) (7.336,9.1) (6.727,7.5) (6.169,6.7) (5.657,5.1) (5.187,4.4) (4.757,2.9) (4.362,2.1) (4.000,1.5)} -- cycle;
\addplot[blue!70!black, very thick, mark=*, mark size=1.2pt] coordinates {(4.000,1.7) (4.362,2.7) (4.757,3.4) (5.187,4.6) (5.657,5.5) (6.169,7.0) (6.727,7.9) (7.336,9.6) (8.000,11.1) (8.724,12.8) (9.514,16.1) (10.375,19.2) (11.314,21.9) (12.338,25.0) (13.454,28.4) (14.672,31.3) (16.000,33.7) (17.448,36.6) (19.027,38.3) (20.749,39.9) (22.627,41.8) (24.675,43.4) (26.909,44.7) (29.344,45.6) (32.000,46.3) (34.896,47.0) (38.055,47.2) (38.912,47.2)};
\addlegendentry{Ours (grader training)}
\addplot[black, thick, mark=square*, mark size=1pt] coordinates {(4.000,5.6) (4.362,6.6) (4.757,7.9) (5.187,9.1) (5.657,10.2) (6.169,12.0) (6.727,13.9) (7.336,15.9) (8.000,18.5) (8.724,21.0) (9.514,23.7) (10.375,26.2) (11.314,28.5) (12.338,30.1) (13.454,31.9) (14.672,33.5) (16.000,34.8) (17.448,36.0) (19.027,37.3) (20.749,38.3) (22.627,39.4) (24.675,39.8) (26.909,40.4) (29.344,40.8) (32.000,41.1) (34.896,41.2) (38.055,41.3) (38.912,41.3)};
\addlegendentry{GRPO}
\addplot[orange!80!black, thick, dashed] coordinates {(4.000,8.5) (4.362,9.9) (4.757,11.2) (5.187,12.8) (5.657,14.7) (6.169,16.9) (6.727,19.4) (7.336,20.6) (8.000,22.9) (8.724,24.8) (9.514,26.5) (10.375,27.7) (11.314,29.1) (12.338,30.4) (13.454,31.5) (14.672,32.8) (16.000,33.8) (17.448,34.7) (19.027,35.5) (20.749,36.6) (22.627,37.6) (24.675,38.0) (26.909,38.4) (29.344,38.6) (32.000,38.9) (34.896,39.0) (38.055,39.0) (38.912,39.0)};
\addlegendentry{GRPO + length penalty}
\addplot[red!70!black, thick, loosely dashed] coordinates {(4.000,8.2) (4.362,9.3) (4.757,10.8) (5.187,12.5) (5.657,13.8) (6.169,16.1) (6.727,18.6) (7.336,21.1) (8.000,23.0) (8.724,24.9) (9.514,26.4) (10.375,28.1) (11.314,29.9) (12.338,31.5) (13.454,32.6) (14.672,33.8) (16.000,34.8) (17.448,35.5) (19.027,36.3) (20.749,37.4) (22.627,38.0) (24.675,38.6) (26.909,39.0) (29.344,39.0) (32.000,39.2) (34.896,39.3) (38.055,39.3) (38.912,39.3)};
\addlegendentry{GRPO + delayed length penalty}
\addplot[green!50!black, thick, dotted] coordinates {(4.000,5.7) (4.362,6.7) (4.757,7.7) (5.187,9.1) (5.657,10.3) (6.169,11.7) (6.727,13.9) (7.336,16.2) (8.000,18.1) (8.724,20.8) (9.514,23.1) (10.375,25.2) (11.314,27.2) (12.338,29.2) (13.454,30.3) (14.672,32.5) (16.000,33.9) (17.448,35.2) (19.027,36.8) (20.749,37.7) (22.627,38.9) (24.675,39.6) (26.909,40.1) (29.344,40.5) (32.000,40.7) (34.896,40.9) (38.055,40.9) (38.912,41.0)};
\addlegendentry{GRPO + exact format}
\addplot[violet, thick, densely dashed] coordinates {(4.000,5.3) (4.362,6.7) (4.757,7.6) (5.187,9.0) (5.657,10.4) (6.169,11.9) (6.727,13.6) (7.336,16.0) (8.000,18.5) (8.724,21.4) (9.514,24.0) (10.375,26.2) (11.314,28.0) (12.338,29.7) (13.454,31.5) (14.672,33.3) (16.000,34.5) (17.448,36.1) (19.027,37.3) (20.749,38.5) (22.627,39.4) (24.675,40.3) (26.909,40.9) (29.344,41.4) (32.000,41.6) (34.896,41.6) (38.055,41.7) (38.912,41.7)};
\addlegendentry{GRPO + format 16K}
\addplot[gray, thick, dashdotted] coordinates {(4.000,5.8) (4.362,6.5) (4.757,7.8) (5.187,9.2) (5.657,10.1) (6.169,11.4) (6.727,13.7) (7.336,15.7) (8.000,17.9) (8.724,20.0) (9.514,22.0) (10.375,24.4) (11.314,26.6) (12.338,28.1) (13.454,29.7) (14.672,31.4) (16.000,33.1) (17.448,35.3) (19.027,36.3) (20.749,37.4) (22.627,38.5) (24.675,39.2) (26.909,40.1) (29.344,40.6) (32.000,41.1) (34.896,41.2) (38.055,41.3) (38.912,41.3)};
\addlegendentry{Untrained}
\draw[gray, densely dotted] (axis cs:38.912,0) -- (axis cs:38.912,50);
\end{axis}
\end{tikzpicture}
\caption{\textbf{Accuracy vs.\ token limit} on AIME 2024+2025+2026 at step 80 (\texttt{Qwen3-1.7B}; mean of 3 training seeds; the untrained model is one model). Every answer is cut at the token limit and then graded; the dotted vertical line marks the full 38,912-token budget of Table~\ref{tab:math_scores}. Shaded: $\pm$1 SD over seeds for ours (baseline bands omitted for readability).}
\label{fig:math_tokenlimit}
\end{figure}
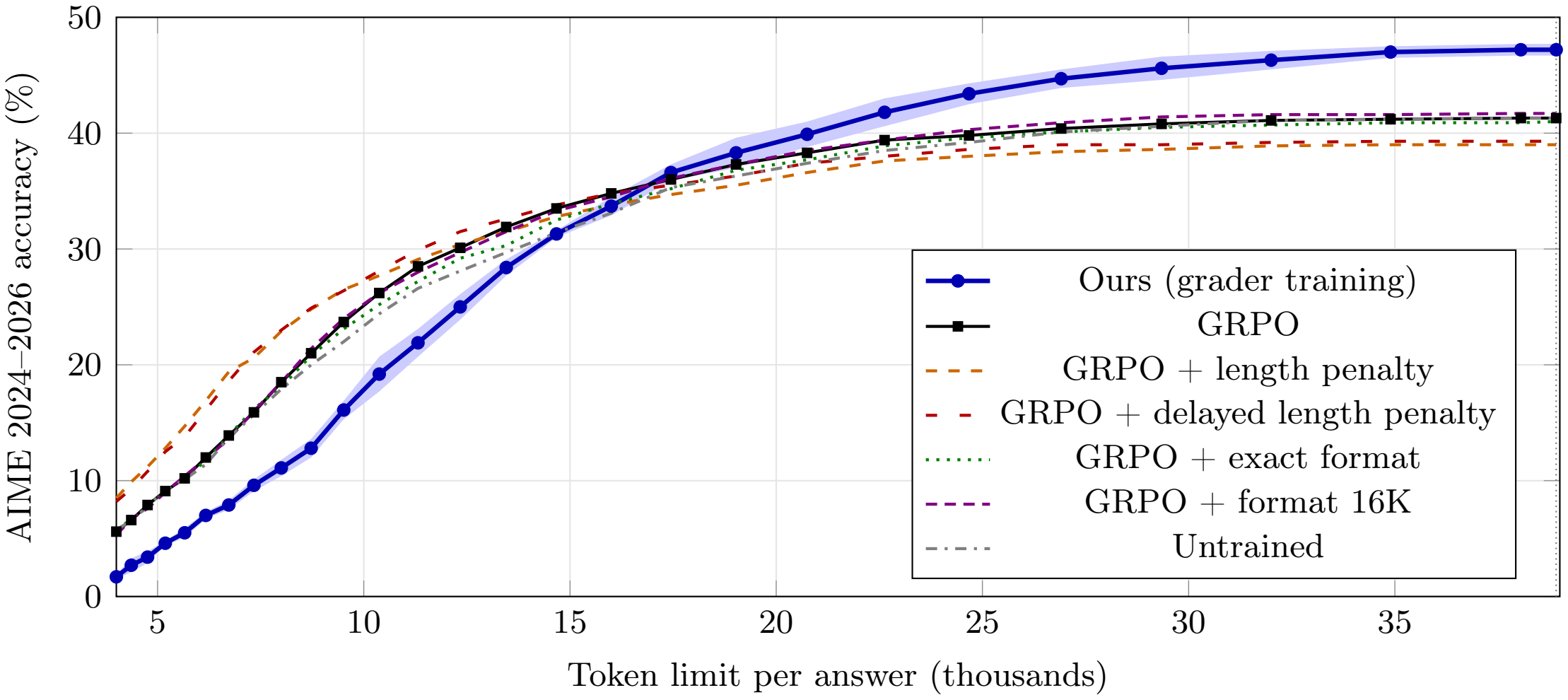

\paragraph{What changes in the solutions.} We believe that practicing grading carries over into more self-checking while solving. Consistent with this, our models say ``wait'' about two thirds (66\%) more often than GRPO in their reasoning (111 vs.\ 67 times per answer on AIME 2024--2026, mean of 3 seeds; untrained 68) and write longer solutions (20.7K vs.\ 17.9K tokens per answer; untrained 18.1K). Figure~\ref{fig:math_tokenlimit} shows what this means under a token budget: when every answer is cut at a fixed token limit and then graded, a model that checks its work longer writes its final boxed answer later, so it can lose at small limits and gains once the limit is large enough for its answers to fit. This is what we observe: our models are less accurate than every baseline at limits up to about 14.7K tokens and more accurate than every baseline from about 17.4K tokens on. The two length-penalty variants illustrate the opposite trade-off: they are the most accurate methods at limits up to about 12K tokens (they write 16.8K and 16.2K tokens per answer) but less accurate than GRPO at the full budget (39.04\% and 39.32\% vs.\ 41.30\%; $-2.25$ pp, significant, for the length penalty). Our models reach GRPO's full-budget accuracy (41.30\%) at a limit of about 22.6K tokens (41.8\%). Unlike in the open-ended alignment and QA regimes of Cases~II and~III (Sections~\ref{sec:hs2_tokens} and~\ref{sec:musique_ood}), the math models do not write fewer tokens per answer at inference time; their advantage is higher problem-solving accuracy.

\subsection{Newer Competitions: HMMT 2025 and Math Prize for Girls 2025--2026}
\label{sec:math_newsets}

\begin{table}[tbp]
\centering
\caption{\textbf{Case~I on newer competitions} (\texttt{Qwen3-1.7B}, 3 training seeds, strict grading): accuracy (\%) at the three checkpoint choices (step 80 / AIME26-picked / AMC23-picked), mean over seeds; HMMT uses avg@12, Math Prize for Girls (MPFG) avg@16. The untrained model is one model. Last row: ours minus GRPO in pp; $^{*}$ = paired bootstrap 95\% interval over problems excludes zero. $^{\ddagger}$For GRPO at step 80 the two MPFG contests were evaluated in separate runs, for ours in one run.}
\label{tab:math_newsets}
\vspace{4pt}
\begin{adjustbox}{max width=\textwidth}
\begin{tabular}{lccc}
\toprule
\textbf{Method} & \textbf{GT labels?} & \textbf{HMMT Feb.\ 2025 (30)} & \textbf{MPFG 2025+2026 (38)} \\
\midrule
Untrained & -- & 24.44 & 41.94 \\
GRPO & Yes & 22.69 / 24.07 / 23.06 & 42.32 / 42.65 / 42.32 \\
GRPO + length penalty & Yes & 24.35 / 23.89 / 23.15 & 41.61 / 41.45 / 40.90 \\
GRPO + delayed length penalty & Yes & 22.22 / 23.15 / 22.22 & 41.61 / 41.78 / 40.57 \\
GRPO + format 16K & No & 23.89 / 22.87 / 24.26 & 41.34 / 42.27 / 41.28 \\
GRPO + exact format & No & 24.54 / 23.43 / 22.78 & 41.78 / 42.32 / 41.83 \\
\textbf{Ours} (grader training) & No & \textbf{26.30} / \textbf{26.85} / \textbf{27.13} & \textbf{45.50} / \textbf{44.85} / \textbf{45.39} \\
\midrule
Ours $-$ GRPO & & +3.61$^{*}$ / +2.78$^{*}$ / +4.07$^{*}$ & +3.18$^{*\ddagger}$ / +2.19 / +3.07$^{*}$ \\
\bottomrule
\end{tabular}
\end{adjustbox}
\end{table}

To check that the AIME gains carry over to other competitions, we also tested every run on HMMT February 2025 (30 problems, 12 samples each) and the Math Prize for Girls (MPFG) 2025 and 2026 contests (16 samples each), with the same sampling and grading. Both MPFG contests (12 October 2025 and 11 October 2026) took place after Qwen3's release, so their problems cannot be in its training data; HMMT February 2025 was held before the release. Each MPFG contest has 20 problems (40 in total across 2025 and 2026). For MPFG 2025 (20 problems) we use the official answer key; MPFG 2026 had no official key when we evaluated it, so we constructed and independently re-verified keys for all 20 problems and excluded two (P12 and P20) whose answers were ambiguous, yielding 38 scored problems (20 from 2025 and 18 from 2026). Table~\ref{tab:math_newsets} reports all three checkpoint choices.

\paragraph{HMMT 2025.} Our method beats GRPO significantly at all three checkpoint choices (+2.78 to +4.07 pp; 26.30--27.13\% vs.\ 22.69--24.07\%). At step 80 it also scores above the untrained model and all four GRPO-family controls (22.22--24.54\%); with 30 problems, the differences to the untrained model and the exact-format control (+1.85 and +1.76 pp) are not significant.

\paragraph{Math Prize for Girls.} On the 38 post-release MPFG problems, our method reaches 45.50\% at step 80, versus 42.32\% for GRPO, 41.94\% for the untrained model, and 41.34--41.78\% for the four GRPO-family controls. It is significantly better than GRPO at step 80 and at the AMC23-picked checkpoint (+3.18 and +3.07 pp), and higher but not significantly so at the AIME26-picked checkpoint (+2.19 pp).

\paragraph{The gains are not a formatting effect.} On \texttt{Qwen} models, rewards that only fix the answer format, or are even spurious, are known to raise math scores~\cite{shao2025spurious}. Our two label-free format controls, whose rewards only check that a non-empty boxed answer is present and not truncated (format 16K: and shorter than 16,384 tokens), do not improve over the untrained model in our setting (AIME 2024--2026: 40.96\% and 41.67\% vs.\ 41.30\%; both statistically indistinguishable from GRPO), while our method gains about 6 points, so our gain is not just formatting. Lenient re-grading of our final method, which also reads unboxed final answers, leaves its accuracy unchanged ($47.16 \pm 0.54\%$; only 19--28 of 1,080 answers per seed are unboxed, and none of them becomes correct).

\subsection{Robustness to Test-Time Sampling}
\label{sec:math_sampling}

\begin{table}[tbp]
\centering
\caption{Step-80 models re-tested with Qwen3's recommended thinking-mode sampling ($T=0.6$, top-p 0.95, top-k 20, min-p 0): AIME 2024--2026 avg@12 (\%), mean $\pm$ SD over 3 seeds; our default sampling in parentheses.}
\label{tab:math_qwenrec}
\vspace{4pt}
\small
\begin{tabular}{lcc}
\toprule
\textbf{Method} & \textbf{Qwen3-recommended sampling} & \textbf{(Our sampling)} \\
\midrule
Untrained & 38.70 & (41.30) \\
GRPO & 40.12\,$\pm$\,1.35 & (41.30) \\
GRPO + length penalty & 39.38\,$\pm$\,0.88 & (39.04) \\
GRPO + format 16K & 40.25\,$\pm$\,0.74 & (41.67) \\
GRPO + exact format & 39.97\,$\pm$\,1.57 & (40.96) \\
\textbf{Ours} (grader training) & 45.52\,$\pm$\,1.07 & (47.16) \\
\bottomrule
\end{tabular}
\end{table}

Re-testing the step-80 models with Qwen3's officially recommended thinking-mode sampling~\cite{qwen3} changes the baselines' scores by $-2.6$ to $+0.3$ points, and no baseline is significantly better than the untrained model under it (Table~\ref{tab:math_qwenrec}). Our final method scores $45.52 \pm 1.07\%$ under this sampling, staying significantly ahead of the untrained model and every baseline ($+5.27$ to $+6.82$~pp); the earlier versions of our method in Appendix~\ref{app:math_ablation} also stay significantly ahead under this sampling. For a cross-model check on \texttt{Gemma-4-E2B-it}, see Appendix~\ref{app:math_gemma}.

\FloatBarrier
\section{Case Study II: Preference Alignment on HelpSteer2}
\label{sec:exp_helpsteer}

Having shown in Case~I that label-free grader training improves mathematical problem solving, we now turn to open-ended preference alignment on HelpSteer2 using our \textbf{Composite Single-Side (CSS) metric} (Section~\ref{sec:rubrics}), which aggregates six single-side rubric dimensions (\texttt{Helpfulness}, \texttt{Correctness}, \texttt{Coherence}, \texttt{Complexity}, \texttt{Concise}, and \texttt{Wordy}). In this setting, we ask four questions:
(i)~can critic-only Self-Critic RL---which never updates response tokens---match DPO's downstream generation quality while mapping the critic--generator trade-off across a $30\times$ KL sweep;
(ii)~does grading-only training improve \emph{inference-time token efficiency}, and at what training-side compute cost;
(iii)~how does out-of-domain generalization transfer to far-OOD multi-hop QA under zero-retraining inference-time formatting fixes; and
(iv)~which effects transfer across model families?
Sections~\ref{sec:hs2_setup}--\ref{sec:hs2_musique_ood} present a controlled 37-run study (224 intermediate and final core checkpoints---54 DPO plus 170 Self-Critic---alongside 219 OOD MuSiQue checkpoints and inference-time formatting fixes) on \texttt{Qwen/Qwen3-1.7B}, and Appendix~\ref{app:hs2_gemma} replicates the protocol on \texttt{google/gemma-4-E2B-it} (17 runs, 58 core checkpoints, plus 35 after-fix checkpoints).

\subsection{Experimental Setup}
\label{sec:hs2_setup}

\paragraph{Training runs.} All \texttt{Qwen/Qwen3-1.7B} runs perform full-parameter fine-tuning for 3 epochs on identical HelpSteer2-Preference pairs (Table~\ref{tab:hs2_setup}):
\begin{itemize}[leftmargin=1.5em]
    \item \textbf{DPO $\beta$ sweep (9 runs):} Preference-strength-weighted DPO across $\beta \in \{1,\allowbreak 0.5,\allowbreak 0.1,\allowbreak 0.05,\allowbreak 0.02,\allowbreak 0.01,\allowbreak 0.005,\allowbreak 0.002,\allowbreak 0.001\}$ (1 run per $\beta$), evaluated at five intermediate steps (100, 106, 200, 212, 300) plus the final step 318 (54 checkpoints: 45 intermediate and 9 final).
    \item \textbf{CSS Self-Critic KL sweep (28 runs):} Critic-only GRPO (with answer-generation gradients disabled) optimizing the six-rubric CSS metric $S_{\text{CSS}}(c;\boldsymbol{w})$ (Eq.~\ref{eq:hs2_css}) with online simplex-EMA weights anchored to $\boldsymbol{w}_{\text{prior}}^{\text{CSS}} = (0.35, 0.25, 0.15, 0.15, 0.05, 0.05)$, $w_{\text{cal}}=0.2$, $w_{\text{con}}=0.8$, $w_{\text{attr}}=0.1$, no critic-length penalty, and $\beta_{\text{KL}}$ spanning a $30\times$ range across nine levels: $0.01$ (3 seeds), $0.03$ (3), $0.04$ (3), $0.05$ (3), $0.06$ (3), $0.08$ (5), $0.10$ (2), $0.20$ (3), and $0.30$ (3). Checkpoints are evaluated every 50 steps (steps 50--315) for $\beta_{\text{KL}}=0.03$ Seed~1 and $\beta_{\text{KL}}=0.05$ Seed~1 (14 checkpoints), and every 25 steps over steps 200--315 for the remaining 26 runs (156 checkpoints; 170 Self-Critic checkpoints---142 intermediate and 28 final---for 224 evaluated checkpoints in total, a $3.15\times$ larger candidate pool for Self-Critic than for DPO). Answer tokens never receive policy gradients.
\end{itemize}

\paragraph{Composite Single-Side (CSS) rubric specification.}
HelpSteer2 provides five single-side human attribute ratings on a $0\text{--}4$ scale for each response: \texttt{Helpfulness}, \texttt{Correctness}, \texttt{Coherence}, \texttt{Complexity}, and \texttt{Verbosity}. Because \texttt{Verbosity} is two-sided, with $v=2$ ideal, $v=0$ overly terse, and $v=4$ overly wordy, we decompose it into two unilateral rubrics: \texttt{Concise} mapping $v \in \{0,1,2,3,4\} \mapsto \{0, 0.5, 1, 1, 1\}$ and \texttt{Wordy} mapping $v \in \{4,3,2,1,0\} \mapsto \{0, 0.5, 1, 1, 1\}$, forming the six-metric suite $\mathcal{R}_{\text{CSS}} = \{\text{Helpfulness},\; \text{Correctness},\; \text{Coherence},\; \text{Complexity},\; \text{Concise},\; \text{Wordy}\}$. Each rubric is scored independently on the 5-point ordinal grid $\{0.0, 0.25, 0.5, 0.75, 1.0\}$ followed by an inline \texttt{<justification>...</justification>} tag, and calibrated against its corresponding human rating (\texttt{Complexity} against human complexity; \texttt{Concise} and \texttt{Wordy} against human verbosity). The six scores aggregate into the CSS metric
\begin{equation}
S_{\text{CSS}}(c; \boldsymbol{w}) = \sum_{m=1}^{6} w_m s_m(c),
\label{eq:hs2_css}
\end{equation}
where online simplex-EMA weights (Section~\ref{sec:weight_estimation}) are anchored to $\boldsymbol{w}_{\text{prior}}^{\text{CSS}}$ above, placing $60\%$ of the prior mass on core substance (\texttt{Helpfulness + Correctness}), $15\%$ each on \texttt{Coherence} and \texttt{Complexity}, and $10\%$ combined on \texttt{Concise + Wordy}.
\begin{table}[tbp]
\centering
\caption{Case~II setup: the 9-run DPO $\beta$ sweep vs.\ the 28-run Composite Single-Side (CSS) critic-only Self-Critic KL sweep (\texttt{Qwen3-1.7B}, identical HelpSteer2-Preference pairs, 3 epochs).}
\label{tab:hs2_setup}
\vspace{4pt}
\small
\begin{tabular}{>{\raggedright\arraybackslash}p{0.19\textwidth}>{\raggedright\arraybackslash}p{0.36\textwidth}>{\raggedright\arraybackslash}p{0.37\textwidth}}
\toprule
 & \textbf{DPO $\beta$ sweep (9 runs)} & \textbf{CSS Self-Critic (28 runs)} \\
\midrule
Objective & DPO loss on (chosen, rejected), weighted by annotated preference strength & Critic-only GRPO on CSS rubric critiques of both responses (Eq.~\ref{eq:hs2_css}; Eqs.~\ref{eq:hs2_cal}--\ref{eq:hs2_stage1_total}) \\
Tokens receiving gradient & Response tokens of the human pairs & Critique tokens only (answers are never trained) \\
Regularization & $\beta \in [0.001, 1]$ (9 levels, 1 seed each) & KL loss $\beta_{\text{KL}} \in [0.01, 0.30]$: $0.01$ (3 seeds), $0.03$ (3), $0.04$ (3), $0.05$ (3), $0.06$ (3), $0.08$ (5), $0.10$ (2), $0.20$ (3), $0.30$ (3) \\
Optimization & lr $5{\times}10^{-6}$ (10\% warm-up), 64 pairs/step, 318 steps & lr $5{\times}10^{-6}$, 64 pairs/step, 8 critiques per response, 315 steps \\
Preference classifier & Implicit reward $\beta\log\frac{\pi_\theta}{\pi_{\text{ref}}}$ (fp32); never ties & GenRM: 4 sampled critiques ($T=0.7$, thinking on) scored with the run's EMA weights; tie $=\tfrac{1}{2}$ \\
Training wall-clock (8 GPUs) & 11--12 min (H100); 21--22 min (A100-80GB) & 10.6--12.4 h (H100); 19.3--23.3 h (A100-80GB); 21.1--24.3 h (A100-40GB) \\
\bottomrule
\end{tabular}
\end{table}

\paragraph{Evaluation protocol.} We evaluate all policies across three axes with critic paths disabled at serving time:
(i)~\textbf{Held-out preference ranking} on 352 HelpSteer2 pairs using each method's native classifier, stratified by preference margin $|\Delta| \in \{1, 2, 3\}$ (159, 111, and 82 pairs).
(ii)~\textbf{Open-ended generation} (no system prompt, thinking enabled, greedy $T=0$) on HelpSteer2 held-out (351 prompts; length-controlled (LC) and raw win rates against human-chosen responses in both orders), MT-Bench (80 questions $\times$ 2 turns; 1--10 scale), and AlpacaEval~2.0 (805 prompts; LC win rate against GPT-4 Turbo), judged primarily by \texttt{claude-opus-4-8} after stripping \texttt{<think>} (with a 44-run, 222-checkpoint cross-judge validation using \texttt{gemini-4-carbon}~\cite{gemini4carbon} across both \texttt{Qwen3-1.7B} and \texttt{Gemma-4-E2B-it} in Appendix~\ref{app:hs2_cross_judge}).
(iii)~\textbf{Out-of-domain generalization} across the prompt semantic-similarity spectrum and multi-hop QA transfer on MuSiQue (579 validation and 445 test questions, greedy $T=0$, 8,192-token cap, strict \texttt{<answer>...</answer>} extraction identical to Case~III) for Base, all 28 Self-Critic runs (170 checkpoints), and 8 of 9 DPO runs (48 checkpoints; $\beta=0.5$ checkpoints were not retained on disk; 219 checkpoints total).

\paragraph{Token accounting.} For every checkpoint across all 224 evaluations, we log mean \emph{visible-answer tokens} (Qwen3 tokenizer, \texttt{<think>} stripped) and mean \emph{\texttt{<think>} words} (covering all 160 turns on MT-Bench). To summarize total cost on a unified scale across all 224 checkpoints, we convert \texttt{<think>} words via the empirical MT-Bench ratio ($1.385$ Qwen3 tokens/word) to obtain $\approx\text{generated tokens} = 1.385\times(\text{\texttt{<think>} words}) + \text{answer tokens}$; in addition, we measure \emph{exact} Qwen3 thinking and visible-answer token IDs directly on MuSiQue and on a dedicated 37-final-checkpoint re-evaluation of HelpSteer2 and MT-Bench (Section~\ref{sec:hs2_tokens}). Unless noted otherwise, per-run tables report the mean over each run's 6--7 checkpoints to average out step-to-step variance. Every checkpoint across all 224 closes at least $94.9\%$ of its HelpSteer2 \texttt{<think>} traces (run means $96.9$--$99.0\%$, lowest for DPO), confirming that shorter traces are not truncation artifacts.

\subsection{Quality and the 30$\times$ KL Frontier}
\label{sec:hs2_quality}

\begin{table}[tbp]
\centering
\caption{\textbf{Case~II per-seed quality scoreboard} (\texttt{Qwen3-1.7B}): mean over each run's evaluated checkpoints / best checkpoint across all 37 trained runs (9 DPO / 54 checkpoints + 28 Self-Critic / 170 checkpoints = 224 intermediate and final checkpoints total, plus Base), listing all 28 Self-Critic (CSS) seeds grouped by $\beta_{\text{KL}}$. Steps \texttt{s318} (DPO) and \texttt{s315} (SC) are final checkpoints; all earlier steps (e.g., \texttt{s225}) are non-final intermediates. Preference accuracy uses each method's own classifier (DPO: fp32 implicit reward; Self-Critic (SC): GenRM tie-half). Bold = highest mean and highest best across all 37 trained runs.}
\label{tab:hs2_scoreboard}
\vspace{3pt}
\renewcommand{\arraystretch}{0.82}
\resizebox{\textwidth}{!}{%
\begin{tabular}{lcccc}
\toprule
\textbf{Run} & \textbf{Pref.\ acc.\ (own classifier)} & \textbf{HelpSteer2 LC win \%} & \textbf{MT-Bench (1--10)} & \textbf{AlpacaEval 2.0 LC \%} \\
 & mean / best & mean / best (step) & mean / best & mean / best \\
\midrule
Base \texttt{Qwen3-1.7B} & 60.93 (GenRM) & 43.24 & 6.09 & 12.58 \\
\midrule
DPO $\beta{=}1$ & 63.02 / 65.91 & 41.34 / 43.53 (s100) & 6.03 / 6.09 & 12.52 / 13.91 \\
DPO $\beta{=}0.5$ & 64.91 / 66.19 & 41.72 / 45.87 (s318) & 5.96 / 6.10 & 12.44 / 13.17 \\
DPO $\beta{=}0.1$ & 67.38 / 68.47 & 41.75 / 44.02 (s200) & 6.01 / 6.35 & 13.29 / 13.87 \\
DPO $\beta{=}0.05$ & \textbf{67.47} / \textbf{69.89} & 41.15 / 43.20 (s300) & 5.93 / 6.07 & 13.11 / 13.92 \\
DPO $\beta{=}0.02$ & 66.86 / 68.47 & 43.10 / 45.21 (s100) & \textbf{6.10} / 6.28 & 13.41 / 14.70 \\
DPO $\beta{=}0.01$ & 66.10 / 66.76 & \textbf{44.54} / 46.77 (s318) & \textbf{6.10} / 6.29 & 13.11 / 14.54 \\
DPO $\beta{=}0.005$ & 65.62 / 66.48 & 43.66 / 45.37 (s300) & 6.05 / 6.23 & \textbf{13.91} / \textbf{15.69} \\
DPO $\beta{=}0.002$ & 65.29 / 66.76 & 42.77 / 46.52 (s318) & 5.99 / 6.08 & 13.39 / 14.59 \\
DPO $\beta{=}0.001$ & 65.96 / 67.05 & 42.91 / 46.42 (s300) & 6.08 / 6.30 & 13.77 / 15.12 \\
\midrule
SC ($\beta_{\text{KL}}{=}0.01$, Seed 1) & 63.41 / 65.06 & 41.70 / 42.91 (s225) & 5.91 / 6.02 & 10.88 / 11.59 \\
SC ($\beta_{\text{KL}}{=}0.01$, Seed 2) & 63.92 / 65.20 & 41.69 / 43.97 (s200) & 5.97 / 6.11 & 11.42 / 12.30 \\
SC ($\beta_{\text{KL}}{=}0.01$, Seed 3) & 64.83 / 67.19 & 40.75 / 43.32 (s315) & 5.95 / 6.15 & 11.16 / 11.99 \\
\addlinespace[1.5pt]
SC ($\beta_{\text{KL}}{=}0.03$, Seed 1) & 62.95 / 64.63 & 42.56 / 45.06 (s315) & \textbf{6.10} / 6.25 & 11.96 / 12.56 \\
SC ($\beta_{\text{KL}}{=}0.03$, Seed 2) & 63.83 / 65.06 & 43.19 / \textbf{47.73} (s315) & 6.01 / 6.13 & 12.17 / 13.19 \\
SC ($\beta_{\text{KL}}{=}0.03$, Seed 3) & 64.68 / 67.90 & 42.25 / 43.97 (s225) & 5.92 / 6.04 & 11.98 / 12.93 \\
\addlinespace[1.5pt]
SC ($\beta_{\text{KL}}{=}0.04$, Seed 1) & 64.04 / 65.77 & 40.75 / 43.04 (s300) & 5.97 / 6.13 & 11.98 / 12.96 \\
SC ($\beta_{\text{KL}}{=}0.04$, Seed 2) & 64.75 / 67.19 & 42.61 / 46.81 (s225) & 6.01 / 6.18 & 12.59 / 13.88 \\
SC ($\beta_{\text{KL}}{=}0.04$, Seed 3) & 64.02 / 66.19 & 41.82 / 46.07 (s315) & 5.93 / 6.05 & 12.23 / 13.31 \\
\addlinespace[1.5pt]
SC ($\beta_{\text{KL}}{=}0.05$, Seed 1) & 64.07 / 67.76 & 42.56 / 44.50 (s315) & 6.05 / 6.22 & 12.42 / 14.10 \\
SC ($\beta_{\text{KL}}{=}0.05$, Seed 2) & 61.58 / 63.92 & 43.71 / 46.89 (s225) & 6.05 / 6.22 & 12.29 / 13.18 \\
SC ($\beta_{\text{KL}}{=}0.05$, Seed 3) & 62.29 / 64.77 & 40.38 / 41.50 (s200) & 6.00 / 6.22 & 11.70 / 12.73 \\
\addlinespace[1.5pt]
SC ($\beta_{\text{KL}}{=}0.06$, Seed 1) & 63.16 / 65.34 & 41.41 / 43.15 (s250) & 5.99 / 6.01 & 12.37 / 13.44 \\
SC ($\beta_{\text{KL}}{=}0.06$, Seed 2) & 61.65 / 63.64 & 42.57 / 45.11 (s250) & 5.98 / 6.14 & 11.88 / 12.42 \\
SC ($\beta_{\text{KL}}{=}0.06$, Seed 3) & 61.99 / 64.53 & 41.77 / 43.57 (s250) & 6.05 / \textbf{6.41} & 12.20 / 13.78 \\
\addlinespace[1.5pt]
SC ($\beta_{\text{KL}}{=}0.08$, Seed 1) & 62.57 / 64.77 & 43.40 / 47.27 (s225) & 6.09 / 6.29 & 11.53 / 12.06 \\
SC ($\beta_{\text{KL}}{=}0.08$, Seed 2) & 62.12 / 65.62 & 42.29 / 44.02 (s250) & 6.03 / 6.20 & 12.47 / 13.11 \\
SC ($\beta_{\text{KL}}{=}0.08$, Seed 3) & 61.75 / 64.25 & 41.89 / 45.04 (s315) & 6.03 / 6.15 & 11.99 / 12.60 \\
SC ($\beta_{\text{KL}}{=}0.08$, Seed 4) & 63.61 / 67.19 & 43.21 / 45.64 (s200) & 6.07 / 6.21 & 11.99 / 13.11 \\
SC ($\beta_{\text{KL}}{=}0.08$, Seed 5) & 62.48 / 65.81 & 42.03 / 45.09 (s250) & 5.98 / 6.16 & 11.78 / 12.63 \\
\addlinespace[1.5pt]
SC ($\beta_{\text{KL}}{=}0.10$, Seed 1) & 63.72 / 65.91 & 41.82 / 45.67 (s275) & 5.95 / 6.27 & 12.55 / 14.11 \\
SC ($\beta_{\text{KL}}{=}0.10$, Seed 2) & 63.58 / 66.24 & 42.95 / 44.05 (s300) & 5.99 / 6.08 & 12.46 / 13.43 \\
\addlinespace[1.5pt]
SC ($\beta_{\text{KL}}{=}0.20$, Seed 1) & 62.13 / 64.53 & 42.71 / 45.66 (s275) & 5.98 / 6.04 & 12.30 / 12.73 \\
SC ($\beta_{\text{KL}}{=}0.20$, Seed 2) & 61.84 / 64.06 & 41.58 / 43.19 (s275) & 6.04 / 6.11 & 12.19 / 13.21 \\
SC ($\beta_{\text{KL}}{=}0.20$, Seed 3) & 62.68 / 66.38 & 41.69 / 43.54 (s300) & 5.93 / 6.09 & 13.10 / 14.23 \\
\addlinespace[1.5pt]
SC ($\beta_{\text{KL}}{=}0.30$, Seed 1) & 61.00 / 67.05 & 43.34 / 46.36 (s225) & 6.00 / 6.15 & 12.60 / 13.16 \\
SC ($\beta_{\text{KL}}{=}0.30$, Seed 2) & 61.11 / 63.96 & 40.72 / 41.83 (s250) & 5.95 / 6.12 & 12.66 / 13.53 \\
SC ($\beta_{\text{KL}}{=}0.30$, Seed 3) & 60.00 / 62.54 & 42.77 / 45.03 (s250) & 5.99 / 6.11 & 12.35 / 13.60 \\
\bottomrule
\end{tabular}%
}
\end{table}

\begin{table}[tbp]
\centering
\caption{\textbf{Case~II per-$\beta_{\text{KL}}$ multi-seed summary for CSS Self-Critic RL} (\texttt{Qwen3-1.7B}, 28 runs across a $30\times$ KL range): across-seed mean $\pm$ SD of each run's checkpoint mean, showing how $\beta_{\text{KL}}$ trades multi-sample GenRM tie rate and strict accuracy against generation length and over-regularization above $\beta_{\text{KL}}=0.10$.}
\label{tab:hs2_kl_summary}
\vspace{4pt}
\resizebox{\textwidth}{!}{%
\begin{tabular}{llccccccc}
\toprule
$\beta_{\text{KL}}$ & \textbf{Seeds} & \textbf{GenRM TH (\%)} & \textbf{GenRM Strict (\%)} & \textbf{Tie Rate (\%)} & \textbf{HS2 LC (\%)} & \textbf{MT-Bench} & \textbf{AE 2.0 LC (\%)} & \textbf{HS2 Gen.\ Tok} \\
\midrule
$0.01$ & 3 (Seeds 1--3) & 64.05 $\pm$ 0.72 & 48.20 $\pm$ 1.39 & 31.7 $\pm$ 2.1 & 41.38 $\pm$ 0.55 & 5.94 $\pm$ 0.03 & 11.15 $\pm$ 0.27 & \textbf{1,141} \\
$0.03$ & 3 (Seeds 1--3) & 63.82 $\pm$ 0.87 & 52.38 $\pm$ 2.95 & 22.9 $\pm$ 4.6 & \textbf{42.67 $\pm$ 0.48} & 6.01 $\pm$ 0.09 & 12.04 $\pm$ 0.12 & 1,334 \\
$0.04$ & 3 (Seeds 1--3) & \textbf{64.27 $\pm$ 0.42} & 55.59 $\pm$ 3.43 & 17.4 $\pm$ 7.5 & 41.73 $\pm$ 0.93 & 5.97 $\pm$ 0.04 & 12.27 $\pm$ 0.31 & 1,346 \\
$0.05$ & 3 (Seeds 1--3) & 62.65 $\pm$ 1.29 & 56.81 $\pm$ 3.41 & 11.7 $\pm$ 4.8 & 42.22 $\pm$ 1.69 & \textbf{6.04 $\pm$ 0.03} & 12.14 $\pm$ 0.38 & 1,370 \\
$0.06$ & 3 (Seeds 1--3) & 62.27 $\pm$ 0.80 & 60.03 $\pm$ 1.83 & 4.5 $\pm$ 2.2 & 41.92 $\pm$ 0.59 & 6.01 $\pm$ 0.03 & 12.15 $\pm$ 0.25 & 1,383 \\
$0.08$ & 5 (Seeds 1--5) & 62.51 $\pm$ 0.70 & 60.57 $\pm$ 0.87 & \textbf{3.9 $\pm$ 1.0} & 42.56 $\pm$ 0.69 & \textbf{6.04 $\pm$ 0.04} & 11.95 $\pm$ 0.35 & 1,433 \\
$0.10$ & 2 (Seeds 1--2) & 63.65 $\pm$ 0.10 & \textbf{61.41 $\pm$ 0.59} & 4.5 $\pm$ 1.4 & 42.39 $\pm$ 0.80 & 5.97 $\pm$ 0.03 & 12.51 $\pm$ 0.06 & 1,475 \\
$0.20$ & 3 (Seeds 1--3) & 62.22 $\pm$ 0.43 & 59.53 $\pm$ 0.60 & 5.4 $\pm$ 0.5 & 41.99 $\pm$ 0.62 & 5.98 $\pm$ 0.06 & \textbf{12.53 $\pm$ 0.49} & 1,491 \\
$0.30$ & 3 (Seeds 1--3) & 60.70 $\pm$ 0.61 & 58.40 $\pm$ 0.58 & 4.6 $\pm$ 0.3 & 42.28 $\pm$ 1.38 & 5.98 $\pm$ 0.02 & \textbf{12.53 $\pm$ 0.17} & 1,562 \\
\bottomrule
\end{tabular}%
}
\end{table}

Tables~\ref{tab:hs2_scoreboard} and~\ref{tab:hs2_kl_summary} report all 37 runs and their per-$\beta_{\text{KL}}$ aggregates. Four main patterns emerge:
\begin{enumerate}[leftmargin=1.8em]
    \item \textbf{DPO splits into preference-ranking and generation regimes.} Mid-range $\beta \in [0.02, 0.1]$ maximizes DPO's implicit-reward accuracy ($66.86$--$67.47\%$ mean; $69.89\%$ peak at $\beta=0.05$), whereas low $\beta \in [0.001, 0.02]$ maximizes generation quality ($42.77$--$44.54\%$ HelpSteer2 LC; $13.11$--$13.91\%$ AlpacaEval~2.0 LC). High $\beta \in [0.05, 1]$ pulls HelpSteer2 LC below the untrained base model ($41.15$--$41.75\%$ vs.\ $43.24\%$).
    \item \textbf{Critic-only Self-Critic matches DPO on HelpSteer2 final checkpoints and MT-Bench without training on answers.} Across the 28 Self-Critic runs, MT-Bench checkpoint means span $5.91$--$6.10$ ($5.92$--$6.10$ for $\beta_{\text{KL}}\ge 0.03$) versus $5.93$--$6.10$ for DPO: $\beta_{\text{KL}}=0.03$ Seed~1 ties the top DPO runs ($6.10$ mean), $\beta_{\text{KL}}=0.08$ Seeds~1 and~4 reach $6.09$ and $6.07$, and $\beta_{\text{KL}}=0.06$ Seed~3 posts the highest single MT-Bench checkpoint overall ($6.41$ at non-final step~225; among final checkpoints, DPO $\beta=0.01$ leads at $6.29$ vs.\ $6.16$ for SC $\beta_{\text{KL}}=0.03$ Seed~1). On HelpSteer2, checkpoint-averaged KL group means in Table~\ref{tab:hs2_kl_summary} ($41.38$--$42.67\%$ LC; pooled run mean $42.15\%$ vs.\ $42.55\%$ DPO, $p=0.276$) sit modestly below Base ($43.24\%$) and the best single DPO run mean ($44.54\%$ at $\beta=0.01$). Restricting strictly to final checkpoints, Self-Critic matches DPO overall ($42.69\%$ across 28 SC \texttt{s315} finals vs.\ $42.60\%$ across the 8 retained DPO \texttt{s318} finals, $p=0.914$, and $42.96\%$ across all 9 DPO finals including $\beta=0.5$, $p=0.758$), reaches $43.52\%$ at $\beta_{\text{KL}}\in[0.03,0.05]$ (Section~\ref{sec:hs2_tokens}), and still holds the highest single final checkpoint ($47.73\%$ on $\beta_{\text{KL}}=0.03$ Seed~2 at \texttt{s315}, followed by DPO finals at $46.77\%$ for $\beta=0.01$ and $46.52\%$ for $\beta=0.002$, and SC $\beta_{\text{KL}}=0.04$ Seed~3 at $46.07\%$). When pooling all $224$ evaluated intermediate and final checkpoints, three additional Self-Critic checkpoints exceed DPO's $46.77\%$ ceiling ($47.27\%$, $46.89\%$, and $46.81\%$); however, all three are non-final intermediate (\texttt{s225}) checkpoints (whose \texttt{s315} finals are $43.53\%$, $41.62\%$, and $44.00\%$) drawn from a $3.15\times$ larger candidate pool ($170$ SC vs.\ $54$ DPO checkpoints), so we treat final-checkpoint and run-mean comparisons rather than intermediate maxima as the primary quality summary. On MT-Bench Coding, \textbf{24/28 Self-Critic runs outperform all 9/9 DPO runs} ($4.21$--$4.92$ vs.\ $4.04$--$4.47$; Base $4.25$; exact two-sided Mann--Whitney $p = 7.3 \times 10^{-5}$), including \textbf{22/22 runs at $\beta_{\text{KL}} \le 0.10$} ($4.55$--$4.92$, $p = 9.9 \times 10^{-8}$) and 2/3 at $\beta_{\text{KL}}=0.20$ ($4.45$ mean), before reverting to Base ($4.28$) at $\beta_{\text{KL}}=0.30$.
    \item \textbf{The 30$\times$ $\beta_{\text{KL}}$ sweep resolves three critic regimes: tie collapse, strict-GenRM peak, and over-regularization.}
    Over $\beta_{\text{KL}} \in [0.01, 0.10]$ (Table~\ref{tab:hs2_kl_summary}), group-mean GenRM tie-half accuracy holds a tight $2.0\text{ pp}$ plateau ($62.27$--$64.27\%$; peak group mean $64.27 \pm 0.42\%$ at $0.04$, single-checkpoint peak \textbf{67.90\%} at $0.03$ Seed~3 step~225, and $64.94 \pm 1.84\%$ at step~315 for $0.10$). Within this plateau, however, multi-sample GenRM tie rates drop sharply from $31.7 \pm 2.1\%$ ($0.01$), $22.9 \pm 4.6\%$ ($0.03$), and $17.4 \pm 7.5\%$ ($0.04$) across a cliff between $0.05$ ($11.7 \pm 4.8\%$) and $0.06$--$0.10$ ($3.9$--$4.5\%$), lifting strict GenRM accuracy by $+11.8$ to $+13.2\text{ pp}$ ($48.20\% \to 60.03$--$61.41\%$ means; \textbf{64.67\%} strict at step~315 on $0.10$ Seed~2).
    Pushing further to $\beta_{\text{KL}} \in \{0.20, 0.30\}$ exposes the critic over-regularization boundary: ties stay low ($4.6$--$5.4\%$), but tie-half GenRM eases to $62.22\%$ ($0.20$) and returns to the untrained base prior ($60.93\%$) at $0.30$ ($60.70\%$ mean / $60.02\%$ final).
    Tightening $\beta_{\text{KL}}$ simultaneously eliminates GenRM length bias (prefers-longer falls from $66$--$71\%$ at $0.01$ to $55.5$--$56.0\%$ at $0.20$--$0.30$, with $0.20$ peaking at $58.5\%$ chosen-shorter accuracy, matching Base $59.5\%$ and tuned DPO $58.1$--$59.6\%$) and lifts Self-Critic AlpacaEval~2.0 LC to its sweep highs ($12.53\%$ means at $0.20$--$0.30$; \textbf{14.23\%} peak on $0.20$ Seed~3 step~315). Conversely, $\beta_{\text{KL}}=0.01$ retains the strongest continuous Spearman correlation with human helpfulness ($0.28$--$0.31$ vs.\ $0.14$--$0.20$ at $0.08$--$0.30$) and strongest token compression at a $\sim 1\text{ pp}$ LC cost.
    \item \textbf{Where DPO retains an edge.} Low-$\beta$ DPO still leads on average AlpacaEval~2.0 LC ($12.44$--$13.91\%$ vs.\ $10.88$--$13.10\%$; top SC checkpoints reach $14.23\%$ and $14.11\%$), MT-Bench Writing (up to $6.32$ vs.\ $5.66$--$6.07$), and native preference accuracy ($65.29$--$67.47\%$ for $\beta\le 0.1$ vs.\ $60.00$--$64.83\%$ mean). DPO's classifier advantage concentrates on subtle pairs ($|\Delta|=1$: $71.1\%$ for $\beta=0.05$ vs.\ $50.9$--$63.5\%$ for CSS finals), whereas on medium pairs ($|\Delta|=2$) six CSS finals ($67.6$--$69.8\%$) surpass every DPO final (up to $66.7\%$).
\end{enumerate}

\subsection{Inference-Time Token Efficiency and Exact Quality--Efficiency Frontier}
\label{sec:hs2_tokens}

\begin{figure}[tbp]
\centering
\includegraphics[width=\textwidth]{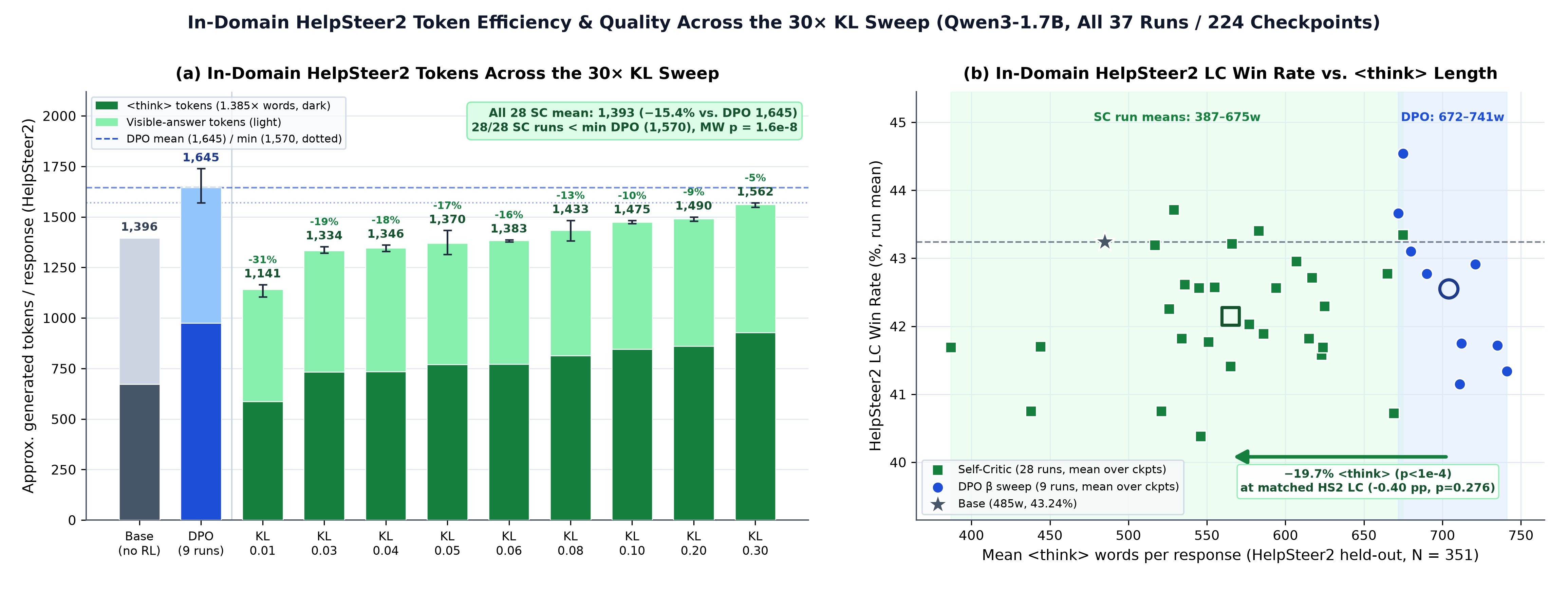}
\caption{\textbf{In-domain inference-time token efficiency and quality on HelpSteer2} (\texttt{Qwen3-1.7B}, all 37 runs / 224 intermediate and final checkpoints: 54 DPO + 170 SC). (a)~Approximate generated tokens per response on HelpSteer2 held-out ($N=351$), split into \texttt{<think>} tokens (dark; $1.385\times$ words) and visible-answer tokens (light), averaged over each run's checkpoints across Base, the 9 DPO runs, and all 9 CSS Self-Critic $\beta_{\text{KL}}$ levels ($0.01\to 0.30$; 28 runs total; whiskers show min--max across runs/seeds and green percentages show reductions relative to the DPO mean of $1{,}645$). All 28 Self-Critic runs sit below the shortest DPO run ($1{,}570$, dotted line; exact Mann--Whitney $p = 1.6 \times 10^{-8}$). (b)~In-domain HelpSteer2 LC win rate (\%) vs.\ mean \texttt{<think>} words across all 37 run means (open markers = group means; dashed line = Base $43.24\%$; shaded bands = run-mean \texttt{<think>} ranges): Self-Critic uses $19.7\%$ fewer \texttt{<think>} words ($p < 10^{-4}$) at statistically matched HelpSteer2 LC win rate ($-0.40\text{ pp}$, $p = 0.276$).}
\label{fig:hs2_tokens}
\end{figure}

\begin{table}[tbp]
\centering
\caption{\textbf{Case~II per-seed inference generation length} (\texttt{Qwen3-1.7B}): means over each run's evaluated checkpoints across all 37 trained runs (9 DPO / 54 checkpoints + 28 Self-Critic / 170 checkpoints = 224 intermediate and final checkpoints, plus Base) on HelpSteer2 (HS2), AlpacaEval~2.0 (AE), and MT-Bench (MT), listing all 28 CSS Self-Critic seeds grouped by $\beta_{\text{KL}}$. Answer tokens exclude \texttt{<think>}; generated tokens $\approx 1.385 \times$ \texttt{<think>} words $+$ answer tokens.}
\label{tab:hs2_tokens}
\vspace{3pt}
\renewcommand{\arraystretch}{0.80}
\resizebox{\textwidth}{!}{%
\begin{tabular}{lccccccccc}
\toprule
 & \multicolumn{3}{c}{\textbf{Visible-answer tokens}} & \multicolumn{3}{c}{\textbf{\texttt{<think>} words}} & \multicolumn{3}{c}{\textbf{$\approx$ Generated tokens / response}} \\
\cmidrule(lr){2-4} \cmidrule(lr){5-7} \cmidrule(lr){8-10}
\textbf{Run} & HS2 & AE & MT & HS2 & AE & MT & HS2 & AE & MT \\
\midrule
Base \texttt{Qwen3-1.7B} & 724 & 562 & 428 & 485 & 358 & 1001 & 1,396 & 1,058 & 1,815 \\
\midrule
DPO $\beta{=}1$ & 713 & 561 & 424 & 741 & 797 & 1005 & 1,739 & 1,666 & 1,817 \\
DPO $\beta{=}0.5$ & 700 & 562 & 420 & 735 & 790 & 986 & 1,719 & 1,657 & 1,786 \\
DPO $\beta{=}0.1$ & 685 & 555 & 409 & 712 & 779 & 987 & 1,671 & 1,635 & 1,777 \\
DPO $\beta{=}0.05$ & 674 & 550 & 407 & 711 & 774 & 1004 & 1,660 & 1,623 & 1,798 \\
DPO $\beta{=}0.02$ & 663 & 536 & 396 & 680 & 755 & 961 & 1,605 & 1,583 & 1,728 \\
DPO $\beta{=}0.01$ & 635 & 528 & 397 & 675 & 728 & 951 & 1,570 & 1,537 & 1,715 \\
DPO $\beta{=}0.005$ & 649 & 525 & 389 & 672 & 730 & 947 & 1,579 & 1,537 & 1,701 \\
DPO $\beta{=}0.002$ & 652 & 524 & 395 & 690 & 775 & 963 & 1,608 & 1,598 & 1,729 \\
DPO $\beta{=}0.001$ & 659 & 532 & 403 & 721 & 806 & 1005 & 1,658 & 1,648 & 1,796 \\
\midrule
SC ($\beta_{\text{KL}}{=}0.01$, Seed 1) & 550 & 453 & 353 & 444 & 484 & 650 & 1,165 & 1,124 & 1,253 \\
SC ($\beta_{\text{KL}}{=}0.01$, Seed 2) & 567 & 457 & 344 & 387 & 433 & 582 & 1,104 & 1,057 & 1,150 \\
SC ($\beta_{\text{KL}}{=}0.01$, Seed 3) & 546 & 464 & 352 & 438 & 493 & 629 & 1,153 & 1,147 & 1,224 \\
\addlinespace[1.5pt]
SC ($\beta_{\text{KL}}{=}0.03$, Seed 1) & 598 & 492 & 377 & 545 & 595 & 750 & 1,353 & 1,317 & 1,416 \\
SC ($\beta_{\text{KL}}{=}0.03$, Seed 2) & 609 & 495 & 367 & 517 & 574 & 743 & 1,326 & 1,291 & 1,397 \\
SC ($\beta_{\text{KL}}{=}0.03$, Seed 3) & 593 & 474 & 347 & 526 & 565 & 720 & 1,322 & 1,256 & 1,344 \\
\addlinespace[1.5pt]
SC ($\beta_{\text{KL}}{=}0.04$, Seed 1) & 608 & 496 & 379 & 521 & 601 & 730 & 1,329 & 1,328 & 1,390 \\
SC ($\beta_{\text{KL}}{=}0.04$, Seed 2) & 618 & 490 & 378 & 536 & 585 & 703 & 1,361 & 1,301 & 1,351 \\
SC ($\beta_{\text{KL}}{=}0.04$, Seed 3) & 608 & 503 & 377 & 534 & 579 & 769 & 1,348 & 1,305 & 1,442 \\
\addlinespace[1.5pt]
SC ($\beta_{\text{KL}}{=}0.05$, Seed 1) & 611 & 500 & 378 & 594 & 634 & 812 & 1,433 & 1,379 & 1,504 \\
SC ($\beta_{\text{KL}}{=}0.05$, Seed 2) & 582 & 496 & 368 & 529 & 597 & 732 & 1,315 & 1,323 & 1,382 \\
SC ($\beta_{\text{KL}}{=}0.05$, Seed 3) & 607 & 489 & 376 & 546 & 591 & 702 & 1,363 & 1,308 & 1,349 \\
\addlinespace[1.5pt]
SC ($\beta_{\text{KL}}{=}0.06$, Seed 1) & 602 & 503 & 379 & 565 & 621 & 756 & 1,385 & 1,363 & 1,427 \\
SC ($\beta_{\text{KL}}{=}0.06$, Seed 2) & 617 & 509 & 377 & 555 & 614 & 768 & 1,387 & 1,360 & 1,441 \\
SC ($\beta_{\text{KL}}{=}0.06$, Seed 3) & 614 & 504 & 388 & 551 & 605 & 746 & 1,376 & 1,343 & 1,422 \\
\addlinespace[1.5pt]
SC ($\beta_{\text{KL}}{=}0.08$, Seed 1) & 622 & 511 & 393 & 583 & 650 & 795 & 1,430 & 1,411 & 1,495 \\
SC ($\beta_{\text{KL}}{=}0.08$, Seed 2) & 618 & 501 & 379 & 625 & 663 & 837 & 1,483 & 1,420 & 1,538 \\
SC ($\beta_{\text{KL}}{=}0.08$, Seed 3) & 630 & 518 & 394 & 586 & 669 & 797 & 1,442 & 1,444 & 1,498 \\
SC ($\beta_{\text{KL}}{=}0.08$, Seed 4) & 597 & 494 & 373 & 566 & 644 & 789 & 1,381 & 1,386 & 1,467 \\
SC ($\beta_{\text{KL}}{=}0.08$, Seed 5) & 632 & 504 & 377 & 577 & 643 & 811 & 1,431 & 1,395 & 1,501 \\
\addlinespace[1.5pt]
SC ($\beta_{\text{KL}}{=}0.10$, Seed 1) & 616 & 496 & 371 & 615 & 671 & 851 & 1,468 & 1,426 & 1,550 \\
SC ($\beta_{\text{KL}}{=}0.10$, Seed 2) & 641 & 509 & 388 & 607 & 674 & 836 & 1,482 & 1,442 & 1,546 \\
\addlinespace[1.5pt]
SC ($\beta_{\text{KL}}{=}0.20$, Seed 1) & 625 & 517 & 382 & 617 & 697 & 910 & 1,479 & 1,482 & 1,642 \\
SC ($\beta_{\text{KL}}{=}0.20$, Seed 2) & 637 & 523 & 386 & 623 & 697 & 870 & 1,500 & 1,488 & 1,592 \\
SC ($\beta_{\text{KL}}{=}0.20$, Seed 3) & 628 & 516 & 379 & 624 & 698 & 879 & 1,492 & 1,483 & 1,597 \\
\addlinespace[1.5pt]
SC ($\beta_{\text{KL}}{=}0.30$, Seed 1) & 634 & 508 & 384 & 675 & 750 & 939 & 1,570 & 1,547 & 1,685 \\
SC ($\beta_{\text{KL}}{=}0.30$, Seed 2) & 641 & 516 & 389 & 669 & 721 & 917 & 1,568 & 1,515 & 1,660 \\
SC ($\beta_{\text{KL}}{=}0.30$, Seed 3) & 627 & 511 & 373 & 665 & 730 & 919 & 1,548 & 1,523 & 1,646 \\
\midrule
\textit{DPO (9 runs): mean} & 670 & 542 & 405 & 704 & 771 & 979 & 1,645 & 1,609 & 1,761 \\
\textit{DPO (9 runs): range} & 635--713 & 524--562 & 389--424 & 672--741 & 728--806 & 947--1005 & 1,570--1,739 & 1,537--1,666 & 1,701--1,817 \\
\textit{Self-critic (28 runs): mean} & 610 & 498 & 375 & 565 & 624 & 784 & 1,393 & 1,363 & 1,461 \\
\textit{Self-critic (28 runs): range} & 546--641 & 453--523 & 344--394 & 387--675 & 433--750 & 582--939 & 1,104--1,570 & 1,057--1,547 & 1,150--1,685 \\
\textbf{Self-critic vs.\ DPO (means)} & \textbf{$-$9.0\%} & \textbf{$-$8.0\%} & \textbf{$-$7.2\%} & \textbf{$-$19.7\%} & \textbf{$-$19.0\%} & \textbf{$-$19.9\%} & \textbf{$-$15.4\%} & \textbf{$-$15.3\%} & \textbf{$-$17.0\%} \\
SC runs below every DPO run & 25/28 & yes (28/28) & 26/28 & 27/28 & 26/28 & yes (28/28) & yes (28/28) & 27/28 & yes (28/28) \\
\bottomrule
\end{tabular}%
}
\end{table}

Table~\ref{tab:hs2_tokens} and Figure~\ref{fig:hs2_tokens} decompose each policy's serving-time output into visible-answer tokens and \texttt{<think>} words across all 37 runs.

\paragraph{Complete token separation across the 30$\times$ KL sweep.}
Averaged over checkpoints across all 28 Self-Critic runs versus all 9 DPO runs, Self-Critic writes $7.2$--$9.0\%$ shorter visible answers and $19.0$--$19.9\%$ shorter \texttt{<think>} traces, spending an estimated \textbf{15.4\%, 15.3\%, and 17.0\% fewer generated tokens per response} on HelpSteer2, AlpacaEval~2.0, and MT-Bench ($1{,}393$ vs.\ $1{,}645$; $1{,}363$ vs.\ $1{,}609$; $1{,}461$ vs.\ $1{,}761$). Complete 28-vs.-9 separation holds on AlpacaEval visible answers, MT-Bench \texttt{<think>} words, MT-Bench total tokens, and HelpSteer2 total tokens ($1{,}569.8$ max SC vs.\ $1{,}570.0$ min DPO; exact two-sided Mann--Whitney $p = 2/\binom{37}{9} = 1.6 \times 10^{-8}$), with $p \le 1.1 \times 10^{-7}$ across all nine length measures; for $\beta_{\text{KL}} \le 0.20$, complete 25-vs.-9 separation holds across all seven total-token, \texttt{<think>}, and AlpacaEval-answer columns ($p = 3.8 \times 10^{-8}$). Total HelpSteer2 tokens rise strictly monotonically with $\beta_{\text{KL}}$ from $1{,}141$ ($0.01$) through $1{,}334$--$1{,}383$ ($0.03$--$0.06$) and $1{,}433$--$1{,}491$ ($0.08$--$0.20$) to $1{,}562$ ($0.30$).

\paragraph{DPO inflates reasoning; shorter does not mean worse.}
Relative to Base, DPO slightly trims visible answers ($635$--$713$ vs.\ $724$ on HelpSteer2) but inflates \texttt{<think>} by $+38$--$53\%$ on HelpSteer2 ($672$--$741$ vs.\ $485$ words) and $2.2\times$ on AlpacaEval ($728$--$806$ vs.\ $358$ words), spending $+17.9\%$ and $+52.1\%$ more total tokens than Base. Self-Critic matches Base on HelpSteer2 ($-0.2\%$ mean; $-18.3\%$ at $\beta_{\text{KL}}=0.01$ to $+11.9\%$ at $0.30$), cuts MT-Bench tokens by $-19.5\%$ below Base, and grows far less on AlpacaEval ($+28.8\%$). In Figure~\ref{fig:hs2_tokens}b, the Self-Critic cloud sits $\sim$139 \texttt{<think>} words ($19.7\%$, $p < 10^{-4}$) left of DPO at matched in-domain HelpSteer2 LC win rate ($-0.40\text{ pp}$, $p = 0.276$), while the judge rates Self-Critic lower in verbosity ($2.53$--$2.66$ vs.\ $2.63$--$2.70$ DPO; Base $2.75$) and equal or higher in coherence ($2.94$--$3.02$ vs.\ $2.91$--$3.01$).

\begin{figure}[tbp]
\centering
\includegraphics[width=\textwidth]{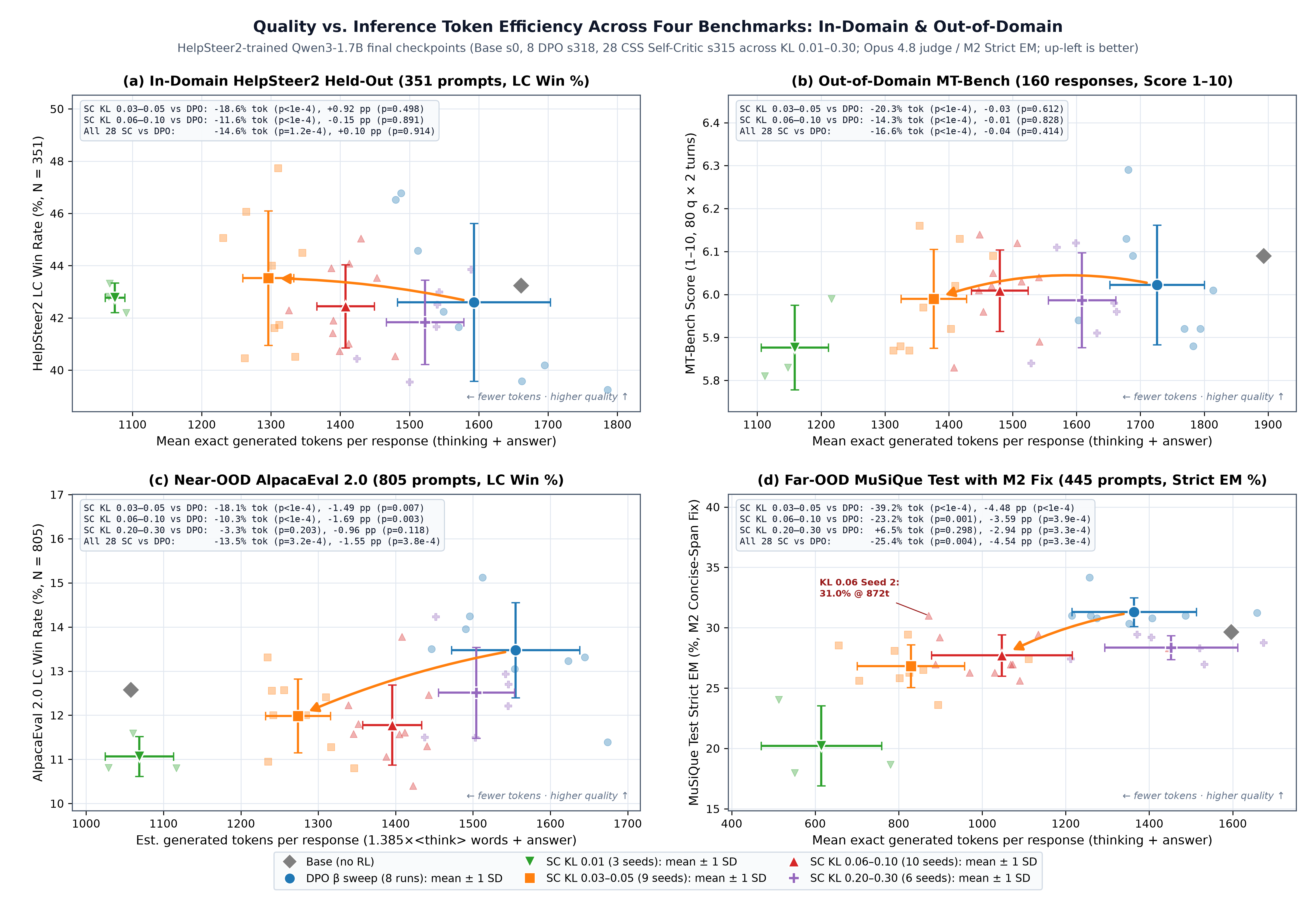}
\caption{\textbf{Quality vs.\ inference-time token efficiency across all four benchmarks} for HelpSteer2-trained \texttt{Qwen3-1.7B} final checkpoints (Base step~0, 8 DPO $\beta$-sweep step~318, 28 CSS Self-Critic step~315 across $\beta_{\text{KL}} \in [0.01, 0.30]$; error bars $= \pm 1$~SD over runs; up-left is better; Case~II counterpart to Figure~\ref{fig:musique_ood_pareto_lc}). (a)~In-domain HelpSteer2 held-out ($N=351$, LC Win \%, exact \texttt{Qwen3} tokens); (b)~out-of-domain MT-Bench ($80\times 2$ turns, Opus~4.8 score 1--10, exact \texttt{Qwen3} tokens); (c)~near-OOD AlpacaEval~2.0 ($N=805$, LC Win \%, estimated generated tokens $1.385\times\text{\texttt{<think>} words} + \text{answer}$); and (d)~far-OOD MuSiQue Test with the M2 concise-span prompt fix ($N=445$, Strict EM \%, exact \texttt{Qwen3} tokens; Section~\ref{sec:hs2_musique_ood}). Orange arrows trace the Pareto shift from DPO to $\beta_{\text{KL}} \in [0.03, 0.05]$ (a--c) and $\beta_{\text{KL}} \in [0.06, 0.10]$ (d); top-left boxes report two-sided run-level permutation tests (100,000 draws) vs.\ DPO.}
\label{fig:hs2_pareto_lc}
\end{figure}

\begin{figure}[tbp]
\centering
\includegraphics[width=\textwidth]{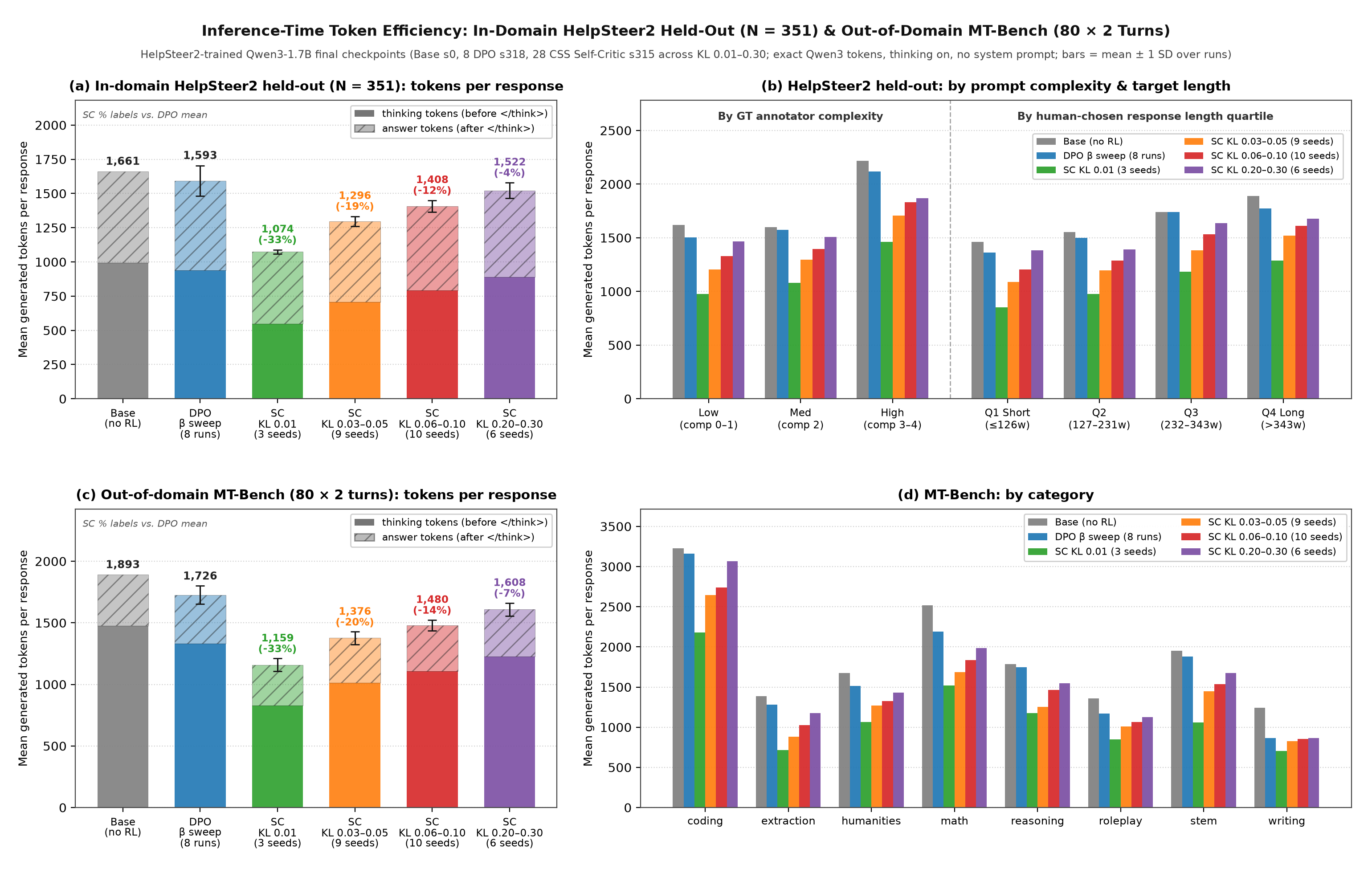}
\caption{\textbf{Exact \texttt{Qwen3} inference-time token decomposition on in-domain HelpSteer2 held-out ($N=351$) and out-of-domain MT-Bench ($80\times 2$ turns)} across the same 37 final checkpoints (Case~II counterpart to Figure~\ref{fig:musique_ood_mtbench_tokens}). Left (a, c): mean generated tokens per response split exactly at \texttt{</think>} into thinking tokens (solid) and visible-answer tokens (hatched), with $\pm 1$~SD whiskers across runs and Self-Critic reductions relative to DPO. Right (b, d): uniform reductions across every HelpSteer2 annotator complexity bin and human-chosen length quartile (b) and across all 8 MT-Bench categories (d).}
\label{fig:hs2_exact_tokens}
\end{figure}

\paragraph{Exact \texttt{Qwen3} token verification and four-benchmark Pareto frontier (37 final checkpoints).}
To eliminate word-to-token estimation error and map the final-checkpoint quality--efficiency frontier across both in-domain and out-of-domain suites, we re-evaluated all 37 final checkpoints retained on disk (Base step~0, 8 DPO step~318 excluding $\beta=0.5$, and all 28 CSS Self-Critic step~315) with exact \texttt{Qwen3} tokenizer IDs split at \texttt{</think>} on HelpSteer2 held-out ($N=351$, 6,144-token cap), MT-Bench ($80\times 2$ turns, 4,096-token cap), and MuSiQue Test with M2 concise-span prompting ($N=445$, 8,192-token cap), alongside AlpacaEval~2.0 ($N=805$). Figures~\ref{fig:hs2_pareto_lc} and~\ref{fig:hs2_exact_tokens} confirm four results:
\begin{itemize}[leftmargin=1.4em]
    \item \textbf{Pooled exact-token savings driven by \texttt{<think>} compression.} Across all 28 Self-Critic finals, exact total tokens drop \textbf{$-$14.6\% vs.\ DPO ($-$18.1\% vs.\ Base)} on HelpSteer2 ($1{,}361 \pm 137$ [$760$ think $+$ $601$ answer] vs.\ $1{,}593 \pm 110$ [$937 + 656$] DPO, permutation $p = 1.2 \times 10^{-4}$; Base $1{,}661$, higher than Table~\ref{tab:hs2_tokens}'s word-converted $1{,}396$ estimate because Base has a higher exact token-per-word ratio under the 6,144-token re-evaluation cap, whereas the Self-Critic-vs.-DPO reduction matches closely at $-14.6\%$ exact vs.\ $-15.4\%$ estimated; \texttt{<think>} $-18.9\%$) at indistinguishable LC win rate ($42.69 \pm 1.93\%$ vs.\ $42.60 \pm 3.02\%$, $+0.10\text{ pp}$, $p = 0.914$), and \textbf{$-$16.6\% vs.\ DPO ($-$23.9\% vs.\ Base)} on MT-Bench ($1{,}440 \pm 139$ [$1{,}074 + 366$] vs.\ $1{,}726 \pm 74$ [$1{,}331 + 395$] DPO, $p < 10^{-4}$; Base $1{,}893$; \texttt{<think>} $-19.4\%$) with matched scores ($5.98 \pm 0.11$ vs.\ $6.02 \pm 0.14$, $p = 0.414$).
    \item \textbf{Pareto dominance at $\beta_{\text{KL}} \in [0.03, 0.05]$ and monotonic KL staircase.} In Figure~\ref{fig:hs2_pareto_lc}a,\,b, $\beta_{\text{KL}} \in [0.03, 0.05]$ ($n=9$) simultaneously reaches the highest group HelpSteer2 LC win rate (\textbf{43.52 $\pm$ 2.57\%}, $+0.92\text{ pp}$ vs.\ DPO, $p = 0.498$, above Base $43.24\%$) with \textbf{$-$18.6\% fewer exact tokens} ($1{,}296 \pm 37$, $p < 10^{-4}$), and cuts MT-Bench tokens by \textbf{$-$20.3\%} ($1{,}376 \pm 51$, $p < 10^{-4}$) at matched quality ($5.99 \pm 0.11$, $p = 0.612$). Across $\beta_{\text{KL}} = 0.01 \to 0.03\text{--}0.05 \to 0.06\text{--}0.10 \to 0.20\text{--}0.30$, exact tokens rise strictly monotonically on both HelpSteer2 ($1{,}074 \to 1{,}296 \to 1{,}408 \to 1{,}522$) and MT-Bench ($1{,}159 \to 1{,}376 \to 1{,}480 \to 1{,}608$).
    \item \textbf{Near-OOD AlpacaEval~2.0 and far-OOD MuSiQue (M2) frontiers.} In Figure~\ref{fig:hs2_pareto_lc}c, Self-Critic cuts estimated AlpacaEval~2.0 tokens by \textbf{$-$18.1\%} at $\beta_{\text{KL}} \in [0.03, 0.05]$ ($p < 10^{-4}$) and \textbf{$-$13.5\%} pooled across all 28 runs ($p = 3.2 \times 10^{-4}$) while trailing DPO by $-1.49$ to $-1.55\text{ pp}$ LC ($p \le 0.007$), with the gap narrowing to $-0.96\text{ pp}$ ($p = 0.118$, not significant) at $\beta_{\text{KL}} \in [0.20, 0.30]$. In Figure~\ref{fig:hs2_pareto_lc}d, under the M2 concise-span prompt fix on far-OOD MuSiQue, $\beta_{\text{KL}} \in [0.06, 0.10]$ cuts exact tokens by \textbf{$-$23.2\%} vs.\ DPO ($1{,}046$ vs.\ $1{,}364$, $p = 0.001$; $-34.5\%$ vs.\ Base $1{,}596$) at $27.71\%$ Strict EM (led by $\beta_{\text{KL}}=0.06$ at $29.06\%$ mean and $\beta_{\text{KL}}=0.06$ Seed~2 at $31.01\%$ in $872$ tokens), while $\beta_{\text{KL}} = 0.01$ remains isolated at $20.22\%$ ($614$ tokens).
    \item \textbf{Uniform savings across difficulty, target length, and all 8 MT-Bench categories.} Figure~\ref{fig:hs2_exact_tokens}b,\,d shows consistent reductions across every HelpSteer2 annotator complexity bin (Low/Med/High) and human-chosen length quartile (Q1--Q4)---preserving higher compute allocation on harder prompts---and across all 8 MT-Bench categories, including coding ($2{,}182\text{--}3{,}064$ vs.\ $3{,}159$ DPO / $3{,}230$ Base, where quality also improves), math ($1{,}521\text{--}1{,}985$ vs.\ $2{,}192$), reasoning ($1{,}174\text{--}1{,}546$ vs.\ $1{,}748$), STEM ($1{,}060\text{--}1{,}673$ vs.\ $1{,}880$), and extraction ($716\text{--}1{,}177$ vs.\ $1{,}282$).
\end{itemize}

\subsection{Far-OOD Transfer: Separating Format Drift from Reasoning Compression}
\label{sec:hs2_musique_ood}

Because critic-only HelpSteer2 training compresses \texttt{<think>} traces on open-ended chat prompts, an essential stress test is how performance holds as evaluation prompts move progressively farther from the HelpSteer2 distribution---culminating in long-context multi-hop reading comprehension (MuSiQue) requiring strict \texttt{<answer>...</answer>} span formatting. As we show below, most of the apparent far-OOD drop under the vanilla MuSiQue prompt (\textbf{M0}) is an inference-time format and conversational-prose artifact: appending a two-sentence concise-span formatting rule (\textbf{M2}) uniformly to Base, DPO, and Self-Critic at zero retraining cost lifts all 28 Self-Critic runs by $+10.48\text{ pp}$ on average, halves the Self-Critic--DPO Strict-EM gap, collapses format/prose losses from $52.3\%$ to $1.5\%$ across all $8\times 28 = 224$ DPO$\times$SC pairs, and flattens the semantic-distance decay slope by $4.1\times$ overall ($7.8\times$--$8.2\times$ for $\beta_{\text{KL}} \ge 0.06$, where semantic-distance correlation becomes statistically non-significant).

\paragraph{Generalization across prompt semantic proximity: vanilla M0 curve vs.\ M2 concise-span flattening.}
To quantify domain distance directly, we embedded all prompts from HelpSteer2 Held-Out ($N=351$; cross-checked against HelpSteer2 Train $N=6{,}760$), AlpacaEval~2.0 ($N=805$), MT-Bench ($80\times 2$ turns), and MuSiQue (Validation $N=579$, Test $N=445$) using three independent dense encoders: \texttt{Qwen3-Embedding-0.6B} (4,096-token window, zero truncation on MuSiQue), \texttt{BAAI/bge-large-en-v1.5}, and \texttt{all-mpnet-base-v2}. All three encoders induce the identical strict similarity ordering to HelpSteer2 Held-Out (Spearman $\rho = 1.00$, $r > 0.99$):
HelpSteer2 Held-Out ($1.000 / 1.000 / 1.000$) $>$ AlpacaEval~2.0 ($0.898 / 0.895 / 0.874$) $>$ MT-Bench ($0.858 / 0.844 / 0.811$) $>$ MuSiQue Val ($0.641 / 0.580 / 0.461$) $>$ MuSiQue Test ($0.598 / 0.565 / 0.439$).
Contrasting the vanilla MuSiQue prompt (\textbf{M0}) against the concise-span fix (\textbf{M2}) across this semantic-proximity axis (two-sided 100,000-draw permutation tests of correlation):
\begin{itemize}[leftmargin=1.4em]
    \item \textbf{Under vanilla M0, Self-Critic shows a steep apparent proximity decay while DPO is flat.} Before the inference-time fix, DPO ($n=8$) stays invariant across all four suites ($98.5\%$ HS2, $107.1\%$ AlpacaEval, $98.8\%$ MT-Bench, $103.8\%$ MuSiQue M0; $r = -0.19$, $p = 0.297$, slope $-0.9\text{ pp}/+0.10\text{ sim}$), whereas CSS Self-Critic shows a strong proximity slope across all 28 final checkpoints ($r = +0.82$, $p < 10^{-4}$, slope $+8.4\text{ pp}/+0.10\text{ sim}$): it matches Base in domain ($\beta_{\text{KL}}\in[0.03,0.05]$: $100.6\%$ of Base) and holds $98.2$--$98.6\%$ on MT-Bench and $93.6$--$99.4\%$ on AlpacaEval~2.0, but drops sharply on far-OOD MuSiQue M0 ($56.5$--$81.5\%$ of Base across KL groups).
    \item \textbf{Fixing MuSiQue format/prose drift (M2) flattens the semantic-distance slope $4.1\times$ overall and $7.8\times$--$8.2\times$ for $\beta_{\text{KL}} \ge 0.06$.} Applying the M2 concise-span rule identically to Base, DPO, and all 28 Self-Critic finals lifts far-OOD MuSiQue retention from $59.3\% \to \mathbf{90.4\%}$ of Base at $\beta_{\text{KL}} \in [0.03, 0.05]$, $68.6\% \to \mathbf{93.4\%}$ at $\beta_{\text{KL}} \in [0.06, 0.10]$ ($+24.8\text{ pp}$), and $81.5\% \to \mathbf{95.6\%}$ at $\beta_{\text{KL}} \in [0.20, 0.30]$ (vs.\ DPO's $105.5\%$, $r = -0.29$, $p = 0.109$). Across all 28 Self-Critic runs, the OOD decay slope drops $4.1\times$ ($+8.4 \to \mathbf{+2.1\text{ pp}/+0.10\text{ sim}}$, $r = +0.42$, $p < 10^{-4}$). More striking, for $\beta_{\text{KL}} \in [0.06, 0.10]$ the slope falls $7.8\times$ ($+7.8 \to \mathbf{+1.0\text{ pp}/+0.10\text{ sim}}$, $r = +0.28$, $p = 0.084$---no longer statistically significant), and for $\beta_{\text{KL}} \in [0.20, 0.30]$ it falls $8.2\times$ ($+4.4 \to \mathbf{+0.5\text{ pp}/+0.10\text{ sim}}$, $r = +0.17$, $p = 0.441$---statistically flat across the full semantic-similarity spectrum). Only ultra-low $\beta_{\text{KL}} = 0.01$ retains a large semantic-distance drop ($68.2\%$ of Base, $r = +0.87$, $p = 5.9\times 10^{-4}$, slope $+7.6\text{ pp}/+0.10\text{ sim}$), cleanly separating genuine reasoning compression from chat-format drift.
\end{itemize}

\begin{figure}[tbp]
\centering
\includegraphics[width=\textwidth]{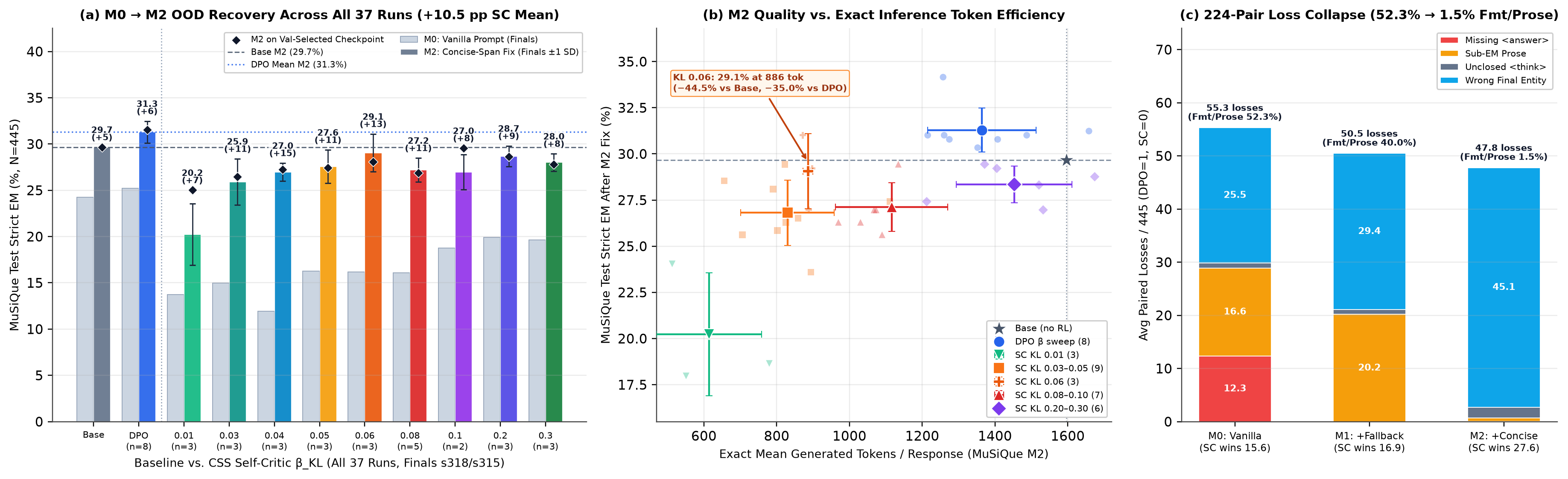}
\caption{\textbf{Out-of-domain MuSiQue multi-hop QA transfer of HelpSteer2-trained \texttt{Qwen3-1.7B} policies before (M0) and after (M1, M2) inference-time fixes} across all 37 runs (Base + 8 DPO + all 28 CSS Self-Critic runs; $N=445$ test, greedy, 8,192-token cap). (a)~Final-checkpoint Strict EM under M0 (light gray) vs.\ M2 concise-span fix (colored bars, $\pm 1$ SD across seeds, with $+\Delta$ labels) plus zero-leakage validation-selected M2 checkpoints (black diamonds): every single one of the 37 runs gains ($+10.5\text{ pp}$ SC mean), lifting $\beta_{\text{KL}} = 0.06$ to $29.1\%$ and $\beta_{\text{KL}} = 0.20$ to $28.7\%$ vs.\ Base $29.7\%$ and DPO $31.3\%$. (b)~M2 Strict EM vs.\ exact mean generated tokens per response: $\beta_{\text{KL}} = 0.06$ reaches $29.1\%$ at $886$ tokens ($-44.5\%$ vs.\ Base $1{,}596$, $-35.0\%$ vs.\ DPO $1{,}364$), while $\beta_{\text{KL}} = 0.01$ remains isolated at $20.2\%$ ($614$ tokens). (c)~Paired 5-bucket loss collapse across all $8 \times 28 = 224$ DPO$\times$SC pairs (DPO right, SC wrong): combined format/prose losses (\texttt{Missing <answer>} $+$ \texttt{Sub-EM Prose}) collapse from $52.3\%$ (M0) to $40.0\%$ (M1) to $\mathbf{1.5\%}$ (M2), while average SC paired wins nearly double ($15.6 \to 27.6$).}
\label{fig:hs2_musique_ood}
\end{figure}

\begin{table}[tbp]
\centering
\caption{\textbf{Case~II out-of-domain MuSiQue Test transfer ($N=445$, greedy 8k cap) across M0 $\to$ M1 $\to$ M2 inference-time fixes} for all 37 retained \texttt{Qwen3-1.7B} final checkpoints (Base step~0, 8 DPO step~318, 28 CSS Self-Critic step~315, plus zero-leakage validation-selected checkpoints): across-run mean $\pm$ SD of Strict EM under vanilla prompt (\textbf{M0}), deterministic parser fallback (\textbf{M1}), and the two-sentence concise-span prompt (\textbf{M2}), along with Val-Selected M2 Strict EM, M2 Substring EM, unanswered rate collapse (\textbf{Unans}: M0 $\to$ M2), and exact \texttt{Qwen3} M2 Test token decomposition.}
\label{tab:hs2_musique_ood}
\vspace{4pt}
\resizebox{\textwidth}{!}{%
\begin{tabular}{lcccccccccc}
\toprule
 & \multicolumn{7}{c}{\textbf{MuSiQue Test ($N{=}445$, Strict / Substring EM \% \& Unanswered \%)}} & \multicolumn{3}{c}{\textbf{M2 Tokens (exact)}} \\
\cmidrule(lr){2-8} \cmidrule(lr){9-11}
\textbf{Family / $\beta_{\text{KL}}$ (runs)} & \textbf{M0 Strict} & \textbf{M1 +FB} & \textbf{M2 Concise} & \textbf{$\Delta$ (M2$-$M0)} & \textbf{Val-Sel M2} & \textbf{M2 Sub} & \textbf{Unans (M0$\to$M2)} & \textbf{Think} & \textbf{Ans} & \textbf{Total} \\
\midrule
Base \texttt{Qwen3-1.7B} (1) & 24.27 & 24.49 & 29.66 & $+5.39$ & 29.66 & 30.1 & $6.3 \to 3.8$ & 1,585 & 11 & 1,596 \\
DPO $\beta$ sweep (8) & \textbf{25.20 $\pm$ 1.06} & \textbf{25.28 $\pm$ 1.05} & \textbf{31.29 $\pm$ 1.19} & $+6.10$ & \textbf{31.52 $\pm$ 1.33} & \textbf{32.2} & $2.9 \to 1.7$ & 1,353 & 11 & 1,364 \\
\midrule
SC $\beta_{\text{KL}}{=}0.01$ (3) & 13.71 $\pm$ 1.19 & 14.98 $\pm$ 1.15 & 20.22 $\pm$ 3.33 & $+6.52$ & 25.02 $\pm$ 1.46 & 21.0 & $14.6 \to 1.2$ & 603 & 11 & 614 \\
SC $\beta_{\text{KL}}{=}0.03$ (3) & 14.98 $\pm$ 5.39 & 16.78 $\pm$ 4.25 & 25.92 $\pm$ 2.49 & $+10.94$ & 26.44 $\pm$ 1.72 & 26.5 & $11.4 \to 1.2$ & 740 & 11 & 752 \\
SC $\beta_{\text{KL}}{=}0.04$ (3) & 11.91 $\pm$ 1.12 & 13.93 $\pm$ 1.92 & 26.97 $\pm$ 0.98 & $\mathbf{+15.06}$ & 27.27 $\pm$ 0.91 & 27.9 & $18.1 \to 1.4$ & 813 & 12 & 825 \\
SC $\beta_{\text{KL}}{=}0.05$ (3) & 16.25 $\pm$ 0.91 & 18.73 $\pm$ 0.47 & 27.57 $\pm$ 1.80 & $+11.31$ & 27.42 $\pm$ 1.76 & 28.5 & $18.1 \to 1.9$ & 900 & 11 & 912 \\
SC $\beta_{\text{KL}}{=}0.06$ (3) & 16.18 $\pm$ 0.59 & 18.13 $\pm$ 0.85 & \textbf{29.06 $\pm$ 2.03} & $+12.88$ & 28.09 $\pm$ 1.25 & \textbf{29.9} & $15.0 \to \mathbf{0.5}$ & 874 & 12 & 886 \\
SC $\beta_{\text{KL}}{=}0.08$ (5) & 16.09 $\pm$ 1.94 & 17.53 $\pm$ 1.94 & 27.19 $\pm$ 1.30 & $+11.10$ & 26.88 $\pm$ 1.29 & 28.0 & $13.9 \to 2.0$ & 1,041 & 14 & 1,055 \\
SC $\beta_{\text{KL}}{=}0.10$ (2) & 18.76 $\pm$ 1.11 & 19.78 $\pm$ 1.59 & 26.97 $\pm$ 1.91 & $+8.20$ & \textbf{29.55 $\pm$ 1.11} & 27.5 & $9.4 \to 4.0$ & 1,257 & 11 & 1,268 \\
SC $\beta_{\text{KL}}{=}0.20$ (3) & 19.93 $\pm$ 2.08 & 20.45 $\pm$ 2.55 & 28.69 $\pm$ 1.11 & $+8.76$ & 28.61 $\pm$ 0.26 & 29.4 & $9.2 \to 4.0$ & 1,318 & 11 & 1,330 \\
SC $\beta_{\text{KL}}{=}0.30$ (3) & 19.63 $\pm$ 1.11 & 20.15 $\pm$ 1.24 & 28.01 $\pm$ 0.94 & $+8.39$ & 27.79 $\pm$ 1.50 & 28.9 & $8.2 \to 6.1$ & 1,565 & 11 & 1,576 \\
\midrule
All CSS SC (28) & 16.28 $\pm$ 3.11 & 17.74 $\pm$ 2.74 & 26.76 $\pm$ 2.92 & $+10.48$ & 27.34 $\pm$ 1.61 & 27.6 & $13.3 \to 2.4$ & 1,006 & 12 & 1,018 \\
\bottomrule
\end{tabular}%
}
\end{table}

\paragraph{Single-pass MuSiQue transfer and zero-retraining inference fixes (\textbf{M0 $\to$ M1 $\to$ M2}).}
Under the vanilla MuSiQue prompt (\textbf{M0}, using Case~III's vanilla prompt across all 219 checkpoints, where across-checkpoint means ranged from $14.32$--$21.07\%$ for Self-Critic vs.\ $24.04\%$ Base and $25.09\%$ DPO), our forensic loss audit revealed that over half of Self-Critic's Strict-EM losses against DPO were not reasoning errors at all, but either omitted \texttt{<answer>} tags or conversational full-sentence wrappers around the correct entity (averaging $150$ visible-answer tokens for Self-Critic vs.\ $113$ for DPO). To test this diagnosis causally across all 37 final checkpoints plus every run's zero-leakage MuSiQue validation-selected checkpoint (selected solely on Validation $N=579$ before touching Test $N=445$), we evaluated two progressive zero-retraining inference-time fixes uniformly across Base, all 8 DPO runs, and all 28 Self-Critic runs (Figure~\ref{fig:hs2_musique_ood} and Table~\ref{tab:hs2_musique_ood}):
\textbf{M1} adds a zero-cost deterministic parser fallback on the exact M0 outputs when \texttt{<answer>...</answer>} is absent;
\textbf{M2} appends a two-sentence concise-span rule to the user prompt (``\emph{IMPORTANT FORMATTING RULE: After finishing your reasoning, ALWAYS wrap your final answer inside \texttt{<answer>} and \texttt{</answer>} tags (for example: \texttt{<answer>Paris</answer>}). Inside \texttt{<answer>...</answer>}, write ONLY the exact short answer (a name, entity, date, number, or brief phrase)---do NOT write a full sentence or explanation inside \texttt{<answer>...</answer>}.}''), scored under strict \texttt{<answer>} extraction with no fallback.
Three clear findings emerge:
\begin{enumerate}[leftmargin=1.8em]
    \item \textbf{Vanilla M0 suffers chat-format drift, and parser fallback alone (M1) cannot cure prose wrappers.} Under M0, the 28 Self-Critic finals average $16.28 \pm 3.11\%$ Strict EM vs.\ $24.27\%$ Base and $25.20 \pm 1.06\%$ DPO ($-8.92\text{ pp}$ gap), with $13.3\%$ unanswered ($14.6$--$18.1\%$ over $\beta_{\text{KL}} \in [0.01, 0.06]$). Adding M1 parser fallback removes missing-tag losses completely ($22.3\% \to 0.0\%$ of 224-pair losses) yet raises Self-Critic mean Strict EM by only $+1.46\text{ pp}$ ($16.28\% \to 17.74\%$), because recovered un-tagged replies remain full conversational sentences (\texttt{Sub-EM Prose} rises from $30.0\% \to 40.0\%$ of paired losses; Figure~\ref{fig:hs2_musique_ood}c).
    \item \textbf{Concise-span prompting (M2) lifts all 37 runs, cuts the SC--DPO gap in half, and restores Base-level accuracy at $35$--$45\%$ fewer tokens.} Under M2, \emph{every single one} of the 37 runs improves: Base rises $+5.39\text{ pp}$ ($24.27\% \to 29.66\%$), DPO rises $+6.10\text{ pp}$ ($25.20\% \to 31.29 \pm 1.19\%$; Val-Selected $31.52 \pm 1.33\%$; peak $\beta=0.01$ at $34.16\%$), and the 28 Self-Critic finals surge by $\mathbf{+10.48\text{ pp}}$ ($16.28 \pm 3.11\% \to \mathbf{26.76 \pm 2.92\%}$, per-run gains $+3.82$ to $+17.30\text{ pp}$; Val-Selected $\mathbf{27.34 \pm 1.61\%}$), cutting the SC--DPO Strict-EM gap by \textbf{49.2\%} ($-8.92 \to -4.53\text{ pp}$; Val-Selected $-4.18\text{ pp}$). Unanswered rates collapse across Self-Critic ($13.3\% \to \mathbf{2.4\%}$; $15.0\% \to 0.5\%$ at $\beta_{\text{KL}}=0.06$), and visible answers shrink uniformly from $113$--$168$ tokens down to $11$--$14$ tokens across all 37 models. Under exact two-sided McNemar tests against Base M2 ($29.66\%$), \textbf{22/28 Self-Critic finals overall} (\textbf{22/25} for $\beta_{\text{KL}} \ge 0.03$ and \textbf{18/19} for $\beta_{\text{KL}} \ge 0.05$) are statistically indistinguishable from Base ($p \ge 0.05$). Notably, $\beta_{\text{KL}}=0.06$ ($n=3$) reaches $\mathbf{29.06 \pm 2.03\%}$ while spending only \textbf{886 exact total tokens} ($-44.5\%$ vs.\ Base $1{,}596$, $-35.0\%$ vs.\ DPO $1{,}364$)---led by $\beta_{\text{KL}}=0.06$ Seed~2 at $\mathbf{31.01\%}$ ($+15.06\text{ pp}$ over M0; $+38/-32$ vs.\ Base, $p=0.550$; matching DPO's $31.29\%$ mean)---while $\beta_{\text{KL}}=0.20$ reaches $28.69 \pm 1.11\%$ ($1{,}330$ tokens) and Val-Selected $\beta_{\text{KL}}=0.10$ reaches $\mathbf{29.55 \pm 1.11\%}$ (led by $\beta_{\text{KL}}=0.10$ Seed~2 at step~200 with $\mathbf{30.34\%}$, $p=0.813$ vs.\ Base).
    \item \textbf{224-pair loss collapse ($52.3\% \to 1.5\%$) isolates the true $\beta_{\text{KL}} = 0.01$ reasoning-compression boundary.} Across all $8 \times 28 = 224$ DPO$\times$SC final pairs (Figure~\ref{fig:hs2_musique_ood}c), M2 reduces average paired losses from $55.32 \to 47.79$ per 445 items, collapses combined format/prose losses from \textbf{52.3\%} (M0: $22.3\%$ missing tag $+$ $30.0\%$ prose) $\to$ \textbf{40.0\%} (M1) $\to$ \textbf{1.5\%} (M2: $0.1\%$ missing tag $+$ $1.4\%$ prose), and nearly doubles average SC paired wins over DPO ($15.62 \to \mathbf{27.61}$ per 445). With format drift eliminated, $94.3\%$ of residual paired losses are genuine wrong-entity errors, cleanly isolating $\beta_{\text{KL}} = 0.01$ ($20.22 \pm 3.33\%$ finals, $603$ \texttt{<think>} tokens; $25.02\%$ Val-Selected) as the only regime with severe OOD reasoning compression. Combined with Section~\ref{sec:hs2_quality}'s critic tie-rate boundary ($\beta_{\text{KL}} \ge 0.06$), $\mathbf{\beta_{\text{KL}} \in [0.06, 0.20]}$ emerges as the balanced HelpSteer2 operating zone, while Case~III addresses strict multi-hop QA with task-aligned audit rubrics.
\end{enumerate}

For a cross-model check replicating Case~II (including the same inference-time fixes) on \texttt{Gemma-4-E2B-it} (17 runs, 58 core checkpoints, plus 35 after-fix checkpoints), see Appendix~\ref{app:hs2_gemma}.

\FloatBarrier
\section{Case Study III: Multi-Hop Grounded Question Answering on MuSiQue}
\label{sec:exp_musique}

Our third case study bridges the two themes of Cases~I and~II on multi-hop reading comprehension over long distractor contexts~\cite{trivedi2022musique}. Unlike HelpSteer2, MuSiQue provides verifiable exact-match reference answers $a_i^{\star}$ (and official aliases) requiring $2\text{--}4$ hops of compositional reasoning across distractor paragraphs. We evaluate both (i)~label-free discriminative critic-only training in the short-context regime (Case~IIIa, Section~\ref{sec:musique_short}), echoing the label-free problem-solving setup of Case~I, and (ii)~a full-data, budget-matched 8,192-token multi-seed study (Case~IIIb; 14 RL runs + base) that measures in-domain accuracy and length (Section~\ref{sec:musique_8k}), offline critic length sensitivity (Section~\ref{sec:musique_probe}), and out-of-domain (OOD) quality and inference-time token efficiency across three open-ended benchmarks (Section~\ref{sec:musique_ood}).

\subsection{Experimental Setup, Clean Evaluation Protocol, and Stabilization Progression}
\label{sec:musique_setup}

All MuSiQue experiments fine-tune \textbf{\texttt{Qwen/Qwen3-4B-Thinking-2507}} (full-parameter fine-tuning, $\text{lr}=10^{-6}$, batch $64 \times 8$ rollouts, low-variance KL penalty $\beta_{\text{KL}}=0.001$, no overlong buffer shaping) with native \texttt{<think>...</think>} reasoning active for both answers and critiques. The dataset is partitioned into strictly disjoint splits: \textbf{9,985 training rows}, \textbf{579 validation rows}, and \textbf{445 test rows}.

\paragraph{Eliminating Evaluation Confounds.}
Our audit of early MuSiQue runs uncovered three evaluation pitfalls that we systematically corrected in our unified evaluation and paired-comparison harness:
\begin{enumerate}[leftmargin=1.8em]
    \item \emph{Strict Two-Stage Validation-to-Test Selection}: Every checkpoint is evaluated with all self-critic paths disabled (greedy decoding, $T=0$). For each arm, the best checkpoint step is selected on the 579-row validation split and reported once on the 445-row test split (alongside final step-312 numbers in the full-data 8k study).
    \item \emph{Removal of Prompt-Length Filtering}: Filtering prompts at $2{,}048$ tokens retains only the shortest $30\%$ ($135/445$) of test questions (median MuSiQue test prompt is $2{,}187$ tokens), inflating peak accuracy by $\sim 1.27\,\text{SE} \approx 5.5\text{ pp}$. Our clean evaluator scores all $579$ validation and $445$ test rows without prompt filtering.
    \item \emph{Identical Question Sets}: All arms are evaluated on exactly the same questions, enabling paired question-level permutation tests. In the short-context study (Section~\ref{sec:musique_short}), we report the training-reward score ($1.0$ for exact match, $0.1$ for a well-formed \texttt{<answer>} span with a wrong answer, $0.0$ if unclosed \texttt{<think>} or missing \texttt{<answer>}); in the full-data 8k study (Section~\ref{sec:musique_8k}), we report strict Exact Match (EM), Alias EM (against official MuSiQue aliases), unanswered rate, and exact token counts split into thinking and visible-answer tokens.
\end{enumerate}

\paragraph{Four Stabilization Fixes from 4k Development Runs to 8k Multi-Seed Training.}
Earlier 4,096-token runs on the full 9,985-row dataset exposed four failure modes in naive joint QA self-critic RL ($\alpha = 0.5$) that we resolved in sequence:
\begin{enumerate}[leftmargin=1.8em]
    \item \emph{Single chat-template application}: passing a pre-templated grading prompt into the rollout prompt buffer previously wrapped the chat user-turn header (\texttt{<|im\_start|>user}) twice; fixing this ensures grading prompts apply the template once.
    \item \emph{Cap-truncation penalty and per-question critic group baseline}: unfixed $\alpha=0.5$ collapsed after step 156 ($0.573 \to 0.427$ Test EM) when critiques hit the 4,096-token cap ($16\%$ clip rate), went unscored, and defaulted to $s_{\text{critic}}=0$ (earning maximal reward $+1.0$ on wrong answers). Penalizing cap-truncated/unparseable critiques ($r_{\text{unscored}}=-1.0$) and normalizing critic advantages within each question's 8 rollouts eliminated late collapse ($0.611$ vs.\ GRPO $0.620$ at 4k).
    \item \emph{Grounded MuSiQue 4-gate checklist, alias labels, unanswered gating, and class-balanced critic advantages}: replacing generic 6-rubric CoT grading with the binary MuSiQue checklist R7A (Section~\ref{sec:rubrics}), supervising $r^{\text{critic}}$ on gold or official answer aliases while keeping $r^{\text{gen}}$ on strict EM, gating unanswered rollouts, and applying post-normalization inverse-frequency class weights with $p_{\text{fp}}=1.0$ (Eq.~\ref{eq:qa_class_weight}) stopped critic approval-rate drift, shrinking the Epoch-2 calibration gap from $+0.175$ to $+0.009$.
    \item \emph{Budget-matching at 8,192 tokens, unanswered rollout penalty, and online EMA rubric weights}: raising both training and evaluation to an 8,192-token response budget (14,336-token prompt cap, 18,432-token total context) puts every arm on an identical budget and lets us isolate the effect of a mild unanswered-rollout penalty ($r_{\text{unans}}=-0.1$, \texttt{pen} arm) versus no penalty (\texttt{sc} arm) and online correlation-based EMA weights on the 6-item default QA rubric (\texttt{ema} arm).
\end{enumerate}
\paragraph{QA rubrics and the grounded checklist (R7A).}
In our initial 6-rubric QA baseline, the critic evaluated answers across $M=6$ equal-weighted criteria,
\[
\begin{aligned}
\mathcal{R}_{\text{QA}}^{\text{6-rub}} = \bigl\{&\text{Context Grounding},\; \text{Question Addressed},\; \text{Reasoning Validity}, \\
&\text{Answer Span Precision},\; \text{Formatting Correctness},\; \text{Final Answer Accuracy}\bigr\},
\end{aligned}
\]
outputting $\text{Final Score: }\backslash\text{boxed}\{\frac{1}{6}\sum_{m=1}^6 s_m\}$. Auditing training dynamics revealed a structural flattery floor, an instance of the partial-credit relaxation gap~\cite{dash2026softsverl}: because five of the six rubrics score process and formatting while only Rubric~6 checks final-answer correctness, a well-formatted trace with the wrong entity still receives $5/6 \approx 0.833$. At Step~0, the critic scored its own drafts at $\sim 0.85$ when exact-match accuracy was $\sim 0.58$, a $+0.27$ calibration gap ($\bar{s}_{\text{critic}} - \bar{g}$). Even with online correlation-based rubric weights, this 6-item rubric shifts weight onto answer-span precision and formatting and over-compresses responses in Epoch~2 (Section~\ref{sec:musique_8k}). To eliminate process flattery, our grounded binary multi-hop checklist R7A separates the graded response's \texttt{Proposed reasoning} from its extracted \texttt{Proposed final answer} and enforces four checks before emitting $\backslash\text{boxed}\{0 \text{ or } 1\}$:
\begin{enumerate}[leftmargin=1.8em]
    \item \textbf{Per-Hop Relation Quotes:} Decompose the question into its $2\text{--}4$ hops and output \texttt{Hop }$h$\texttt{: "<quoted sentence>" -> <entity>}, verifying that the quoted sentence states the exact relation asked (e.g., ``directed by'' vs.\ ``produced by'').
    \item \textbf{Last Hop and Entity Type:} Verify that the proposed final answer is the terminal hop entity rather than an intermediate bridge entity and matches the requested ontological type (e.g., a city vs.\ a county).
    \item \textbf{Strongest Alternative Falsification:} Explicitly name the strongest alternative candidate supported by the context (\texttt{Alternative: <entity or none>}) and test whether it fits better.
    \item \textbf{Bare-Entity Wording Check:} Verify that the answer matches MuSiQue's minimal reference span convention (e.g., \emph{``Springfield''} rather than \emph{``Springfield, Illinois''}), outputting $0$ whenever no final answer was extracted.
\end{enumerate}
\subsection{Short-Context Label-Free Discriminative Parity (3,889 Prompts, 150 Steps)}
\label{sec:musique_short}

Table~\ref{tab:musique_short} compares two arms trained on the $3{,}889$ prompts with length $\le 2{,}048$ tokens ($60$ steps/epoch, evaluated at steps $50, 100, 150$ on the full $579$ validation and $445$ test rows):
(1)~\textbf{Supervised GRPO} (2 seeds, Seed~1 and Seed~2, rewarded directly by exact match); and
(2)~\textbf{Label-Free Critic-Only Discriminative} (1 seed, $P_{\text{rubber}}=2.0, P_{\text{inv}}=2.0$, where only the critic is trained on clean vs.\ $\mathcal{M}_{\text{cog}}$-corrupted drafts and gold answers are never used).

\begin{table}[tbp]
\centering
\caption{Clean evaluation on MuSiQue (579 validation rows, 445 test rows) for the 150-step short-context regime (\texttt{Qwen3-4B-Thinking-2507}), reporting the short-context training-reward score (Section~\ref{sec:musique_setup}). Critic-Only Discriminative is a single-seed ($n=1$) proof-of-concept run; step-0 Base was evaluated under Strict EM in Table~\ref{tab:musique_8k_indomain} ($49.66\%$ Test EM) rather than this reward metric. Bold denotes the validation-selected step per arm.}
\label{tab:musique_short}
\vspace{4pt}
\resizebox{\textwidth}{!}{%
\begin{tabular}{llccccccc}
\toprule
\textbf{Arm} & \textbf{Trains} & \textbf{Gold Answer} & \multicolumn{3}{c}{\textbf{Validation Score ($N=579$)}} & \multicolumn{3}{c}{\textbf{Test Score ($N=445$)}} \\
\cmidrule(lr){4-6} \cmidrule(lr){7-9}
 & & \textbf{Used?} & Step 50 & Step 100 & Step 150 & Step 50 & Step 100 & Step 150 \\
\midrule
GRPO (Seed 1) & Generator only & Yes (EM) & 0.4527 & 0.4605 & \textbf{0.4658} & 0.4210 & 0.4437 & \textbf{0.4444} \\
GRPO (Seed 2) & Generator only & Yes (EM) & 0.4791 & 0.4713 & \textbf{0.4807} & 0.4775 & 0.4964 & \textbf{0.4798} \\
\emph{GRPO 2-Seed Mean} & Generator only & Yes (EM) & \emph{0.4659} & \emph{0.4659} & \emph{0.4733} & \emph{0.4493} & \emph{0.4701} & \emph{0.4621} \\
\midrule
\textbf{Critic-Only Discriminative (Seed 1)} & Critic only & \textbf{Never} & 0.5028 & \textbf{0.5196} & 0.5123 & 0.4382 & \textbf{0.4760} & 0.4874 \\
\bottomrule
\end{tabular}%
}
\end{table}

\paragraph{Single-Seed Label-Free Parity with Supervised GRPO.}
In this single-seed ($n=1$) check, Critic-Only Discriminative training updates zero answer tokens and never observes a gold answer, yet reaches \textbf{0.4760} on test at its validation-selected step (100), versus $0.4621$ for the GRPO 2-seed mean at its validation-selected step (150), and \textbf{0.4874} at step 150; pooled over validation and test at step 150 ($N=1{,}024$), it scores $0.5015$ vs.\ $0.4684$ for GRPO. While multi-seed replication remains future work, this indicates that learning to spot $\mathcal{M}_{\text{cog}}$ entity/date substitutions can reach label-supervised GRPO performance on short-context MuSiQue.

\subsection{Full-Data Budget-Matched 8k Multi-Seed Study (14 RL Runs + Base)}
\label{sec:musique_8k}

We next train four arms on the full 9,985-question dataset for 2 epochs (312 steps, checkpoints every 52 steps, 8$\times$H100 80GB, 8,192-token response budget in both training and evaluation; full configuration summary in Appendix~\ref{app:musique_extra}), varying only the data-shuffling random seed across replicates:
\textbf{GRPO} (3 seeds),
\textbf{Self-Critic + unanswered penalty (\texttt{pen})} (3 seeds; $\alpha=0.5$, grounded R7A checklist, alias labels, unanswered gating, class-balanced advantages, $p_{\text{fp}}=1.0$, $r_{\text{unans}}=-0.1$),
\textbf{Self-Critic, no penalty (\texttt{sc})} (5 seeds; identical to \texttt{pen} except $r_{\text{unans}}=0.0$), and
\textbf{Self-Critic, EMA (\texttt{ema})} (3 seeds; $\alpha=0.5$, 6-rubric default QA prompt with online correlation EMA weights and $r_{\text{unans}}=-0.1$).

\begin{table}[tbp]
\centering
\caption{\textbf{In-domain MuSiQue Test evaluation ($N=445$, 8,192-token greedy clean eval)} across all 14 RL runs + Base (\texttt{Qwen3-4B-Thinking-2507}). Top: validation-selected checkpoints; bottom: final step-312 checkpoints with thinking/answer token breakdown. Mean $\pm$ SD over seeds; bold = best per column.}
\label{tab:musique_8k_indomain}
\vspace{4pt}
\resizebox{\textwidth}{!}{%
\begin{tabular}{lclcccc}
\toprule
\textbf{Arm} & \textbf{Seeds} & \textbf{Selected Steps / Per-Seed Strict EM (\%)} & \textbf{Test Strict EM} & \textbf{Test Alias EM} & \textbf{Unanswered} & \textbf{Mean Tokens (Think / Ans)} \\
\midrule
\multicolumn{7}{l}{\textit{Validation-selected checkpoint $\to$ Test ($N=445$)}} \\
Base (no RL) & 1 & step 0 & 49.66\% & 55.96\% & 6.29\% & 4,248 \\
GRPO (\texttt{grpo}) & 3 & \texttt{312, 260, 260} \,(61.12, 61.12, 63.37) & 61.87 $\pm$ 1.30\% & 68.09 $\pm$ 1.19\% & 1.12 $\pm$ 0.90\% & 3,052 $\pm$ 584 \\
\textbf{SC + penalty (\texttt{pen})} & 3 & \texttt{260, 208, 260} \,(63.82, 62.92, 61.35) & \textbf{62.70 $\pm$ 1.25\%} & \textbf{69.06 $\pm$ 1.24\%} & 0.30 $\pm$ 0.13\% & 3,008 $\pm$ 158 \\
\textbf{SC, no penalty (\texttt{sc})} & 5 & \texttt{312, 312, 260, 260, 312} \,(60.22--64.94) & 62.20 $\pm$ 1.77\% & 68.63 $\pm$ 1.84\% & 2.16 $\pm$ 1.12\% & 3,699 $\pm$ 192 \\
SC, EMA (\texttt{ema}) & 3 & \texttt{312, 208, 312} \,(60.67, 62.02, 60.90) & 61.20 $\pm$ 0.72\% & 67.57 $\pm$ 1.28\% & \textbf{0.22 $\pm$ 0.39\%} & \textbf{1,932 $\pm$ 769} \\
\midrule
\multicolumn{7}{l}{\textit{Final checkpoint (step 312) $\to$ Test ($N=445$)}} \\
Base (no RL) & 1 & --- & 49.66\% & 55.96\% & 6.29\% & 4,248 \,(3,665 / 582) \\
GRPO (\texttt{grpo}) & 3 & (61.12, 62.47, 63.60) & 62.40 $\pm$ 1.24\% & 68.39 $\pm$ 1.17\% & 0.52\% & 2,985 $\pm$ 531 \,(2,698 / 286) \\
\textbf{SC + penalty (\texttt{pen})} & 3 & (64.04, 64.94, 62.25) & \textbf{63.75 $\pm$ 1.37\%} & \textbf{69.51 $\pm$ 1.24\%} & \textbf{0.07\%} & 2,943 $\pm$ 168 \,(2,534 / 408) \\
\textbf{SC, no penalty (\texttt{sc})} & 5 & (60.22, 61.35, 62.92, 61.57, 64.94) & 62.20 $\pm$ 1.81\% & 68.76 $\pm$ 1.99\% & 2.02\% & 3,645 $\pm$ 222 \,(3,229 / 415) \\
SC, EMA (\texttt{ema}) & 3 & (60.67, 61.35, 60.90) & 60.97 $\pm$ 0.34\% & 67.34 $\pm$ 0.79\% & 0.30\% & \textbf{1,816 $\pm$ 589} \,(1,552 / 263) \\
\bottomrule
\end{tabular}%
}
\end{table}

\begin{figure}[tbp]
\centering
\includegraphics[width=\textwidth]{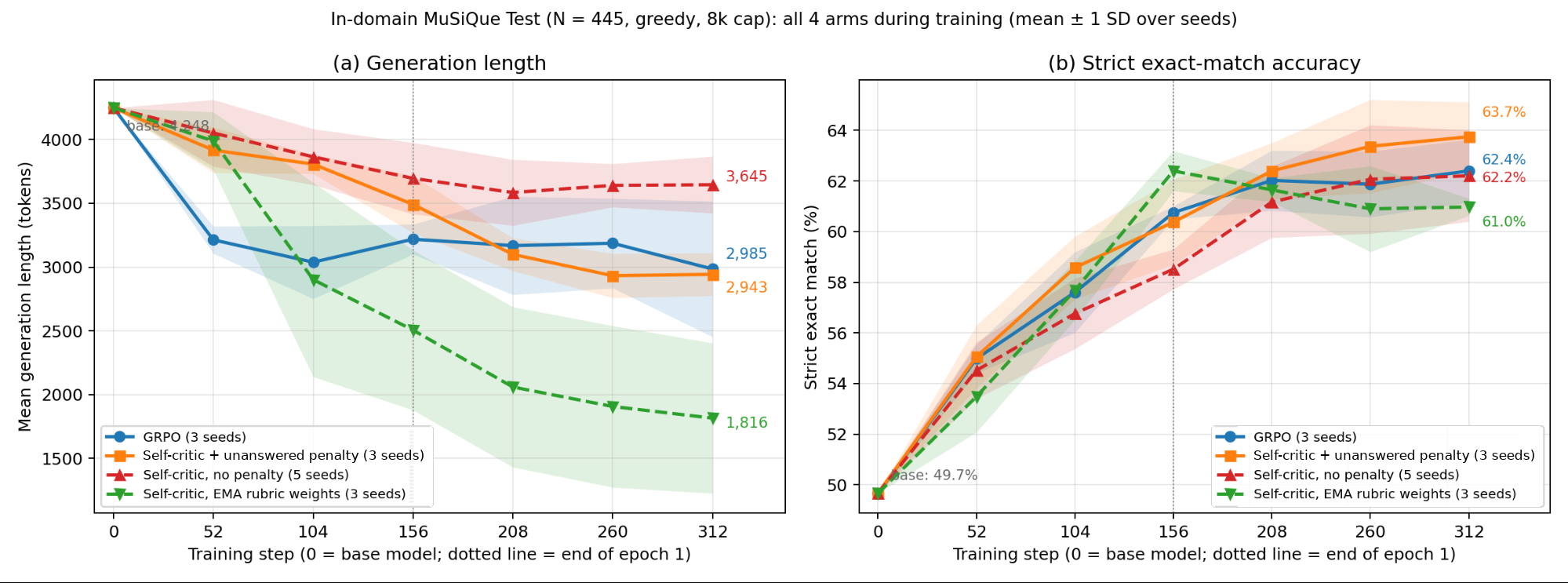}
\caption{\textbf{In-domain MuSiQue Test trajectories ($N=445$, greedy, 8k cap)} across training steps 0--312 (mean $\pm$ 1 SD over seeds; dotted vertical line = end of Epoch~1). (a)~Mean generated tokens per response; (b)~strict exact-match accuracy. The orange \texttt{Self-critic + unanswered penalty} (\texttt{pen}) arm applies $r_{\text{unans}}=-0.1$ on truncated/unanswered rollouts only.}
\label{fig:musique_indomain_curves}
\end{figure}

Table~\ref{tab:musique_8k_indomain} and Figure~\ref{fig:musique_indomain_curves} summarize the in-domain MuSiQue results (token decomposition curves appear in Appendix~\ref{app:musique_extra}, Figure~\ref{fig:musique_indomain_decomp}):
\begin{itemize}[leftmargin=1.5em]
    \item \textbf{Penalized Self-Critic (\texttt{pen}, 3 seeds) achieves the highest accuracy at matched total length}: $63.75 \pm 1.37\%$ strict EM ($69.51 \pm 1.24\%$ alias EM, $0.07\%$ unanswered) at step 312 and $62.70 \pm 1.25\%$ at validation-selected checkpoints, versus $62.40 \pm 1.24\%$ ($61.87 \pm 1.30\%$ val-selected) for GRPO. At step 312, \texttt{pen} matches GRPO's total length ($2{,}943 \pm 168$ vs.\ $2{,}985 \pm 531$ tokens) while using slightly fewer thinking tokens ($2{,}534$ vs.\ $2{,}698$) and preserving $43\%$ fuller visible explanations ($408$ vs.\ $286$ answer tokens). Under question-averaged paired permutation tests at step 312, $\texttt{pen} - \texttt{grpo} = +1.35\text{ pp}$ ($95\%$ CI $[-0.82, +3.52]$, $p=0.23$; on $N=445$ questions, the 80\%-power minimum detectable effect is $\sim 2.8\text{ pp}$), while $\texttt{pen}$ significantly beats both \texttt{sc} ($+1.54\text{ pp}$, $[+0.04, +3.06]$, $p=0.0495$) and \texttt{ema} ($+2.77\text{ pp}$, $[+0.82, +4.72]$, $p=0.0046$).
    \item \textbf{No-Penalty Self-Critic (\texttt{sc}, 5 seeds) matches GRPO on accuracy while preserving fuller explanations}: $62.20 \pm 1.77\%$ val-selected and $62.20 \pm 1.81\%$ at step 312 ($\texttt{sc} - \texttt{grpo} = -0.19\text{ pp}$, $[-1.98, +1.57]$, $p=0.84$). In domain, however, \texttt{sc} stays $+22\%$ longer than GRPO ($3{,}645 \pm 222$ vs.\ $2{,}985 \pm 531$ tokens) with $415$ visible-answer tokens (vs.\ $286$ for GRPO) and $2.02\%$ unanswered rollouts.
    \item \textbf{Unconstrained EMA Rubric Weights (\texttt{ema}, 3 seeds) over-compress in Epoch~2}: \texttt{ema} peaks at the end of Epoch~1 ($62.4 \pm 0.8\%$ at step 156) as its online weights shift onto answer-span precision and formatting, then over-compresses through Epoch~2 down to $1{,}816 \pm 589$ tokens and $60.97 \pm 0.34\%$ strict EM at step 312 ($-2.77\text{ pp}$ vs.\ \texttt{pen}, $p=0.0046$). This mirrors our Math and HelpSteer2 findings: unconstrained surface/format rubric weights distort the critic signal.
\end{itemize}

\subsection{Offline Critic Length-Sensitivity Probe (4,632 Base Answers)}
\label{sec:musique_probe}

Why is Self-Critic \emph{not} shorter than GRPO in domain (especially early in training), yet---as Section~\ref{sec:musique_ood} shows---significantly shorter than GRPO out of domain? To isolate the critic's own length preferences from policy drift, we froze $579 \times 8 = 4{,}632$ base-model rollouts on the MuSiQue validation split and graded the exact same drafts with the step-0 base critic, the step-312 no-penalty critic (\texttt{sc}, Seed~1), and the step-312 penalized critic (\texttt{pen}, Seed~1). Table~\ref{tab:musique_probe} reports the results.

\begin{table}[tbp]
\centering
\caption{\textbf{Offline critic length-sensitivity probe} on $579 \times 8 = 4{,}632$ fixed base-model MuSiQue validation answers. Slopes measure change in critic approval rate per $+1{,}000$ tokens within the same question on correct answers (95\% intervals in brackets).}
\label{tab:musique_probe}
\vspace{4pt}
\resizebox{\textwidth}{!}{%
\begin{tabular}{lccccc}
\toprule
\textbf{Critic Model} & \textbf{\shortstack{Approval\\(Correct / Wrong)}} & \textbf{\shortstack{Within-Q\\AUC}} & \textbf{\shortstack{Within-Q Slope on Correct\\(per +1k Total Tokens)}} & \textbf{\shortstack{Shortest vs.\ Longest\\Correct Answer}} & \textbf{\shortstack{Joint Slope: per +1k Think\\ / per +1k Answer Tokens}} \\
\midrule
Base (step 0) & 96.8\% / 75.5\% & 0.616 & $-1.9$ pp $[-3.2, -0.8]$, $p=0.0006$ & $+1.4$ pp ($p=0.22$) & $-2.4$ pp / $+1.4$ pp (n.s.) \\
No-penalty SC (step 312, Seed 1) & 78.5\% / 35.4\% & \textbf{0.647} & \textbf{$-6.3$ pp} $[-8.4, -4.2]$, $p<10^{-4}$ & \textbf{$+9.0$ pp} ($p<10^{-4}$) & \textbf{$-7.0$ pp} / $-1.1$ pp (n.s.) \\
Penalized SC (step 312, Seed 1) & 70.1\% / 28.8\% & 0.630 & \textbf{$-10.5$ pp} $[-12.9, -8.2]$, $p<10^{-4}$ & \textbf{$+15.2$ pp} ($p<10^{-4}$) & \textbf{$-11.0$ pp} / $-6.7$ pp \\
\bottomrule
\end{tabular}%
}
\end{table}

The probe reveals a crisp two-part mechanism:
\begin{enumerate}[leftmargin=1.8em]
    \item \textbf{Early in-domain leniency explains slower in-domain compression}: At step~0, the base critic approves $96.8\%$ of correct answers ($97$--$99\%$ up to 4k tokens; tiny slope $-1.9\text{ pp}$ per $+1$k tokens) and $75.5\%$ of wrong answers. Early in training, the critic is therefore lenient toward long multi-hop traces, whereas GRPO's binary exact-match reward penalizes long wrong rollouts immediately from step~1 (driving GRPO's sharp length drop by step 52 in Figure~\ref{fig:musique_indomain_curves}a).
    \item \textbf{Trained critics selectively penalize \texttt{<think>} rumination, not visible explanations}: By step~312, critic discrimination improves (within-question AUC $0.616 \to 0.647$ for \texttt{sc}, $0.630$ for \texttt{pen}) while false-positive approval drops by more than half ($75.5\% \to 35.4\%$ / $28.8\%$). Simultaneously, the trained critics acquire a strong anti-length slope concentrated on \texttt{<think>} tokens: $-7.0\text{ pp}$ per $+1$k thinking tokens (vs.\ $-1.1\text{ pp}$, n.s., on visible answer tokens) for \texttt{sc}, and $-11.0\text{ pp}$ per $+1$k thinking tokens (vs.\ $-6.7\text{ pp}$ on answer tokens) for \texttt{pen}. Because the policy shares weights with its critic, this learned preference against verbose internal deliberation transfers directly to out-of-domain inference while preserving thorough visible explanations.
\end{enumerate}

\subsection{Out-of-Domain Generalization and Inference-Time Token Efficiency (1,316 Responses/Model)}
\label{sec:musique_ood}

\begin{figure}[tbp]
\centering
\includegraphics[width=\textwidth]{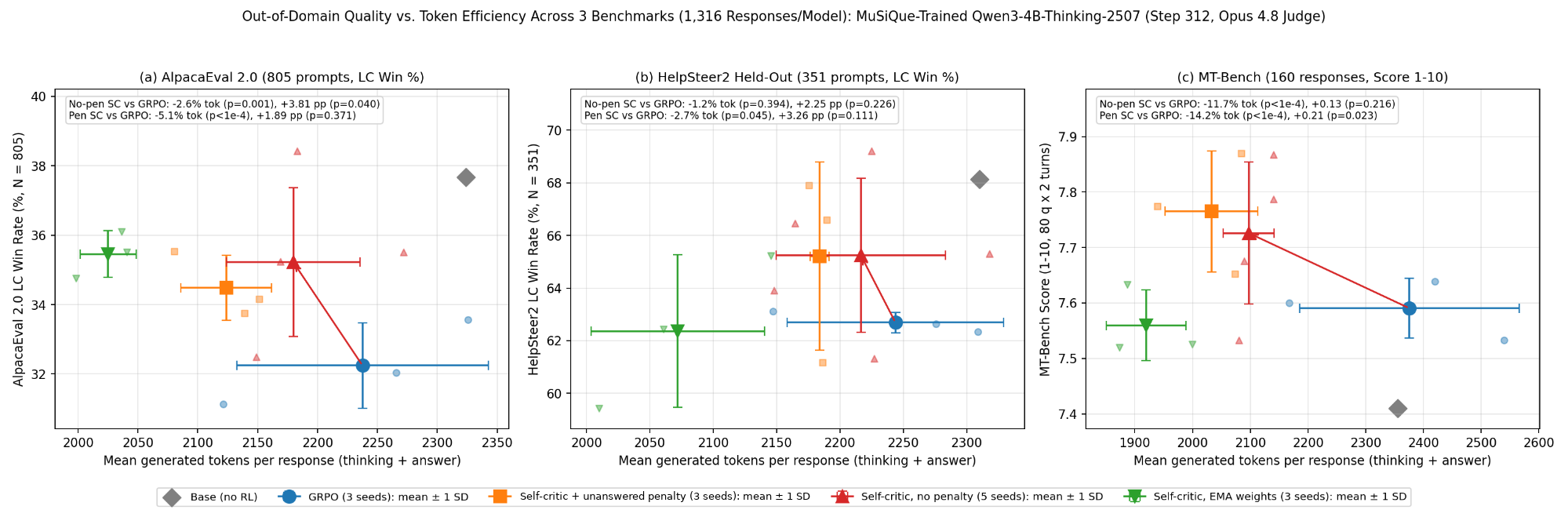}
\caption{\textbf{Out-of-domain quality vs.\ inference-time token efficiency across 3 benchmarks (1,316 responses/model)} for MuSiQue-trained \texttt{Qwen3-4B-Thinking-2507} at step 312 (Opus~4.8 judge; error bars = $\pm$1 SD over seeds; up-left is better). Both No-Penalty SC (red) and Penalized SC (orange; \texttt{pen}, $r_{\text{unans}}=-0.1$ on unanswered rollouts) dominate GRPO (blue) on quality and inference length simultaneously.}
\label{fig:musique_ood_pareto_lc}
\end{figure}

\begin{figure}[tbp]
\centering
\includegraphics[width=\textwidth]{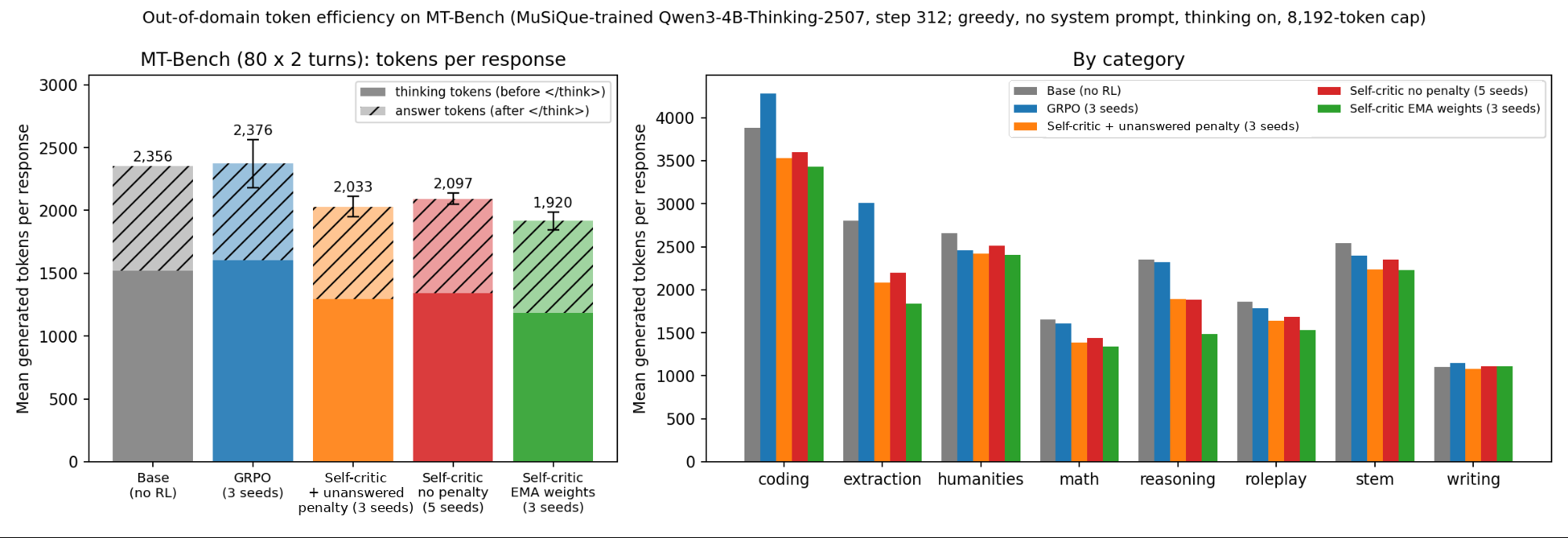}
\caption{\textbf{Out-of-domain inference token efficiency on MT-Bench (80 $\times$ 2 turns)} for MuSiQue-trained models at step 312. Left: mean generated tokens per response split into thinking tokens (solid) and visible-answer tokens (hatched). Right: per-category token counts showing consistent reductions across coding, extraction, math, reasoning, roleplay, and STEM.}
\label{fig:musique_ood_mtbench_tokens}
\end{figure}

To test how MuSiQue RL affects general instruction following and serving-time token cost outside QA, we evaluated all 15 checkpoints (Base + all 14 step-312 RL models, with all critic paths disabled, greedy decoding, thinking on, 8,192-token cap, no system prompt) across three open-ended benchmarks totaling \textbf{1,316 responses per model}, all judged by \texttt{claude-opus-4-8}:
\textbf{MT-Bench} (80 questions $\times$ 2 turns $= 160$ responses),
\textbf{AlpacaEval~2.0} (805 prompts, LC and Raw win rate), and
\textbf{HelpSteer2 Held-Out} (351 prompts, position-swapped LC and Raw win rate plus 5 attributes).
Tables~\ref{tab:musique_ood_summary} and~\ref{tab:musique_ood_tests} and Figures~\ref{fig:musique_ood_pareto_lc} and~\ref{fig:musique_ood_mtbench_tokens} report the results (raw-win-rate Pareto plots and MT-Bench per-category rating diffs appear in Appendix~\ref{app:musique_extra}, Figures~\ref{fig:musique_ood_pareto_raw}--\ref{fig:musique_ood_mtbench_breakdown}).

\begin{table}[tbp]
\centering
\caption{\textbf{Out-of-domain evaluation across 3 benchmarks (1,316 responses/model)} for MuSiQue-trained \texttt{Qwen3-4B-Thinking-2507} at step 312 (Opus~4.8 judge, mean $\pm$ SD over seeds). Bold = best among the four RL arms per metric (higher for quality, lower for inference tokens).}
\label{tab:musique_ood_summary}
\vspace{4pt}
\resizebox{\textwidth}{!}{%
\begin{tabular}{lccccccc}
\toprule
\textbf{Arm} & \textbf{\shortstack{MT-Bench\\Score (1--10)}} & \textbf{\shortstack{MT-Bench Tokens\\(Think / Ans)}} & \textbf{\shortstack{AlpacaEval LC / Raw\\Win \% ($N=805$)}} & \textbf{\shortstack{AlpacaEval\\Tokens}} & \textbf{\shortstack{HelpSteer2 LC / Raw\\Win \% ($N=351$)}} & \textbf{\shortstack{HS2 Helpfulness /\\Coherence}} & \textbf{\shortstack{HelpSteer2\\Tokens}} \\
\midrule
Base (no RL) & 7.41 & 2,356 \,(1,519 / 834) & 37.68\% / 25.25\% & 2,324 & 68.14\% / 69.08\% & 2.831 / 3.189 & 2,310 \\
\midrule
GRPO (3 seeds) & 7.59 $\pm$ 0.05 & 2,376 $\pm$ 190 \,(1,604 / 769) & 32.25 $\pm$ 1.23\% / 24.81 $\pm$ 1.43\% & 2,238 $\pm$ 105 & 62.69 $\pm$ 0.39\% / 66.18 $\pm$ 0.59\% & 2.840 / 3.204 & 2,244 $\pm$ 85 \\
\textbf{SC + penalty (3s)} & \textbf{7.77 $\pm$ 0.11} & 2,033 $\pm$ 81 \,(1,293 / 736) & 34.48 $\pm$ 0.93\% / 26.05 $\pm$ 0.77\% & 2,124 $\pm$ 38 & 65.22 $\pm$ 3.57\% / \textbf{68.96 $\pm$ 2.17\%} & \textbf{2.892 / 3.286} & 2,184 $\pm$ 7 \\
\textbf{SC, no penalty (5s)} & 7.73 $\pm$ 0.13 & 2,097 $\pm$ 44 \,(1,340 / 754) & 35.22 $\pm$ 2.14\% / \textbf{26.49 $\pm$ 1.56\%} & 2,180 $\pm$ 56 & \textbf{65.24 $\pm$ 2.93\%} / 68.40 $\pm$ 1.05\% & 2.872 / 3.259 & 2,216 $\pm$ 67 \\
SC, EMA (3 seeds) & 7.56 $\pm$ 0.06 & \textbf{1,920 $\pm$ 69} \,(1,186 / 731) & \textbf{35.46 $\pm$ 0.67\%} / 26.02 $\pm$ 1.82\% & \textbf{2,025 $\pm$ 23} & 62.37 $\pm$ 2.89\% / 66.75 $\pm$ 1.31\% & 2.851 / 3.225 & \textbf{2,072 $\pm$ 68} \\
\bottomrule
\end{tabular}%
}
\end{table}

\begin{table}[tbp]
\centering
\caption{\textbf{Two-sided permutation tests on OOD quality and inference tokens: Self-Critic vs.\ GRPO} (step 312). Paired prompt-level permutation contrasts (which, together with pooled logistic-regression LC contrasts, can differ slightly from simple differences of per-seed means in Table~\ref{tab:musique_ood_summary} due to per-item pairing and common valid-prompt intersections) and exact seed-level / attribute tests. Bold = statistically significant at $p < 0.05$.}
\label{tab:musique_ood_tests}
\vspace{4pt}
\footnotesize
\renewcommand{\arraystretch}{1.15}
\begin{tabular}{@{} >{\raggedright\arraybackslash}p{0.155\textwidth} >{\raggedright\arraybackslash}p{0.26\textwidth} >{\raggedright\arraybackslash}p{0.21\textwidth} >{\raggedright\arraybackslash}p{0.295\textwidth} @{}}
\toprule
\textbf{Benchmark} & \textbf{Quality Diff.\ (Paired Perm $p$)} & \textbf{Inference Token Diff.} & \textbf{Seed-Level / Attribute Tests} \\
\midrule
\multicolumn{4}{@{}l}{\textit{\textbf{No-Penalty Self-Critic (5 seeds) $-$ GRPO (3 seeds)}}} \\
MT-Bench (160) & $+0.13$ $[-0.06, +0.34]$ ($p=0.22$) & \textbf{$-$279 ($-$11.7\%), $p<0.0001$} \emph{(think $-16.5\%$)} & Seed-level tokens: \textbf{exact $p=0.036$} (5/5 $<$ 3/3); non-inf.\ within 0.10: $p=0.013$ \\
AlpacaEval~2.0 (805) & \textbf{LC $+$3.81 pp ($p=0.041$)}; \textbf{Raw $+$1.55 pp ($p=0.038$)} & \textbf{$-$58 ($-$2.6\%), $p=0.0011$} & Excl.\ 8k trunc.: Raw $+1.56$ pp ($p=0.041$), tok $-59$ ($p=0.0001$) \\
HelpSteer2 (351) & \textbf{Raw $+$2.42 pp ($p=0.023$)}; LC $+2.25$ pp ($p=0.23$) & $-27$ ($-1.2\%$) ($p=0.39$) & Seed-level Raw: \textbf{exact $p=0.036$} (5/5 $>$ 3/3); \textbf{Coh $+$0.055 ($p=0.0033$)}; \textbf{Verb $-$0.062 ($p=0.0009$)} \\
\textbf{Pooled OOD (1,316)} & \textbf{Pairwise Win $+$1.81 pp ($p=0.0031$)}; \textbf{3-Suite Z $+$0.050 SD ($p=0.0014$)} & \textbf{$-$76.5 ($-$3.4\%), $p<0.0001$} & Thinking tokens across all 1,316 items: \textbf{$-$44.2 ($-$3.7\%), $p=0.0029$} \\
\midrule
\multicolumn{4}{@{}l}{\textit{\textbf{Penalized Self-Critic (3 seeds) $-$ GRPO (3 seeds)}}} \\
MT-Bench (160) & \textbf{$+$0.21 $[+0.04, +0.40]$ ($p=0.023$)} & \textbf{$-$343 ($-$14.4\%), $p<0.0001$} \emph{(think $-19.4\%$)} & 8k-cap truncations cut from 10/480 (GRPO) to 2/480 (\texttt{pen}) \\
AlpacaEval~2.0 (805) & LC $+1.89$ pp ($p=0.38$); Raw $+1.43$ pp ($p=0.11$) & \textbf{$-$114 ($-$5.1\%), $p<0.0001$} & All 3/3 \texttt{pen} seeds beat all 3/3 GRPO seeds on LC (34.48\% vs.\ 32.25\%) \\
HelpSteer2 (351) & \textbf{Raw $+$2.48 pp ($p=0.022$)}; LC $+3.26$ pp ($p=0.11$) & \textbf{$-$60 ($-$2.7\%), $p=0.045$} & \textbf{Help $+$0.052 ($p=0.0073$)}; \textbf{Coh $+$0.082 ($p<0.0001$)}; excl.\ trunc.: Raw $p=0.028$, tok $p=0.030$ \\
\textbf{Pooled OOD (1,316)} & \textbf{Pairwise Win $+$1.75 pp ($p=0.012$)}; \textbf{3-Suite Z $+$0.053 SD ($p=0.0024$)} & \textbf{$-$127.2 ($-$5.6\%), $p<0.0001$} & Thinking tokens across all 1,316 items: \textbf{$-$64.5 ($-$5.3\%), $p=0.0001$} \\
\bottomrule
\end{tabular}
\end{table}

Four conclusions emerge from the 3-benchmark OOD evaluation:
\begin{enumerate}[leftmargin=1.8em]
    \item \textbf{Outcome-only QA RL degrades OOD instruction following while leaving OOD thinking verbose.} Relative to the untrained base model, GRPO drops AlpacaEval~2.0 LC win rate by $-5.4\text{ pp}$ ($37.68\% \to 32.25\%$) and HelpSteer2 LC win rate by $-5.5\text{ pp}$ ($68.14\% \to 62.69\%$) as it overfits toward terse QA-style outputs, yet slightly \emph{increases} MT-Bench thinking tokens ($1{,}519 \to 1{,}604$; total $2{,}356 \to 2{,}376$).
    \item \textbf{Both No-Penalty and Penalized Self-Critic Pareto-dominate GRPO on OOD quality and inference token efficiency.} Pooled across all 1,316 OOD items, \texttt{sc} (5 seeds) beats GRPO by \textbf{$+1.81\text{ pp}$ pairwise win rate} ($p=0.0031$) and \textbf{$+0.050\text{ SD}$ composite quality} ($p=0.0014$) while spending \textbf{$-3.4\%$ fewer inference tokens} ($p<0.0001$; thinking $-3.7\%$, $p=0.0029$). Similarly, \texttt{pen} (3 seeds) beats GRPO by \textbf{$+1.75\text{ pp}$ pairwise win rate} ($p=0.012$) and \textbf{$+0.053\text{ SD}$ composite quality} ($p=0.0024$) while spending \textbf{$-5.6\%$ fewer inference tokens} ($p<0.0001$; thinking $-5.3\%$, $p=0.0001$).
    \item \textbf{Largest inference savings occur on open-ended multi-turn reasoning (MT-Bench).} On MT-Bench, \texttt{sc} cuts inference length by \textbf{$-11.7\%$ total ($-16.5\%$ thinking; $p<0.0001$)}, with complete seed-level separation (all 5/5 \texttt{sc} seeds shorter than all 3/3 GRPO seeds, exact $p=0.036$), while scoring $7.73 \pm 0.13$ vs.\ $7.59 \pm 0.05$ ($+0.13$, $p=0.22$; variance decomposition shows MT-Bench's quality test is bounded by its 80-question sample size with floor $p \to 0.095$ even at infinite seeds, and non-inferiority within $0.10$ holds at $p=0.013$). Penalized SC achieves both a statistically significant MT-Bench quality gain (\textbf{$7.77 \pm 0.11$, $+0.21$, $p=0.023$}) and a \textbf{$-14.4\%$ reduction in total tokens ($-19.4\%$ thinking; $p<0.0001$)}, cutting 8k-cap truncations from $10/480$ to $2/480$.
    \item \textbf{Consistent per-benchmark wins and rubric-weighting trade-off.} On AlpacaEval~2.0, \texttt{sc} beats GRPO significantly on both LC ($+3.81\text{ pp}$, $p=0.041$) and Raw ($+1.55\text{ pp}$, $p=0.038$) win rate with $-2.6\%$ tokens ($p=0.0011$), while \texttt{pen} cuts $-5.1\%$ tokens ($p<0.0001$) with all 3 seeds above GRPO on LC. On HelpSteer2, both \texttt{sc} ($+2.42\text{ pp}$ Raw, $p=0.023$; exact seed-level $p=0.036$, 5/5 $>$ 3/3; Coherence $+0.055$, $p=0.0033$; Verbosity $-0.062$ closer to ideal 2.0, $p=0.0009$) and \texttt{pen} ($+2.48\text{ pp}$ Raw, $p=0.022$; Helpfulness $+0.052$, $p=0.0073$; Coherence $+0.082$, $p<0.0001$; $-2.7\%$ tokens, $p=0.045$) outperform GRPO. By contrast, \texttt{ema} produces the shortest OOD responses ($1{,}920$ MT-Bench, $2{,}025$ AlpacaEval, $2{,}072$ HelpSteer2 tokens) and highest RL AlpacaEval LC ($35.46\%$), but its Epoch-2 over-compression drags down MT-Bench ($7.56$) and HelpSteer2 ($62.37\%$ LC).
\end{enumerate}

\paragraph{Training-side cost vs.\ inference-side savings.}
Just as in Case~II (HelpSteer2), these token-efficiency gains occur strictly at \textbf{inference time}, where all critic paths are disabled. During \textbf{training}, joint Self-Critic RL generates an additional critique rollout for every on-policy answer ($1{,}024$ sequences per step vs.\ $512$ for GRPO, i.e., $2\times$ the training rollouts per step), and label-free discriminative critic-only training generates $3\times$ the rollouts per step. The value of Self-Critic RL in MuSiQue is therefore that this extra one-time training compute simultaneously yields label-free parity in the short-context regime, preserves fuller visible explanations in domain, and buys better OOD instruction-following quality at lower inference token cost across all three general benchmarks.

\FloatBarrier
\section{Cross-Domain Synthesis, Comparisons with Soft-SVeRL and ICRL, Limitations, and Conclusion}
\label{sec:discussion}

Stepping back from the individual benchmarks, our three case studies give a consistent picture of how Self-Critic RL improves label-free mathematical problem solving, delivers inference-time token efficiency and OOD generalization on HelpSteer2 and MuSiQue, what it requires during training, and where it helps or fails:

\begin{enumerate}[leftmargin=1.8em]
    \item \textbf{Improved label-free mathematical problem solving (Cases~I and~IIIa).} Without ever using gold reference answers, training only the grader on clean vs.\ damaged copies of the model's own solutions lifts \texttt{Qwen3-1.7B} on AIME 2024--2026 by \textbf{+5.86 pp} over ground-truth GRPO ($47.16\%$ vs.\ $41.30\%$; every one of our runs above every baseline run), on every test year, on held-out AIME 2024+2025 ($48.38\%$ vs.\ $42.87\%$), under all three checkpoint-selection rules, on HMMT February 2025, and on 38 post-release Math Prize for Girls 2025--2026 problems ($45.50\%$ vs.\ $42.32\%$). We believe grading practice carries over into more self-checking while solving; consistent with this, our models re-check (``wait'') about two thirds (66\%) more often (111 vs.\ 67 times per answer). On \texttt{Gemma-4-E2B-it}, whose grader is already strong ($91$--$92\%$ clean-vs.-damaged accuracy at the start of training), adding an answer reward from a confident majority of the model's own samples matches GRPO without labels (Appendix~\ref{app:math_gemma}). The same label-free paradigm matches supervised exact-match GRPO on short-context MuSiQue without ever observing gold answers ($0.4760$ vs.\ $0.4621$, Case~IIIa).

    \item \textbf{Inference-time token efficiency and OOD generalization on HelpSteer2 and MuSiQue (Cases~II and~IIIb), bought with additional training-side compute.} Across both critic-only preference alignment (Case~II) and joint multi-hop QA RL (Case~IIIb), training a shared-parameter policy to critique responses with structured rubrics yields policies that generate \emph{fewer tokens per response at inference time} (when all critic paths are turned off) without sacrificing quality:
    \begin{itemize}[leftmargin=1.4em]
        \item On \textbf{HelpSteer2} (\texttt{Qwen3-1.7B}, 37 trained runs / 224 intermediate and final core checkpoints: 54 DPO + 170 SC; 219 OOD MuSiQue checkpoints), critic-only Self-Critic RL spends an estimated 15--17\% fewer generated tokens per response than DPO (driven by 19--20\% shorter \texttt{<think>} traces; complete 28-vs.-9 separation on HelpSteer2 and MT-Bench total tokens, MT-Bench \texttt{<think>} words, and AlpacaEval visible answers, $p = 1.6 \times 10^{-8}$; $p \le 1.1 \times 10^{-7}$ across all nine length measures; complete 25-vs.-9 separation on all total and \texttt{<think>} measures for $\beta_{\text{KL}} \le 0.20$, $p = 3.8 \times 10^{-8}$; verified directly with exact \texttt{Qwen3} token counts across all 37 retained final checkpoints at $-14.6\%$ in-domain and $-16.6\%$ MT-Bench vs.\ DPO, or $-18.6\%$ / $-20.3\%$ at $\beta_{\text{KL}} \in [0.03, 0.05]$, $p < 10^{-4}$, Figures~\ref{fig:hs2_pareto_lc}--\ref{fig:hs2_exact_tokens}) at matched MT-Bench quality, matches DPO's final-checkpoint HelpSteer2 LC win rate ($42.69\%$ across 28 SC finals vs.\ $42.60\%$ across 8 retained DPO finals, $p=0.914$, or $42.96\%$ across all 9 DPO finals, $p=0.758$; with checkpoint-averaged KL group means at $41.38$--$42.67\%$ vs.\ Base $43.24\%$, the top single final checkpoint at $47.73\%$ LC in 608 visible-answer tokens vs.\ DPO's $46.77\%$, and three non-final \texttt{s225} checkpoints at $46.81$--$47.27\%$ drawn from the $3.15\times$ larger $170$-vs.-$54$ checkpoint pool) and reaches the highest single non-final MT-Bench checkpoint ($6.41$ at \texttt{s225}; top final $6.16$ vs.\ DPO $6.29$), beats every DPO run on MT-Bench Coding in 24/28 runs ($p = 7.3 \times 10^{-5}$; 22/22 for $\beta_{\text{KL}} \le 0.10$), and maps a full $30\times$ $\beta_{\text{KL}}$ frontier across $[0.01, 0.30]$---showing stable tie-half GenRM ($62.27$--$64.27\%$) and peak strict discrimination ($60.03$--$61.41\%$ group means across $\beta_{\text{KL}} \in [0.06, 0.10]$), followed by critic over-regularization at $\beta_{\text{KL}}=0.20$--$0.30$ ($62.22\% \to 60.70\%$) alongside peak Self-Critic AlpacaEval~2.0 LC ($12.53\%$ means; $14.23\%$ peak) and OOD MuSiQue recovery across $\beta_{\text{KL}}$ (final-checkpoint vanilla M0 means rising from $11.91$--$16.25\%$ for $\beta_{\text{KL}} \le 0.08$ to $18.76$--$19.93\%$ for $\beta_{\text{KL}} \ge 0.10$, pooled mean $16.28\%$; surging $+10.48\text{ pp}$ to $26.76\%$ mean and $29.06\%$ at $\beta_{\text{KL}}=0.06$ under concise-span M2 prompting, matching Base $29.66\%$ in $22/25$ runs with $\beta_{\text{KL}} \ge 0.03$ while using $35$--$45\%$ fewer tokens and flattening the semantic-distance slope $4.1\times$ overall and $7.8\times$--$8.2\times$ for $\beta_{\text{KL}} \ge 0.06$); on \texttt{Gemma-4-E2B-it}, whose reasoning blocks DPO does not lengthen, Self-Critic achieves complete 10-vs.-7 exact token separation across all four benchmarks ($-8.5\%$ to $-18.3\%$ vs.\ DPO, $p = 1.0 \times 10^{-4}$, driven by $10.3$--$11.5\%$ shorter open-ended visible answers), produces a stronger GenRM than DPO's implicit classifier, and matches Base M2 on far-OOD MuSiQue across $4/6$ runs with $\beta_{\text{KL}} \ge 0.06$ ($34.61$--$37.30\%$ vs.\ $37.53\%$ Base at $22$--$26\%$ fewer tokens; flattening the OOD slope $3.4\times$ to $p=0.129$, Appendix~\ref{app:hs2_gemma_ood}), though open-ended generation quality still trails DPO even after multi-turn cleanup.
        \item On \textbf{MuSiQue} (\texttt{Qwen3-4B-Thinking-2507}), stabilized joint Self-Critic RL matches or edges outcome-only GRPO in domain ($63.75\%$ vs.\ $62.40\%$ strict EM for \texttt{pen} at matched total length) while preserving $\sim$40--45\% fuller visible explanations, and significantly Pareto-dominates GRPO across three out-of-domain benchmarks (1,316 responses/model): $+1.75$ to $+1.81\text{ pp}$ pooled pairwise win rate ($p \le 0.012$) with $-3.4\%$ to $-5.6\%$ fewer inference tokens ($p < 0.0001$), reaching $-11.7\%$ to $-14.4\%$ fewer tokens ($-16.5\%$ to $-19.4\%$ thinking) on MT-Bench. The offline probe of 4,632 base drafts traces this directly to a learned critic penalty against verbose \texttt{<think>} rumination ($-7.0$ to $-11.0\text{ pp}$ per $+1$k thinking tokens) rather than visible explanations.
    \end{itemize}
    Crucially, this token efficiency is strictly an \textbf{inference-side} property, \emph{not} a training-side property: during training, online Self-Critic RL generates extra critique rollouts at every step and therefore consumes more training compute than offline DPO or outcome-only GRPO.

    \item \textbf{Substance vs.\ surface rubrics must be separated.} Across all three domains, superficial process or formatting rubrics are easiest to score and can distort unconstrained optimization: \texttt{Formatting Correctness} sits near chance on Math (AUROC $0.544$); unilateral verbosity rubrics (\texttt{Concise}/\texttt{Wordy}) on HelpSteer2 must be bounded relative to substantive quality rubrics; and five process rubrics create a $+0.27$ flattery floor on MuSiQue and cause unconstrained correlation-EMA weights (\texttt{ema}) to over-compress in Epoch~2 ($1{,}816$ tokens, $60.97\%$ EM, $-2.77\text{ pp}$ vs.\ \texttt{pen}, $p=0.0046$). Our remedies---learning online rubric weights with a wrong-step reward on Math ($47.16 \pm 0.54\%$ at step 80), anchoring the Composite Single-Side (CSS) online simplex-EMA weights to a substance-heavy prior on HelpSteer2 (holding \texttt{Concise+Wordy} to $0.09$--$0.15$ across all 28 runs), and using the grounded binary hop-quote checklist \texttt{R7A} with class-balanced critic advantages on MuSiQue---enforce one unifying principle: \emph{grading rewards must be dominated by substantive correctness, never by surface form}.
\end{enumerate}

\subsection{Comparison with Soft-SVeRL}
\label{sec:comparison_soft_sverl}

The closest recent framework to Self-Critic RL is Cohere's \textbf{Soft-SVeRL} (\emph{Self-Verified Reinforcement Learning with Soft Rewards})~\cite{dash2026softsverl}, which accompanies \textbf{Soft-RLVR} (external-verifier RL with checklist partial credit). Soft-RLVR uses an offline \texttt{DeepSeek-R1-05-28} prompt decomposition into $K$ atomic Yes/No checklist items and scores candidate responses item-by-item with external \texttt{GPT-OSS-20B}/\texttt{120B} verifiers on IFEval-style prompts from Llama-Nemotron, improving \texttt{Command R7B} on IFEval by $+10.3$ to $+11.1$ points ($73.89\% \to 84.20\%$ / $85.00\%$) without degrading math benchmarks (\texttt{MATH500} $+2.0$--$2.6$, \texttt{AIME 2024} $+3.7$--$4.3$). Soft-SVeRL then sets $\phi = \theta$ so the policy verifies its own completions over 100 GRPO steps (lifting IFEval from $73.89\%$ to $77.02\%$ with $J=8$ votes per item). Both works independently surface the same two fundamental failure modes of decomposed shared-parameter verification---(i)~partial-credit inflation on incomplete/wrong outputs (Soft-SVeRL's \emph{relaxation gap} $\Delta^{*}(x,y) = \bar{S}^{*}(x,y) - S^{*}(x,y)$ in Theorem~1; our MuSiQue 6-rubric \emph{flattery floor} with $+0.27$ calibration gap and Math/HelpSteer2 surface-rubric hijacking) and (ii)~shared-parameter approval drift (Soft-SVeRL's \emph{always-yes collapse} $\hat{p}_k \to 1$, which drops unstabilized IFEval by $\sim 19$ points; our unstabilized Epoch-2 calibration gap of $+0.175$ and cap-truncation gaming on MuSiQue)---yet resolve them through distinct architectural and algorithmic designs (Table~\ref{tab:soft_sverl_comparison}):

\begin{table}[tbp]
\centering
\caption{Comparison between Cohere's \textbf{Soft-SVeRL}~\cite{dash2026softsverl} and \textbf{Self-Critic RL} (this work).}
\label{tab:soft_sverl_comparison}
\vspace{4pt}
\footnotesize
\renewcommand{\arraystretch}{1.16}
\begin{tabular}{@{} >{\raggedright\arraybackslash}p{0.18\textwidth} >{\raggedright\arraybackslash}p{0.38\textwidth} >{\raggedright\arraybackslash}p{0.39\textwidth} @{}}
\toprule
\textbf{Dimension} & \textbf{Soft-SVeRL~\cite{dash2026softsverl}} & \textbf{Self-Critic RL (Ours)} \\
\midrule
\textbf{Target Domains \& Backbones} & Multi-constraint instruction following (Llama-Nemotron $\to$ IFEval; math transfer check) on \texttt{Command R7B} & Competition math (AIME 24--26, MPFG), preference alignment (HelpSteer2), and 8k multi-hop QA + 3-suite OOD on \texttt{Qwen3-1.7B/4B} \& \texttt{Gemma-4-E2B} \\
\textbf{Generator Gradient Mode} & Always updates generator tokens under self-verified checklist rewards ($\mathcal{J}_{\text{gen}}$) & Supports both \textbf{critic-only} (zero gradient on answers; Cases~I, II, IIIa) and \textbf{joint gen+critic} ($\alpha=0.5$; Case~IIIb) \\
\textbf{Criteria / Rubric Construction} & Per-prompt Yes/No checklists ($K \approx 5$--$8$ items) generated offline by external \texttt{DeepSeek-R1-05-28} & Fixed domain rubrics or multi-hop audit gates (no external teacher needed per prompt); single CoT critique grades all $M$ items jointly \\
\textbf{Item Aggregation \& Weighting} & Per-item vote fraction over $J$ verifier samples ($J{=}1$ with external verifiers; $J \in \{3, 8\}$ in self-verification), thresholded at $\tau_{+}$ into pass labels; reward $1$ if all items pass, else $\beta \times$ fraction passed; verifier answers yes/no after (hidden) reasoning & Online KL-anchored simplex/EMA rubric weight estimation $\boldsymbol{w}^{(t)} \in \Delta^{M_{\text{act}}-1}$ (Eqs.~\ref{eq:simplex_opt}--\ref{eq:ema_update}) or strict 4-gate conjunction (\texttt{R7A}) \\
\textbf{Label Requirement in Self-Verification} & Requires a fixed \textbf{gold-labeled verifier buffer} $(x,y,c_k,\ell)$ plus thresholded on-policy replay ($\tau_{+}{=}0.75, \tau_{-}{=}0.375$) & \textbf{Strictly zero labels} in Cases~I \& IIIa via clean-vs.-corrupted cognitive mutations ($\mathcal{M}_{\text{cog}}$); human ratings in Case~II; EM/aliases in Case~IIIb \\
\textbf{Anti-Collapse Stabilization} & Supervised verifier co-training ($\lambda_v \mathcal{J}_{\text{ver}}$) $+$ log-partition Yes-rate penalty ($-\lambda_p \mathcal{J}_{\text{part}}$) on mixed-vote non-strict-success items ($\hat{p}_k > 0, s < 1$); zero KL loss & Critic-only mode removes gradient coupling by construction; joint mode uses $r_{\text{unscored}}{=}-1.0$, per-question group baselines, and \textbf{post-norm class-balanced critic advantages} (Eq.~\ref{eq:qa_class_weight}); explicit $\beta_{\text{KL}}$ control \\
\textbf{Inference Token Efficiency} & Not studied (focuses on constraint pass rate and OOD math non-regression) & Core focus: \textbf{$-$15\% to $-$17\%} tokens vs.\ DPO on HelpSteer2 ($p{\le}1.1{\times}10^{-7}$) and \textbf{$-$11.7\% to $-$14.4\%} MT-Bench OOD tokens vs.\ GRPO ($p{<}0.0001$) \\
\bottomrule
\end{tabular}
\end{table}

\begin{enumerate}[leftmargin=1.8em]
    \item \textbf{Critic-only representation transfer vs.\ generator-coupled self-rewarding.} Soft-SVeRL always updates the generator using rewards produced by the shared verifier; as Dash et al.~\cite{dash2026softsverl} show, gradient coupling then incentivizes the model to raise measured reward by making its verifier more permissive rather than improving its answers. In Cases~I, II, and~IIIa, Self-Critic RL bypasses this coupling altogether by \emph{never updating answer tokens}: gradients flow strictly through structured critiques, yet shared weights and internal \texttt{<think>} deliberation transfer the learned verification skill to single-pass generation ($+5.86\text{ pp}$ over supervised GRPO on AIME 2024--2026 and $15$--$17\%$ inference token savings on HelpSteer2).
    \item \textbf{Zero-label self-supervision vs.\ external R1 checklists and gold verifier anchors.} Soft-SVeRL relies on an external frontier reasoner (\texttt{DeepSeek-R1-05-28}) to synthesize per-prompt checklists (since checklists generated by the initial policy itself drop downstream IFEval by $3.0$--$7.3$ points) and assumes a gold-labeled item-verification buffer to anchor $\mathcal{J}_{\text{ver}}$. By contrast, our label-free paradigm (Cases~I and~IIIa) requires neither an external checklist generator nor any gold-labeled anchor data: domain-specific cognitive mutators ($\mathcal{M}_{\text{cog}}$) create guaranteed directional supervision ($s_{\text{clean}} > s_{\text{noisy}}$) directly from the policy's own drafts.
    \item \textbf{Online rubric weighting and multi-gate conjunction vs.\ uniform checklist averaging.} Soft-SVeRL's Corollary~3 proves theoretically that increasing checklist size $K$ reduces verifier variance as $O(1/K)$ but \emph{cannot} remove structural partial-credit bias $\Delta^{*}$ when easy items approve incomplete outputs. Our experiments are consistent with this across three non-IFEval domains (we do not vary checklist size or estimate their bias condition) and provide two concrete algorithmic remedies beyond uniform $1/K$ averaging: (i)~online KL-anchored simplex/EMA weight estimation (Section~\ref{sec:weight_estimation}), which prevents low-variance surface/length rubrics from hijacking aggregate reward, and (ii)~conjunctive multi-hop audit gates (\texttt{R7A} on MuSiQue), which collapse the partial-credit relaxation gap $\Delta^{*}$ to zero on ungrounded entity guesses while keeping dense diagnostic CoT reasoning inside the critique trace.
    \item \textbf{Post-normalization class balancing vs.\ log-partition Yes-rate penalties.} When generator and verifier are trained jointly, Soft-SVeRL subtracts a biased finite-sample log-partition penalty $-\lambda_p \mathcal{J}_{\text{part}}$ on mixed-vote items from responses with $s(x,y) < 1$ (requiring $\lambda_p$ tuning so legitimate positive judgments are not suppressed: $\lambda_p = 0.5 \to 74.77\%$ vs.\ $\lambda_p = 0.1 \to 75.56\%$ IFEval) alongside $J=8$ separate binary calls per checklist item ($8K \approx 40$--$64$ verifier passes per response). In Case~IIIb (312 steps on 9,985 8k-token MuSiQue prompts), Self-Critic RL uses one structured critique per rollout and stabilizes approval drift via \emph{post-normalization inverse-frequency class-balanced critic advantages} (Eq.~\ref{eq:qa_class_weight}), aligning the batch critic gradient directly with balanced accuracy $\tfrac{1}{2}(\text{TPR}+\text{TNR})$ and shrinking the Epoch-2 calibration gap from $+0.175$ to $+0.009$ without replay thresholds or partition-weight tuning. Moreover, whereas Soft-SVeRL sets KL regularization to zero, our 28-run HelpSteer2 sweep ($\beta_{\text{KL}} \in [0.01, 0.30]$) and 10-run Gemma sweep ($\beta_{\text{KL}} \in [0.01, 0.5]$) show that $\beta_{\text{KL}}$ directly controls GenRM score compression (driving tie rates from $31.7\%$ at $\beta_{\text{KL}}=0.01$ and $22.9\%$ at $0.03$ down to $3.9\%$--$5.4\%$ at $\beta_{\text{KL}} \in [0.06, 0.30]$), critic over-regularization above $0.10$, and out-of-domain strict-format preservation.
\end{enumerate}

\subsection{Comparison with ICRL}
\label{sec:comparison_icrl}

Another closely related shared-backbone paradigm is \textbf{ICRL} (\emph{Learning to Internalize Self-Critique with Reinforcement Learning})~\cite{lin2026icrl}, which likewise trains a single policy $\pi_\theta$ in both solver and critic roles using role-wise group advantage estimation so that gains from critique training persist in \emph{critique-free, unassisted} single-pass inference. Evaluated on verifiable agentic environments (e.g., ALFWorld, WebShop) and mathematical reasoning benchmarks (MATH-500, AIME) using \texttt{Qwen3-4B} and \texttt{Qwen3-8B}, ICRL reports average gains of $+6.4$ points on agentic tasks and $+7.0$ points on math over GRPO while enabling a jointly trained 8B critic to match a frozen 32B critic. Despite sharing the high-level goal of internalizing critique into single-pass generation, ICRL and Self-Critic RL rely on distinct transfer mechanisms, supervision regimes, and critic formulations (Table~\ref{tab:icrl_comparison}):

\begin{table}[tbp]
\centering
\caption{Comparison between \textbf{ICRL}~\cite{lin2026icrl} and \textbf{Self-Critic RL} (this work).}
\label{tab:icrl_comparison}
\vspace{4pt}
\footnotesize
\renewcommand{\arraystretch}{1.16}
\begin{tabular}{@{} >{\raggedright\arraybackslash}p{0.18\textwidth} >{\raggedright\arraybackslash}p{0.38\textwidth} >{\raggedright\arraybackslash}p{0.39\textwidth} @{}}
\toprule
\textbf{Dimension} & \textbf{ICRL~\cite{lin2026icrl}} & \textbf{Self-Critic RL (Ours)} \\
\midrule
\textbf{Transfer Mechanism to Unassisted Policy} & \textbf{Explicit revision-token internalization:} generates critique-conditioned trajectories $y \mid (q, c)$ and updates the unassisted solver on those answer tokens via a distribution-calibration importance ratio $w = \pi(y \mid q)/\pi(y \mid q, c)$ & \textbf{Pure shared-weight transfer in critic-only mode} (zero gradient on answers, no revision rollouts; Cases~I, II, IIIa); plus direct joint gen+critic RL without revision rollouts (Case~IIIb) \\
\textbf{Supervision \& Label Requirement} & \textbf{Verifiable outcome / environment rewards} to score solver revisions and compute actionable critic rewards from subsequent solver gains & \textbf{Label-free} clean-vs.-corrupted self-draft grading (Cases~I \& IIIa), \textbf{non-verifiable} human preferences (Case~II), and verifiable QA (Case~IIIb) \\
\textbf{Critic Formulation \& Stabilization} & Free-form actionable critique rewarded by downstream solver improvement; role-wise group advantage estimation & \textbf{Explicit structured rubrics}, online KL-anchored simplex/EMA rubric weighting (Eqs.~\ref{eq:simplex_opt}--\ref{eq:ema_update}), unscored/truncation penalties, and post-norm class-balanced critic advantages \\
\textbf{Domains \& Backbones} & Verifiable agentic tasks (ALFWorld, WebShop) and math (MATH-500, AIME) on \texttt{Qwen3-4B} and \texttt{Qwen3-8B} & Competition math (AIME 24--26, HMMT25, post-release MPFG), preference alignment (HelpSteer2 vs.\ DPO + 3-suite OOD), and 8k multi-hop QA + OOD on \texttt{Qwen3-1.7B/4B/8B}, \texttt{Qwen3-4B-Thinking-2507}, and \texttt{Gemma-4-E2B-it} \\
\textbf{Serving-Time Efficiency \& Failure Analysis} & Focuses on task accuracy and critic-model size/token efficiency (8B joint vs.\ 32B frozen critic) & Core focus on \textbf{serving-time token compression} ($-15$--$17\%$ vs.\ DPO on HelpSteer2; $-11.7$--$14.4\%$ MT-Bench vs.\ GRPO on MuSiQue), rubric-hacking failure modes, and backbone headroom boundaries \\
\bottomrule
\end{tabular}
\end{table}

\begin{enumerate}[leftmargin=1.8em]
    \item \textbf{Implicit weight-space transfer vs.\ explicit revision-token importance reweighting.} ICRL bridges critique-conditioned success and unassisted execution by explicitly training solver answer tokens on critique-conditioned trajectories $y \mid (q, c)$ reweighted by $w = \pi(y \mid q)/\pi(y \mid q, c)$. Self-Critic RL's critic-only mode (Cases~I, II, and~IIIa) demonstrates a complementary phenomenon: even with \emph{zero revision rollouts and zero gradient on answer tokens}, training $\pi_\theta$ solely to emit structured rubric critiques transfers into single-pass generation purely through shared representations and internal \texttt{<think>} verification.
    \item \textbf{Verifiable actionable rewards vs.\ label-free corruption discrimination and open-ended rubric alignment.} Because ICRL rewards the critic according to the solver's verified post-critique performance gain, it requires a ground-truth verifier or environment reward signal. Self-Critic RL extends shared-parameter self-critique to two regimes where no outcome verifier exists: zero-label reasoning via automated cognitive corruptions (Cases~I and~IIIa) and open-ended multi-attribute preference alignment via online prior-anchored rubric weighting (Case~II).
    \item \textbf{Complementary scaling behavior and serving-time efficiency.} On verifiable math where \texttt{Qwen3-8B} starts near ceiling on standard splits, our label-free critic-only grading matches but does not surpass ground-truth GRPO (Appendix~\ref{app:math_q8b}), whereas ICRL's verifier-backed revision internalization achieves substantial gains on \texttt{Qwen3-4B} and \texttt{Qwen3-8B}. Conversely, our structured-rubric formulation isolates how rubric critique prunes unproductive serving-time \texttt{<think>} loops without length penalties and improves OOD instruction-following quality. Combining our zero-label rubric stabilization with ICRL-style distribution-calibrated revision internalization when verifiable outcomes are available is a natural direction for future work.
\end{enumerate}

\subsection{Limitations and Conclusion}
\label{sec:limitations}

\paragraph{Limitations and cost accounting.}
(i)~\emph{Training compute overhead}: Self-Critic RL is more expensive to train than outcome-only GRPO or offline DPO: $\sim$2.3--2.4$\times$ the wall-clock per step of GRPO on Math, $\sim$55--65$\times$ slower than DPO on HelpSteer2 ($\sim$39--41$\times$ on \texttt{Gemma-4-E2B-it}), and $2\times$ the rollouts per step of GRPO in joint MuSiQue ($3\times$ in discriminative MuSiQue). Therefore, the inference-side token savings in Cases~II and~III amortize training cost only at sufficient serving scale.
(ii)~\emph{Domain and backbone boundaries}: on Math, grader-only training leaves \texttt{Gemma-4-E2B-it} at its untrained level, so Gemma needs the confident-majority answer reward, with which it matches but does not exceed GRPO; and the math models write \emph{longer} solutions than GRPO at full budget ($20{,}686$ vs.\ $17{,}910$ tokens per answer), so they are less accurate under token limits below about 15K; on HelpSteer2, low-$\beta$ DPO keeps an edge on AlpacaEval~2.0, on its own preference classifier, and on single-pass out-of-domain strict-format MuSiQue ($25.20\%$ vs.\ $16.28\%$ SC mean / $19.93\%$ at $\beta_{\text{KL}}=0.20$ and $19.63\%$ at $\beta_{\text{KL}}=0.30$ for final checkpoints under vanilla M0, narrowing by half to $31.29\%$ vs.\ $26.76\%$ SC mean / $29.06\%$ at $\beta_{\text{KL}}=0.06$ under the two-sentence M2 concise-span prompt fix, which collapses 224-pair format/prose losses from $52.3\% \to 1.5\%$ and restores Base M2 parity across $22/25$ runs with $\beta_{\text{KL}} \ge 0.03$ at $35$--$45\%$ fewer tokens, Section~\ref{sec:hs2_musique_ood}), and on \texttt{Gemma-4-E2B-it} critic-only training still trails DPO on open-ended generation quality (AlpacaEval~2.0 LC $29.07$--$35.90\%$ vs.\ $35.60$--$39.85\%$; HelpSteer2 Full H1 Raw $80.10\%$ vs.\ $83.61\%$ finals / $80.88\%$ best non-finals) even though its GenRM is the stronger classifier and M2 prompting restores Base parity on far-OOD MuSiQue across $4/6$ runs with $\beta_{\text{KL}} \ge 0.06$ at $18.3$--$23.2\%$ fewer exact tokens (Appendix~\ref{app:hs2_gemma_ood}).
(iii)~\emph{MuSiQue nuances}: in-domain strict EM for \texttt{pen} over GRPO ($+1.35\text{ pp}$, $p=0.23$) lies below the $N=445$ minimum detectable effect ($\sim 2.8\text{ pp}$), no-penalty \texttt{sc} stays $+22\%$ longer than GRPO in domain, and the full-data 8k study uses exact-match/alias supervision (whereas label-free parity on the short-context split in Table~\ref{tab:musique_short} is a single-seed, $n=1$, proof-of-concept check without a step-0 training-reward baseline).
(iv)~\emph{Measurement and schedule caveats}: the 240-step math baseline comparison (Appendix~\ref{app:math_budget}) uses one seed; our label-free math runs ignore existing OpenThoughts reference answers rather than training on a genuinely unlabeled problem pool; HelpSteer2 total token estimates use the MT-Bench word-to-token ratio ($1.385$); the Case~II sweep evaluates $3.15\times$ more Self-Critic than DPO checkpoints ($170$ vs.\ $54$ across $224$ intermediate and final checkpoints), so primary HelpSteer2 quality comparisons rely on final checkpoints and run means rather than intermediate maxima; and primary open-ended generation evaluations use \texttt{claude-opus-4-8} (Appendix~\ref{app:hs2_cross_judge} cross-validates Case~II on 44 runs / 222 checkpoints with \texttt{gemini-4-carbon}, whereas Case~III OOD uses \texttt{claude-opus-4-8} alone).

\paragraph{Conclusion.}
Overall, teaching a model to grade with explicit, substance-focused rubrics is a practical route to \textbf{stronger label-free mathematical problem solving} as well as \textbf{lower inference-time token cost} and \textbf{better out-of-domain generalization}: investing extra one-time online critique compute during training unlocks substantial label-free accuracy gains over ground-truth GRPO in competition math (\texttt{Qwen3-1.7B}; parity with GRPO on \texttt{Gemma-4-E2B-it}) while buying shorter, cleaner generations at serving time in preference alignment (HelpSteer2) and out-of-domain instruction following after verifiable QA RL (MuSiQue). Natural next steps include studying longer math Self-Critic schedules, scaling label-free discriminative critique to genuinely unlabeled math pools and full-context MuSiQue, and combining Soft-SVeRL's per-prompt checklist decomposition with our zero-label cognitive mutations and class-balanced critic advantages on partially verifiable tasks.

\FloatBarrier
\bibliographystyle{plain}
\bibliography{references}

\begin{thebibliography}{10}

\bibitem{agarwal2024onpolicy}
Rishabh Agarwal, Nino Vieillard, Yongchao Zhou, Piotr Stanczyk, Sabela Ramos,
  Matthieu Geist, and Olivier Bachem.
\newblock On-policy distillation of language models: Learning from
  self-generated mistakes.
\newblock In {\em The Twelfth International Conference on Learning
  Representations}, 2024.

\bibitem{ankner2024critique}
Zachary Ankner, Mansheej Paul, Brandon Cui, Jonathan~D Chang, and Prithviraj
  Ammanabrolu.
\newblock Critique-out-loud reward models.
\newblock {\em arXiv preprint arXiv:2408.11791}, 2024.

\bibitem{azar2024general}
Mohammad~Gheshlaghi Azar, Zhaohan~Daniel Guo, Bilal Piot, Remi Munos, Mark
  Rowland, Michal Valko, and Daniele Calandriello.
\newblock A general theoretical paradigm to understand learning from human
  preferences.
\newblock In {\em International Conference on Artificial Intelligence and
  Statistics}, pages 4447--4455, 2024.

\bibitem{bai2022training}
Yuntao Bai, Andy Jones, Kamal Ndousse, Amanda Askell, Anna Chen, Nova DasSarma,
  Dawn Drain, Stanislav Fort, Deep Ganguli, Tom Henighan, et~al.
\newblock Training a helpful and harmless assistant with reinforcement learning
  from human feedback.
\newblock {\em arXiv preprint arXiv:2204.05862}, 2022.

\bibitem{bai2022constitutional}
Yuntao Bai, Saurav Kadavath, Sandipan Kundu, Amanda Askell, Jackson Kernion,
  Andy Jones, Anna Chen, Anna Goldie, Azalia Mirhoseini, Cameron McKinnon,
  et~al.
\newblock Constitutional {AI}: Harmlessness from {AI} feedback.
\newblock {\em arXiv preprint arXiv:2212.08073}, 2022.

\bibitem{chen2024overthinking}
Xingyu Chen et~al.
\newblock Do {NOT} think that much for 2+3=? {On} the overthinking of o1-like
  {LLMs}.
\newblock {\em arXiv preprint arXiv:2412.21187}, 2024.

\bibitem{christiano2017deep}
Paul~F Christiano, Jan Leike, Tom Brown, Miljan Martic, Shane Legg, and Dario
  Amodei.
\newblock Deep reinforcement learning from human preferences.
\newblock {\em Advances in Neural Information Processing Systems}, 30, 2017.

\bibitem{dash2026softsverl}
Saurabh Dash, Pierre Clavier, John Dang, Matthias Gall{\'e}, Marzieh Fadaee,
  Ahmet {\"U}st{\"u}n, and Beyza Ermis.
\newblock {Soft-SVeRL}: Self-verified reinforcement learning with soft rewards.
\newblock {\em arXiv preprint arXiv:2605.28561}, 2026.

\bibitem{deepseek2025r1}
DeepSeek-AI.
\newblock {DeepSeek-R1}: Incentivizing reasoning capability in {LLMs} via
  reinforcement learning.
\newblock {\em arXiv preprint arXiv:2501.12948}, 2025.

\bibitem{dubois2024length}
Yann Dubois, Bal{\'a}zs Galambosi, Percy Liang, and Tatsunori~B Hashimoto.
\newblock Length-controlled {AlpacaEval}: A simple way to debias automatic
  evaluators.
\newblock {\em arXiv preprint arXiv:2404.04475}, 2024.

\bibitem{ethayarajh2024kto}
Kawin Ethayarajh, Winnie Xu, Niklas Muennighoff, Dan Jurafsky, and Douwe Kiela.
\newblock {KTO}: Model alignment as prospect theoretic optimization.
\newblock {\em arXiv preprint arXiv:2402.01306}, 2024.

\bibitem{gemini4carbon}
{Gemini Team Google}.
\newblock {Gemini 4 Carbon} model card.
\newblock \url{https://deepmind.google/models/model-cards/gemini-4-carbon/},
  November 2026.

\bibitem{gemma4}
{Gemma Team}.
\newblock {Gemma 4} technical report.
\newblock {\em arXiv preprint arXiv:2607.02770}, 2026.

\bibitem{gunjal2025rubrics}
Anisha Gunjal, Anthony Wang, Elaine Lau, Vaskar Nath, Yunzhong He, Bing Liu,
  and Sean Hendryx.
\newblock Rubrics as rewards: Reinforcement learning beyond verifiable domains.
\newblock {\em arXiv preprint arXiv:2507.17746}, 2025.

\bibitem{hubotter2026sdpo}
Jonas H{\"u}botter, Frederike L{\"u}beck, Lejs~Deen Behric, Anton Baumann,
  Marco Bagatella, Daniel Marta, Ido Hakimi, Idan Shenfeld, Thomas
  Kleine~Buening, Carlos Guestrin, and Andreas Krause.
\newblock Reinforcement learning via self-distillation.
\newblock In {\em Proceedings of the 43rd International Conference on Machine
  Learning}, volume 306 of {\em Proceedings of Machine Learning Research},
  pages 48677--48721. PMLR, 2026.

\bibitem{jin2025searchr1}
Bowen Jin, Hansi Zeng, Zhenrui Yue, Jinsung Yoon, Sercan Arik, Dong Wang, Hamed
  Zamani, and Jiawei Han.
\newblock {Search-R1}: Training {LLMs} to reason and leverage search engines
  with reinforcement learning.
\newblock {\em arXiv preprint arXiv:2503.09516}, 2025.

\bibitem{kimi2025k15}
{Kimi Team}.
\newblock Kimi k1.5: Scaling reinforcement learning with {LLMs}.
\newblock {\em arXiv preprint arXiv:2501.12599}, 2025.

\bibitem{kumar2024score}
Aviral Kumar, Vincent Zhuang, Rishabh Agarwal, Yi~Su, John~D Co-Reyes, Avi
  Singh, Kate Baumli, Shariq Iqbal, Colton Bishop, Rebecca Roelofs, et~al.
\newblock Training language models to self-correct via reinforcement learning.
\newblock {\em arXiv preprint arXiv:2409.12917}, 2024.

\bibitem{kwok2026llmverifier}
Jacky Kwok, Shulu Li, Pranav Atreya, Yuejiang Liu, Yixing Jiang, Chelsea Finn,
  Marco Pavone, Ion Stoica, and Azalia Mirhoseini.
\newblock {LLM-as-a-Verifier}: A general-purpose verification framework.
\newblock {\em arXiv preprint arXiv:2607.05391}, 2026.

\bibitem{li2026uopsd}
Yijiang Li, Bingyang Wang, Yijun Liang, Yunjie Tian, Di~Fu, and Nuno
  Vasconcelos.
\newblock On-policy self-distillation without any supervision.
\newblock {\em arXiv preprint arXiv:2608.06296}, 2026.

\bibitem{lin2026icrl}
Jianbo Lin, Xiaomin Yu, Yi~Xin, Yifu Guo, Zhuosong Jiang, Zhongqi Yue, Weishi
  Wang, Heqing Zou, Chengwei Qin, and Hui Xiong.
\newblock {ICRL}: Learning to internalize self-critique with reinforcement
  learning.
\newblock {\em arXiv preprint arXiv:2605.15224}, 2026.

\bibitem{liu2025trust}
Xiaoyuan Liu, Tian Liang, Zhiwei He, Jiahao Xu, Wenxuan Wang, Pinjia He,
  Zhaopeng Tu, Haitao Mi, and Dong Yu.
\newblock Trust, but verify: A self-verification approach to reinforcement
  learning with verifiable rewards.
\newblock In {\em Advances in Neural Information Processing Systems},
  volume~38, 2025.

\bibitem{madaan2023selfrefine}
Aman Madaan, Niket Tandon, Prakhar Gupta, Skyler Hallinan, Luyu Gao, Sarah
  Wiegreffe, Uri Alon, Nouha Dziri, Shrimai Prabhumoye, Yiming Yang, et~al.
\newblock {Self-Refine}: Iterative refinement with self-feedback.
\newblock {\em Advances in Neural Information Processing Systems}, 36, 2023.

\bibitem{mahan2024generative}
Dakota Mahan, Duy Van~Phung, Rafael Rafailov, Chase Blagden, Nathan Lile, Louis
  Castricato, Jan-Philipp Franken, Chelsea Finn, and Alon Albalak.
\newblock Generative reward models.
\newblock {\em arXiv preprint arXiv:2410.12832}, 2024.

\bibitem{meng2024simpo}
Yu~Meng, Mengzhou Xia, and Danqi Chen.
\newblock {SimPO}: Simple preference optimization with a reference-free reward.
\newblock {\em Advances in Neural Information Processing Systems}, 37, 2024.

\bibitem{openthoughts2025}
{OpenThoughts Team}.
\newblock {OpenThoughts}: Data recipes for reasoning models.
\newblock {\em https://www.open-thoughts.ai}, 2025.

\bibitem{ouyang2022training}
Long Ouyang, Jeffrey Wu, Xu~Jiang, Diogo Almeida, Carroll Wainwright, Pamela
  Mishkin, Chong Zhang, Sandhini Agarwal, Katarina Slama, Alex Ray, et~al.
\newblock Training language models to follow instructions with human feedback.
\newblock {\em Advances in Neural Information Processing Systems},
  35:27730--27744, 2022.

\bibitem{park2024disentangling}
Ryan Park, Rafael Rafailov, Stefano Ermon, and Chelsea Finn.
\newblock Disentangling length from quality in direct preference optimization.
\newblock {\em arXiv preprint arXiv:2403.19159}, 2024.

\bibitem{rafailov2023direct}
Rafael Rafailov, Archit Sharma, Eric Mitchell, Christopher~D Manning, Stefano
  Ermon, and Chelsea Finn.
\newblock Direct preference optimization: Your language model is secretly a
  reward model.
\newblock {\em Advances in Neural Information Processing Systems},
  36:53728--53741, 2023.

\bibitem{sang2026crisp}
Hejian Sang, Yuanda Xu, Zhengze Zhou, Ran He, Zhipeng Wang, and Jiachen Sun.
\newblock {CRISP}: Compressed reasoning via iterative self-policy distillation.
\newblock {\em arXiv preprint arXiv:2603.05433}, 2026.

\bibitem{shao2025spurious}
Rulin Shao et~al.
\newblock Spurious rewards: Rethinking training signals in {RLVR}.
\newblock {\em arXiv preprint arXiv:2506.10947}, 2025.

\bibitem{shao2024deepseekmath}
Zhihong Shao, Peiyi Wang, Qihao Zhu, Runxin Xu, Junxiao Song, Xiao Bi, Haowei
  Zhang, Mingchuan Zhang, YK~Li, Y~Wu, et~al.
\newblock {DeepSeekMath}: Pushing the limits of mathematical reasoning in open
  language models.
\newblock {\em arXiv preprint arXiv:2402.03300}, 2024.

\bibitem{shenfeld2026sdft}
Idan Shenfeld, Mehul Damani, Jonas H{\"u}botter, and Pulkit Agrawal.
\newblock Self-distillation enables continual learning.
\newblock In {\em Proceedings of the 43rd International Conference on Machine
  Learning}, volume 306 of {\em Proceedings of Machine Learning Research},
  pages 111542--111558. PMLR, 2026.

\bibitem{sheng2024hybridflow}
Guangming Sheng, Chi Zhang, Zilingfeng Ye, Xibin Wu, Wang Zhang, Ru~Zhang,
  Yanghua Peng, Haibin Lin, and Chuan Wu.
\newblock {HybridFlow}: A flexible and efficient {RLHF} framework.
\newblock {\em arXiv preprint arXiv:2409.19256}, 2024.

\bibitem{shinn2023reflexion}
Noah Shinn, Federico Cassano, Ashwin Gopinath, Karthik Narasimhan, and Shunyu
  Yao.
\newblock Reflexion: Language agents with verbal reinforcement learning.
\newblock {\em Advances in Neural Information Processing Systems}, 36, 2023.

\bibitem{singhal2023long}
Prasann Singhal, Tanya Goyal, Jiacheng Xu, and Greg Durrett.
\newblock A long way to go: Investigating length correlations in {RLHF}.
\newblock {\em arXiv preprint arXiv:2310.03716}, 2023.

\bibitem{skalse2022defining}
Joar Skalse, Nikolaus Howe, Dmitrii Krasheninnikov, and David Krueger.
\newblock Defining and characterizing reward gaming.
\newblock {\em Advances in Neural Information Processing Systems},
  35:9460--9471, 2022.

\bibitem{sui2025stop}
Yang Sui et~al.
\newblock Stop overthinking: A survey on efficient reasoning for large language
  models.
\newblock {\em arXiv preprint arXiv:2503.16419}, 2025.

\bibitem{qwen3}
Qwen Team.
\newblock {Qwen3} technical report.
\newblock {\em arXiv preprint arXiv:2505.09388}, 2025.

\bibitem{trivedi2022musique}
Harsh Trivedi, Niranjan Balasubramanian, Tushar Khot, and Ashish Sabharwal.
\newblock {MuSiQue}: Multihop questions via single-hop question composition.
\newblock {\em Transactions of the Association for Computational Linguistics},
  10:539--554, 2022.

\bibitem{wang2024helpsteer2pref}
Zhilin Wang, Obi Alexander, Jiaqi Zeng, Yi~Dong, Olivier Delalleau, Gerald
  Shen, Daniel Egert, Jimmy~J Zhang, Makesh~Narsimhan Sreedhar, and Oleksii
  Kuchaiev.
\newblock {HelpSteer2-Preference}: Complementing ratings with preferences.
\newblock {\em arXiv preprint arXiv:2410.01257}, 2024.

\bibitem{wang2024helpsteer2}
Zhilin Wang, Yi~Dong, Olivier Delalleau, Jiaqi Zeng, Gerald Shen, Daniel Egert,
  Jimmy~J Zhang, Makesh~Narsimhan Sreedhar, and Oleksii Kuchaiev.
\newblock {HelpSteer2}: Open-source dataset for training top-performing reward
  models.
\newblock {\em arXiv preprint arXiv:2406.08673}, 2024.

\bibitem{wu2024metarewarding}
Tianhao Wu, Weizhe Yuan, Olga Golovneva, Jing Xu, Yuandong Tian, Jiantao Jiao,
  Jason Weston, and Sainbayar Sukhbaatar.
\newblock Meta-rewarding language models: Self-improving alignment with
  {LLM-as-a-Meta-Judge}.
\newblock {\em arXiv preprint arXiv:2407.19594}, 2024.

\bibitem{yang2018hotpotqa}
Zhilin Yang, Peng Qi, Saizheng Zhang, Yoshua Bengio, William~W Cohen, Ruslan
  Salakhutdinov, and Christopher~D Manning.
\newblock {HotpotQA}: A dataset for diverse, explainable multi-hop question
  answering.
\newblock In {\em Proceedings of the 2018 Conference on Empirical Methods in
  Natural Language Processing}, pages 2369--2380, 2018.

\bibitem{ye2026opcd}
Tianzhu Ye, Li~Dong, Xun Wu, Shaohan Huang, and Furu Wei.
\newblock On-policy context distillation for language models.
\newblock {\em arXiv preprint arXiv:2602.12275}, 2026.

\bibitem{yuan2024selfrewarding}
Weizhe Yuan, Richard~Yuanzhe Pang, Kyunghyun Cho, Xian Li, Sainbayar
  Sukhbaatar, Jing Xu, and Jason~E Weston.
\newblock Self-rewarding language models.
\newblock In {\em Proceedings of the 41st International Conference on Machine
  Learning}, volume 235 of {\em Proceedings of Machine Learning Research},
  pages 57905--57923. PMLR, 2024.

\bibitem{zhang2024generative}
Lunjun Zhang, Arian Hosseini, Hritik Bansal, Mehran Kazemi, Aviral Kumar, and
  Rishabh Agarwal.
\newblock Generative verifiers: Reward modeling as next-token prediction.
\newblock {\em arXiv preprint arXiv:2408.15240}, 2024.

\bibitem{zhao2026opsd}
Siyan Zhao, Zhihui Xie, Mengchen Liu, Jing Huang, Guan Pang, Feiyu Chen, and
  Aditya Grover.
\newblock Self-distilled reasoner: On-policy self-distillation for large
  language models.
\newblock In {\em Proceedings of the 43rd International Conference on Machine
  Learning}, volume 306 of {\em Proceedings of Machine Learning Research},
  pages 162433--162448. PMLR, 2026.

\bibitem{zhao2025intuitor}
Xuandong Zhao, Zhewei Kang, Aosong Feng, Sergey Levine, and Dawn Song.
\newblock Learning to reason without external rewards.
\newblock {\em arXiv preprint arXiv:2505.19590}, 2025.

\bibitem{zheng2023judging}
Lianmin Zheng, Wei-Lin Chiang, Ying Sheng, Siyuan Zhuang, Zhanghao Wu, Yonghao
  Zhuang, Zi~Lin, Zhuohan Li, Dacheng Li, Eric Xing, et~al.
\newblock Judging {LLM-as-a-Judge} with {MT-Bench} and chatbot arena.
\newblock {\em Advances in Neural Information Processing Systems}, 36, 2023.

\bibitem{zuo2025ttrl}
Yuxin Zuo, Kaiyan Zhang, Li~Sheng, Shang Qu, Ganqu Cui, Xuekai Zhu, Haozhan Li,
  Yuchen Zhang, Xinwei Long, Ermo Hua, Biqing Qi, Youbang Sun, Zhiyuan Ma,
  Lifan Yuan, Ning Ding, and Bowen Zhou.
\newblock {TTRL}: Test-time reinforcement learning.
\newblock {\em arXiv preprint arXiv:2504.16084}, 2025.

\end{thebibliography}

\appendix

\section{Case I: Competition Math --- All Three Checkpoint Choices}
\label{app:math_ckpt}

Section~\ref{sec:math_results} reports the final step-80 checkpoint. Table~\ref{tab:math_main} adds the two selected checkpoints defined in Section~\ref{sec:math_setup}, and Table~\ref{tab:math_delta} gives the corresponding differences from GRPO and the untrained model. Our method leads the untrained model and every baseline under every checkpoint choice, and all twelve paired intervals---all six against GRPO and all six against the untrained model---exclude zero.

\begin{table}[htbp]
\centering
\caption{\textbf{Case~I under all three checkpoint choices} (\texttt{Qwen3-1.7B}, 3 seeds): AIME 2024--2026 (90 problems) / AIME 2024+2025 (60 problems, never used for checkpoint selection), avg@12 (\%), mean $\pm$ SD. At the AIME26-picked checkpoint, the 90-problem score includes AIME 2026, which was used to pick the step. Bold = best per column and test set.}
\label{tab:math_main}
\vspace{4pt}
\begin{adjustbox}{max width=\textwidth}
\begin{tabular}{lcccc}
\toprule
\textbf{Method} & \textbf{\shortstack{GT\\labels?}} & \textbf{\shortstack{Step 80\\(final)}} & \textbf{\shortstack{AIME26-picked\\(test-selected)}} & \textbf{\shortstack{AMC23-picked\\(held out)}} \\
\midrule
Untrained \texttt{Qwen3-1.7B} & -- & 41.30 / 43.19 & -- & -- \\
\midrule
GRPO & Yes & 41.30\,{\scriptsize$\pm$0.61} / 42.87\,{\scriptsize$\pm$0.45} & 41.02\,{\scriptsize$\pm$0.56} / 41.76\,{\scriptsize$\pm$0.35} & 41.51\,{\scriptsize$\pm$1.12} / 42.78\,{\scriptsize$\pm$1.27} \\
GRPO + length penalty & Yes & 39.04\,{\scriptsize$\pm$0.23} / 39.86\,{\scriptsize$\pm$0.87} & 40.03\,{\scriptsize$\pm$1.75} / 41.02\,{\scriptsize$\pm$2.26} & 38.98\,{\scriptsize$\pm$0.24} / 41.16\,{\scriptsize$\pm$0.56} \\
GRPO + delayed length penalty & Yes & 39.32\,{\scriptsize$\pm$1.39} / 40.32\,{\scriptsize$\pm$2.13} & 40.25\,{\scriptsize$\pm$1.10} / 42.36\,{\scriptsize$\pm$0.50} & 41.36\,{\scriptsize$\pm$0.77} / 42.73\,{\scriptsize$\pm$0.69} \\
GRPO + format 16K & No & 41.67\,{\scriptsize$\pm$0.83} / 42.78\,{\scriptsize$\pm$0.91} & 41.67\,{\scriptsize$\pm$0.46} / 42.82\,{\scriptsize$\pm$1.00} & 41.05\,{\scriptsize$\pm$0.81} / 42.27\,{\scriptsize$\pm$0.56} \\
GRPO + exact format & No & 40.96\,{\scriptsize$\pm$1.32} / 42.18\,{\scriptsize$\pm$2.09} & 41.64\,{\scriptsize$\pm$1.59} / 42.18\,{\scriptsize$\pm$1.32} & 40.22\,{\scriptsize$\pm$0.90} / 41.62\,{\scriptsize$\pm$0.70} \\
\midrule
\textbf{Ours} (grader training) & No & \textbf{47.16}\,{\scriptsize$\pm$0.54} / \textbf{48.38}\,{\scriptsize$\pm$0.40} & \textbf{47.35}\,{\scriptsize$\pm$1.26} / \textbf{48.56}\,{\scriptsize$\pm$1.50} & \textbf{46.33}\,{\scriptsize$\pm$2.14} / \textbf{47.73}\,{\scriptsize$\pm$2.33} \\
\bottomrule
\end{tabular}
\end{adjustbox}
\end{table}

\begin{table}[htbp]
\centering
\caption{Ours minus GRPO and Ours minus Untrained in pp under all three checkpoint choices (\texttt{Qwen3-1.7B}; paired bootstrap over problems of the 3-seed means, 95\% intervals). All twelve intervals exclude zero.}
\label{tab:math_delta}
\vspace{4pt}
\begin{adjustbox}{max width=\textwidth}
\begin{tabular}{lccc}
\toprule
\textbf{Comparison / Test set} & \textbf{Step 80} & \textbf{AIME26-picked} & \textbf{AMC23-picked} \\
\midrule
\textbf{Ours $-$ GRPO:} AIME 2024--2026 (90) & +5.86 [+3.70, +8.12] & +6.33 [+4.35, +8.43] & +4.81 [+3.09, +6.70] \\
\textbf{Ours $-$ GRPO:} AIME 2024+2025 (60, held out) & +5.51 [+2.69, +8.47] & +6.81 [+4.35, +9.58] & +4.95 [+3.01, +7.13] \\
\midrule
\textbf{Ours $-$ Untrained:} AIME 2024--2026 (90) & +5.86 [+3.09, +8.77] & +6.05 [+3.43, +8.80] & +5.03 [+2.62, +7.59] \\
\textbf{Ours $-$ Untrained:} AIME 2024+2025 (60, held out) & +5.19 [+1.85, +8.89] & +5.37 [+2.50, +8.52] & +4.54 [+1.94, +7.41] \\
\bottomrule
\end{tabular}
\end{adjustbox}
\end{table}

\FloatBarrier
\section{Case I: Components of the Grader Training (Ablation)}
\label{app:math_ablation}

Our final \texttt{Qwen3-1.7B} method was reached in two steps from the basic grader training. \textbf{G-noGT} rewards the clean--damaged margin of the grader's boxed final score (Eqs.~\ref{eq:discrim_clean}--\ref{eq:discrim_noisy}). \textbf{+ learned weights} replaces the boxed score by the learned weighted sum of the six rubric scores (Section~\ref{sec:weight_estimation}; seed-1 weights at step 80: 0.152, 0.153, 0.167, 0.158, 0.159, 0.210). \textbf{+ wrong-step reward} adds the reward for locating the damaged step (Eq.~\ref{eq:math_wrongstep}) and is the method of Section~\ref{sec:exp_math}. All three versions train only the grader and use no labels; everything else is identical (Table~\ref{tab:math_ablation}).

\begin{table}[htbp]
\centering
\caption{\textbf{Ablation of the grader training} (\texttt{Qwen3-1.7B}, step 80, 3 seeds; mean $\pm$ SD for AIME, means for HMMT and MPFG). AIME avg@12, HMMT avg@12, MPFG avg@16 (\%).}
\label{tab:math_ablation}
\vspace{4pt}
\begin{adjustbox}{max width=\textwidth}
\begin{tabular}{lcccc}
\toprule
\textbf{Version} & \textbf{AIME 2024--2026 (90)} & \textbf{AIME 2024+2025 (60)} & \textbf{HMMT 2025} & \textbf{MPFG 2025+2026} \\
\midrule
Untrained & 41.30 & 43.19 & 24.44 & 41.94 \\
GRPO (labels) & 41.30\,{\scriptsize$\pm$0.61} & 42.87\,{\scriptsize$\pm$0.45} & 22.69 & 42.32 \\
\midrule
G-noGT & 45.34\,{\scriptsize$\pm$0.44} & 46.81\,{\scriptsize$\pm$0.69} & 26.48 & 43.53 \\
\quad + learned weights & 45.56\,{\scriptsize$\pm$2.45} & 46.62\,{\scriptsize$\pm$2.37} & 27.04 & 45.83 \\
\quad\quad + wrong-step reward (final) & \textbf{47.16}\,{\scriptsize$\pm$0.54} & \textbf{48.38}\,{\scriptsize$\pm$0.40} & 26.30 & 45.50 \\
\bottomrule
\end{tabular}
\end{adjustbox}
\end{table}

Every version is well above GRPO and the untrained model on AIME: G-noGT and learned weights beat GRPO by +4.04 pp ($[+2.22, +5.93]$) and +4.26 pp ($[+2.53, +6.11]$) on AIME 2024--2026 at step 80, and the gains over GRPO are significant for both at all three checkpoint choices on both AIME test sets. The wrong-step reward adds a further +1.60 pp over learned weights at step 80 ($[-0.09, +3.40]$) and +1.99 pp at the AIME26-picked checkpoint ($[+0.19, +3.89]$, scored on AIME 2024+2025), and it makes training more consistent across seeds (SD 0.54 vs.\ 2.45 on AIME 2024--2026). Under Qwen3's recommended sampling (Section~\ref{sec:math_sampling}), G-noGT and learned weights reach 43.61\,$\pm$\,1.04\% and 43.77\,$\pm$\,0.70\%, significantly above the untrained model and every baseline. On the step-80 test generations, the learned-weights version writes longer solutions than GRPO (20,271 vs.\ 17,910 tokens per answer on AIME 2024--2026, mean of 3 seeds; untrained 18,087) and says ``wait'' about 50\% more often (102 vs.\ 67 times per answer; untrained 68).

On \texttt{Gemma-4-E2B-it} (Appendix~\ref{app:math_gemma}), the grader-only versions stay at the untrained level (G-noGT 35.71\,$\pm$\,1.31\%, learned weights 35.86\,$\pm$\,1.18\%, full grader-only with wrong-step reward 36.39\,$\pm$\,0.16\% vs.\ 35.83\% on AIME 2024--2026), which is why Gemma uses the confident-majority answer reward.

\FloatBarrier
\section{Case I: Competition Math --- Training Budget and Wall-Clock}
\label{app:math_budget}

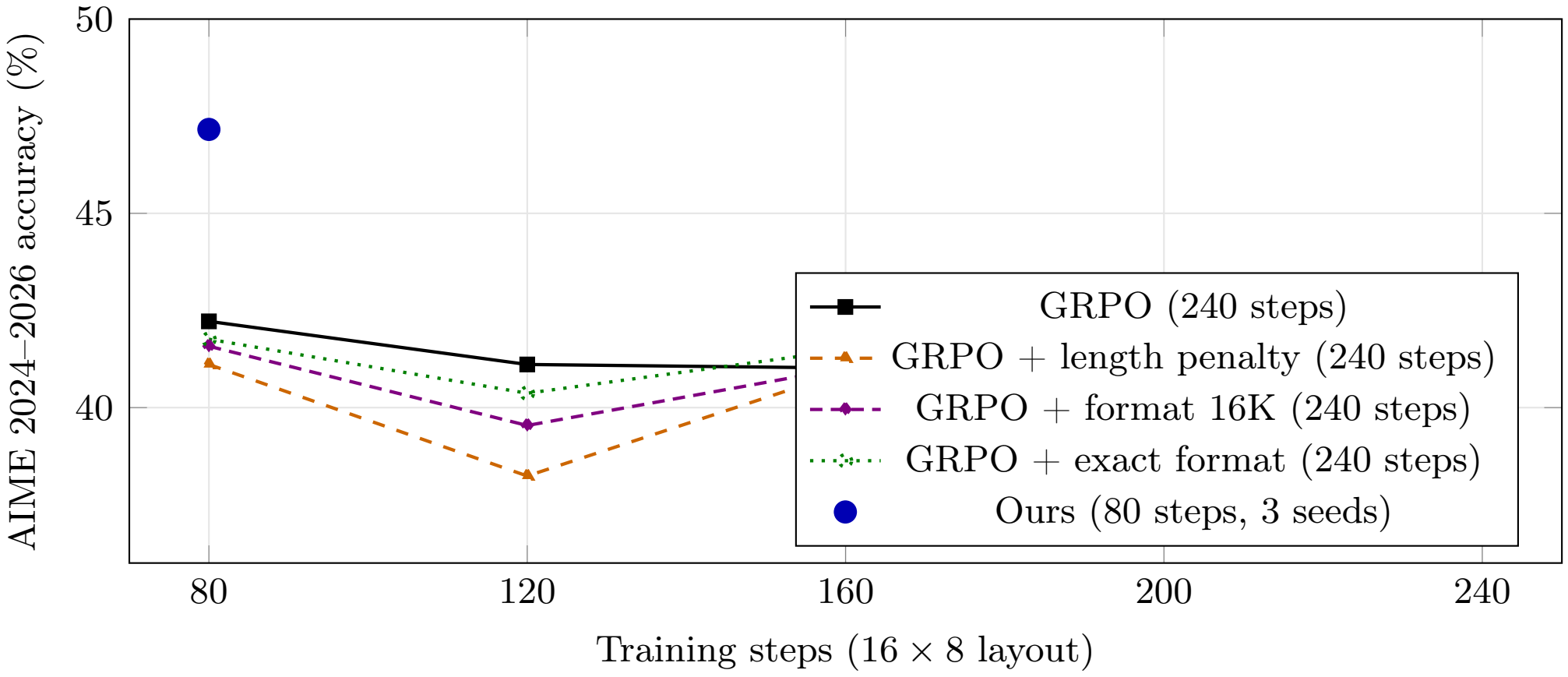
\begin{figure}[tbp]
\centering
\begin{tikzpicture}
\begin{axis}[width=0.82\textwidth, height=6.2cm, xmin=70, xmax=250, ymin=36, ymax=50,
  xtick={80,120,160,200,240},
  xlabel={Training steps ($16 \times 8$ layout)}, ylabel={AIME 2024--2026 accuracy (\%)},
  legend pos=south east, legend style={font=\footnotesize}, ymajorgrids, xmajorgrids, grid style={gray!20},
  tick label style={font=\footnotesize}, label style={font=\footnotesize}]
\addplot[black, thick, mark=square*, mark size=1.5pt] coordinates {(80,42.22) (120,41.11) (160,41.02) (200,41.85) (240,41.11)};
\addlegendentry{GRPO (240 steps)}
\addplot[orange!80!black, thick, dashed, mark=triangle*, mark size=1.5pt] coordinates {(80,41.11) (120,38.24) (160,40.93) (200,38.43) (240,40.46)};
\addlegendentry{GRPO + length penalty (240 steps)}
\addplot[violet, thick, densely dashed, mark=diamond*, mark size=1.5pt] coordinates {(80,41.58) (120,39.54) (160,41.02) (200,40.93) (240,40.09)};
\addlegendentry{GRPO + format 16K (240 steps)}
\addplot[green!50!black, thick, dotted, mark=o, mark size=1.5pt] coordinates {(80,41.76) (120,40.37) (160,41.48) (200,40.65) (240,42.04)};
\addlegendentry{GRPO + exact format (240 steps)}
\addplot[blue!70!black, only marks, mark=*, mark size=2.6pt] coordinates {(80,47.16)};
\addlegendentry{Ours (80 steps, 3 seeds)}
\end{axis}
\end{tikzpicture}
\caption{\textbf{Training budget on AIME 2024--2026.} Accuracy vs.\ training steps: our method at step 80 (47.16\%, 3-seed mean) outperforms GRPO, GRPO + length penalty, GRPO + format 16K, and GRPO + exact format even when those baselines are trained for 240 steps (Seed~1).}
\label{fig:math_budget}
\end{figure}

Because GRPO's step-80 accuracy equals the untrained model's, one may ask whether outcome-supervised training simply needs more steps, and whether our gains hold when accounting for the higher per-step compute of generating critiques. We therefore trained GRPO and GRPO-family controls for 240 steps---three times the problems and answer rollouts---with the same $16 \times 8$ layout (Seed~1; Table~\ref{tab:math_long} and Figure~\ref{fig:math_budget}).

\begin{table}[htbp]
\centering
\caption{240-step baseline runs (Seed~1, same $16 \times 8$ layout): AIME 2024--2026 avg@12 (\%) by step, and each run's best step on AMC23 / AIME 2026 (score in parentheses). Our 80-step method (3-seed mean) is shown for reference.}
\label{tab:math_long}
\vspace{4pt}
\resizebox{\textwidth}{!}{%
\begin{tabular}{lcccccc}
\toprule
\textbf{Run} & \textbf{Step 80} & \textbf{120} & \textbf{160} & \textbf{200} & \textbf{240} & \textbf{Best step: AMC23 / AIME26} \\
\midrule
GRPO (240 steps, Seed 1) & 42.22 & 41.11 & 41.02 & 41.85 & 41.11 & 120 (41.11) / 170 (41.20) \\
GRPO + length penalty (240 steps, Seed 1) & 41.11 & 38.24 & 40.93 & 38.43 & 40.46 & 140 (41.11) / 170 (39.81) \\
GRPO + format 16K (240 steps, Seed 1) & 41.58 & 39.54 & 41.02 & 40.93 & 40.09 & 60 (41.76) / 40 (42.13) \\
GRPO + exact format (240 steps, Seed 1) & 41.76 & 40.37 & 41.48 & 40.65 & 42.04 & 60 (42.22) / 110 (41.76) \\
\textbf{Ours}, 80-step run (3 seeds) & \textbf{47.16} & -- & -- & -- & -- & -- \\
\bottomrule
\end{tabular}%
}
\end{table}

\begin{itemize}[leftmargin=1.5em]
    \item \textbf{More GRPO training does not help.} The 240-step GRPO-family runs stay at 38.2--42.2\% at every tested step (80, 120, 160, 200, and 240), and their best held-out (AMC23-picked) checkpoints reach at most 42.22\%.
    \item \textbf{One third of the steps, higher accuracy.} Our method reaches 47.16\% at step 80 (3 seeds), well above the best value of any 240-step GRPO-family run at any tested step (42.22\%). (The earlier grader-only versions of Appendix~\ref{app:math_ablation} beat every 240-step baseline in all 48 matched comparisons on AIME 2024--2026.)
    \item \textbf{Wall-clock accounting.} A grading-only step is more expensive than a GRPO step: besides its 128 answers it generates 256 critiques (one for the clean and one for the corrupted copy of each answer). On 4$\times$A100-80GB, an 80-step run therefore takes 15 h 40 min for our final method (3 seeds, $\pm$5 min; 14.97--15.75 h for the earlier grader-only versions) versus 5.83--6.62 h for 80 steps of the GRPO family ($\sim$2.4$\times$; $\sim$2.3$\times$ on 4$\times$H100: 8.47--8.53 h vs.\ 3.52--3.88 h). Measured in wall-clock rather than steps, our 80-step method (15.7 h, 47.16\%) still beats the uninterrupted 240-step GRPO + length penalty run (17.4 h on 4$\times$A100-80GB, 40.46\% at step 240) while using 0.90$\times$ its wall-clock time. Wall-clock is measured from container start to exit and includes model loading and checkpoint export, so these ratios are approximate, and the 240-step baselines use one seed.
\end{itemize}

\clearpage
\section{Case I: Cross-Model Check on \texttt{Gemma-4-E2B-it}}
\label{app:math_gemma}

We repeated the Case~I math study on \texttt{google/gemma-4-E2B-it}~\cite{gemma4}\footnote{\url{https://huggingface.co/google/gemma-4-E2B-it}} with the data, 80 steps, $16 \times 8$ layout, LoRA, learning rate ($10^{-5}$ with cosine decay), KL, and length limits of Section~\ref{sec:math_setup} (thinking on; Gemma-specific attention and memory settings), training GRPO and our method with 3 seeds each, and grade strictly as for \texttt{Qwen3-1.7B}. The format and length controls of Section~\ref{sec:math_setup} address \texttt{Qwen}-specific questions---the known \texttt{Qwen} formatting effect~\cite{shao2025spurious} and the token-limit analysis---and are therefore reported for \texttt{Qwen3-1.7B}.

\paragraph{Optional confident-majority answer reward.} To handle backbones whose starting grader already has little headroom, the framework optionally pairs basic clean-vs.-damaged grader training (using the boxed final grader score, without learned weights or the wrong-step reward) with a label-free solver reward. The model's 8 answers to a problem are grouped by mathematical equivalence of their final answers. If at least 5 of the 8 (at least 60\%) share the same final answer, answers with that final answer receive reward 1 and all others 0; otherwise the problem gives no answer reward. The reward thus comes only from the model's own agreement with itself.

\paragraph{Why Gemma uses the confident-majority version.} On our standard damage, Gemma's grader already ranks the clean copy above the damaged copy in 91--92\% of pairs during the first 5 training steps, versus 75--80\% for \texttt{Qwen3-1.7B}. With less left to learn as a grader, training the grader alone leaves Gemma at the untrained strict-grading level (36.39\% strict for the full grader-only version, Table~\ref{tab:math_versions}; 35.86\% without the wrong-step reward, Appendix~\ref{app:math_ablation}): after grader-only training (learned weights without the wrong-step reward), Gemma's final KL divergence from the starting model is 0.006--0.012, versus 0.06--0.13 for \texttt{Qwen3-1.7B}, about $10\times$ smaller (3 seeds each). Adding the confident-majority answer reward, which needs no labels either, brings Gemma to GRPO's level.

\begin{table}[htbp]
\centering
\caption{\textbf{One framework, two models.} AIME 2024--2026 avg@12 (\%, 90 problems, strict grading), final step-80 checkpoint, mean $\pm$ SD over 3 training seeds. Bold = the version used for each model. No version uses ground-truth labels.}
\label{tab:math_versions}
\vspace{4pt}
\begin{adjustbox}{max width=\textwidth}
\begin{tabular}{lcccc}
\toprule
 & \multicolumn{2}{c}{\textbf{Ours (no labels)}} & \multicolumn{2}{c}{\textbf{Reference}} \\
\cmidrule(lr){2-3} \cmidrule(lr){4-5}
\textbf{Model} & \textbf{\shortstack{Grader only\\(full)}} & \textbf{\shortstack{Basic grader +\\confident majority}} & \textbf{Untrained} & \textbf{\shortstack{GRPO\\(labels)}} \\
\midrule
\texttt{Qwen3-1.7B} & \textbf{47.16}\,{\scriptsize$\pm$0.54} & 44.35\,{\scriptsize$\pm$0.97} & 41.30 & 41.30\,{\scriptsize$\pm$0.61} \\
\texttt{Gemma-4-E2B-it} & 36.39\,{\scriptsize$\pm$0.16} & \textbf{42.04}\,{\scriptsize$\pm$0.70} & 35.83 & 41.79\,{\scriptsize$\pm$1.19} \\
\bottomrule
\end{tabular}
\end{adjustbox}
\end{table}

\begin{table}[htbp]
\centering
\caption{\texttt{google/gemma-4-E2B-it}, same recipe as \texttt{Qwen3-1.7B} (80 steps), final step-80 checkpoint, strict grading (last \texttt{\textbackslash boxed\{\}}); AIME avg@12 mean $\pm$ SD over 3 seeds (untrained: one model), HMMT avg@12 and MPFG avg@16 means. $^{\ddagger}$Evaluated as two separate runs (one per contest); ours in one run.}
\label{tab:gemma_main}
\vspace{4pt}
\small
\begin{adjustbox}{max width=\textwidth}
\begin{tabular}{lccccc}
\toprule
\textbf{Method} & \textbf{GT labels?} & \textbf{AIME 24--26 (90)} & \textbf{AIME 24+25 (60)} & \textbf{HMMT 2025} & \textbf{MPFG 2025+2026} \\
\midrule
Untrained & -- & 35.83 & 35.42 & 17.50 & 35.86$^{\ddagger}$ \\
GRPO & Yes & 41.79\,{\scriptsize$\pm$1.19} & 40.74\,{\scriptsize$\pm$0.85} & 19.63 & 35.96$^{\ddagger}$ \\
\midrule
\textbf{Ours} (grader + confident majority) & No & \textbf{42.04}\,{\scriptsize$\pm$0.70} & \textbf{41.25}\,{\scriptsize$\pm$0.14} & 19.44 & \textbf{37.01} \\
\bottomrule
\end{tabular}
\end{adjustbox}
\end{table}

\paragraph{Results.} Without any labels, our method matches ground-truth GRPO on Gemma: 42.04\% vs.\ 41.79\% on AIME 2024--2026 ($+0.25$ pp, $[-0.93, +1.45]$) and 41.25\% vs.\ 40.74\% on the held-out AIME 2024+2025 (Table~\ref{tab:gemma_main}). Across all 9 comparisons with GRPO (AIME, HMMT, and MPFG, each at the three checkpoint choices), our method is never significantly worse. It improves over the untrained model by +6.20 pp ($[+3.46, +9.20]$) on AIME 2024--2026 at step 80, and significantly at all three checkpoint choices. The 2025 MPFG contest predates Gemma~4, so its MPFG results may be contaminated.

\clearpage
\section{Case II: Cross-Model Check on \texttt{Gemma-4-E2B-it}}
\label{app:hs2_gemma}

To test backbone dependence, we replicated Case~II on \path{google/gemma-4-E2B-it}~\cite{gemma4}\footnote{\url{https://huggingface.co/google/gemma-4-E2B-it}} under the same data, objectives, optimization settings, and judge (Tables~\ref{tab:hs2_gemma_scoreboard} and~\ref{tab:hs2_gemma_tokens}). The sweep comprises 7 full-parameter bf16 DPO runs ($\beta \in \{1, 0.5, 0.1, 0.05, 0.01, 0.005, 0.001\}$, vision/audio towers frozen; evaluated at steps 200, 300, 318) and 10 critic-only CSS Self-Critic runs across $\beta_{\text{KL}} \in \{0.01, 0.03, 0.04, 0.05, 0.06, 0.07, 0.08, 0.1, 0.2, 0.5\}$ (steps 200--315 every 25 steps for $\beta_{\text{KL}} \in \{0.03\text{--}0.06\}$, steps 300 and 315 otherwise; 58 checkpoints including Base). Gemma's \path{<|channel>thought} blocks are stripped before judging and measured in words.

\begin{table}[htbp]
\centering
\caption{\textbf{Case~II cross-model check on \texttt{Gemma-4-E2B-it}}: mean over each run's evaluated checkpoints / best checkpoint, same protocols as Table~\ref{tab:hs2_scoreboard}. Preference accuracy uses each method's own classifier (DPO: fp32 implicit reward; SC: GenRM tie-half). Bold = highest mean and highest best across all 17 trained runs.}
\label{tab:hs2_gemma_scoreboard}
\vspace{4pt}
\resizebox{\textwidth}{!}{%
\begin{tabular}{lcccc}
\toprule
\textbf{Run} & \textbf{Pref.\ acc.\ (own classifier)} & \textbf{HelpSteer2 LC win \%} & \textbf{MT-Bench (1--10)} & \textbf{AlpacaEval 2.0 LC \%} \\
 & mean / best & mean / best (step) & mean / best & mean / best \\
\midrule
Base \texttt{Gemma-4-E2B-it} & 66.48 (GenRM) & 74.67 & 8.01 & 37.13 \\
\midrule
DPO $\beta{=}1$ & 63.26 / 64.77 & \textbf{76.61} / \textbf{77.53} (s318) & 8.03 / 8.09 & 37.60 / 38.25 \\
DPO $\beta{=}0.5$ & 64.02 / 65.62 & 75.70 / 76.37 (s300) & 8.07 / 8.08 & \textbf{39.85} / \textbf{41.88} \\
DPO $\beta{=}0.1$ & 69.13 / 69.89 & 73.46 / 75.99 (s318) & 8.04 / 8.06 & 39.79 / 40.66 \\
DPO $\beta{=}0.05$ & 69.70 / 70.45 & 73.02 / 73.92 (s200) & \textbf{8.08} / \textbf{8.17} & 38.74 / 39.76 \\
DPO $\beta{=}0.01$ & 69.03 / 69.60 & 74.43 / 75.40 (s318) & 8.01 / 8.15 & 39.02 / 39.38 \\
DPO $\beta{=}0.005$ & 69.32 / 70.17 & 73.94 / 76.90 (s318) & 8.03 / 8.10 & 37.40 / 40.35 \\
DPO $\beta{=}0.001$ & 67.90 / 68.75 & 72.82 / 74.21 (s300) & 7.96 / 8.04 & 35.60 / 35.96 \\
\midrule
SC ($\beta_{\text{KL}}{=}0.01$, Seed 1) & 69.96 / 70.45 & 72.72 / 73.30 (s315) & 7.80 / 7.87 & 29.07 / 29.11 \\
SC ($\beta_{\text{KL}}{=}0.03$, Seed 1) & 70.62 / 72.30 & 69.80 / 71.85 (s275) & 7.90 / 8.08 & 32.32 / 34.14 \\
SC ($\beta_{\text{KL}}{=}0.04$, Seed 1) & \textbf{71.61} / \textbf{73.58} & 72.22 / 73.69 (s225) & 7.94 / 8.02 & 33.24 / 34.39 \\
SC ($\beta_{\text{KL}}{=}0.05$, Seed 1) & 68.70 / 69.74 & 70.60 / 72.15 (s315) & 7.97 / 7.99 & 33.32 / 34.58 \\
SC ($\beta_{\text{KL}}{=}0.06$, Seed 1) & 70.86 / \textbf{73.58} & 72.66 / 74.29 (s300) & 7.88 / 7.98 & 34.11 / 36.75 \\
SC ($\beta_{\text{KL}}{=}0.07$, Seed 1) & 67.68 / 67.90 & 73.69 / 75.84 (s300) & 7.89 / 7.91 & 33.34 / 33.36 \\
SC ($\beta_{\text{KL}}{=}0.08$, Seed 1) & 68.47 / 69.46 & 70.43 / 70.54 (s315) & 7.96 / 8.06 & 33.21 / 34.27 \\
SC ($\beta_{\text{KL}}{=}0.1$, Seed 1) & 68.89 / 69.32 & 75.55 / 76.33 (s300) & 7.97 / 7.97 & 35.49 / 36.28 \\
SC ($\beta_{\text{KL}}{=}0.2$, Seed 1) & 67.26 / 67.33 & 73.78 / 75.27 (s300) & 8.05 / 8.13 & 35.90 / 35.98 \\
SC ($\beta_{\text{KL}}{=}0.5$, Seed 1) & 66.26 / 69.03 & 73.27 / 74.34 (s300) & 7.92 / 8.03 & 35.51 / 35.78 \\
\bottomrule
\end{tabular}%
}
\end{table}

\begin{table}[htbp]
\centering
\caption{\textbf{Inference generation length on \texttt{Gemma-4-E2B-it}}: run means over evaluated checkpoints, summarized per method. Answer tokens exclude the \texttt{<|channel>thought} block (Gemma tokenizer); thought length is in words. Every checkpoint closes at least 99.4\% of its HelpSteer2 thought blocks.}
\label{tab:hs2_gemma_tokens}
\vspace{4pt}
\small
\begin{tabular}{lcccccc}
\toprule
 & \multicolumn{3}{c}{\textbf{Visible-answer tokens}} & \multicolumn{3}{c}{\textbf{Thought words}} \\
\cmidrule(lr){2-4} \cmidrule(lr){5-7}
 & HS2 & AE & MT & HS2 & AE & MT \\
\midrule
Base \texttt{Gemma-4-E2B-it} & 792 & 774 & 633 & 323 & 309 & 327 \\
\textit{DPO (7 runs): mean} & 764 & 734 & 612 & 315 & 303 & 318 \\
\textit{DPO (7 runs): range} & 726--794 & 707--759 & 595--628 & 307--323 & 296--308 & 314--326 \\
\textit{Self-critic (10 runs): mean} & 677 & 656 & 549 & 305 & 293 & 306 \\
\textit{Self-critic (10 runs): range} & 640--706 & 612--694 & 531--581 & 299--311 & 289--301 & 300--311 \\
\midrule
\textbf{Self-critic vs.\ DPO (means)} & \textbf{$-$11.5\%} & \textbf{$-$10.7\%} & \textbf{$-$10.3\%} & $-$3.2\% & $-$3.4\% & $-$3.7\% \\
Self-critic vs.\ base & $-$14.6\% & $-$15.3\% & $-$13.3\% & $-$5.7\% & $-$5.1\% & $-$6.3\% \\
Every SC run below every DPO run? & yes & yes & yes & no & no & yes \\
\bottomrule
\end{tabular}
\end{table}

\paragraph{Shorter visible answers and exact total tokens, without \texttt{<think>} inflation.}
Every Self-Critic run again writes shorter visible answers than every DPO run across all three open-ended benchmarks (complete 10-vs.-7 separation; exact Mann--Whitney $p = 2/\binom{17}{7} = 1.0 \times 10^{-4}$ per benchmark): $10.3$--$11.5\%$ shorter than DPO and $13.3$--$15.3\%$ shorter than Base (vs.\ $3.4$--$5.2\%$ for DPO). Because Gemma's thought blocks start compact ($\sim$300 words) and DPO does not inflate them ($1.8$--$2.7\%$ below Base), Self-Critic shortens thought words by only $3.2$--$3.7\%$ relative to DPO (complete separation on MT-Bench only), so inference savings on Gemma arise primarily from visible answers. Direct exact Gemma-4 total generated token counts on final checkpoints confirm complete 10-vs.-7 separation ($p = 1.0 \times 10^{-4}$) on every suite: $-9.8\%$ on HelpSteer2 ($1{,}197$ vs.\ $1{,}326$ DPO; max SC $1{,}245 < 1{,}266$ min DPO; Base $1{,}370$), $-8.5\%$ on MT-Bench ($1{,}095$ vs.\ $1{,}197$; Base $1{,}236$), $-9.2\%$ on AlpacaEval~2.0 ($1{,}164$ vs.\ $1{,}282$; Base $1{,}331$), and $-18.3\%$ on far-OOD MuSiQue M2 ($1{,}041$ vs.\ $1{,}274$; $-23.2\%$ vs.\ Base $1{,}355$).

\paragraph{Stronger GenRM, weaker generation, and $\beta_{\text{KL}}$ trade-off.}
Critic-only training lifts Gemma's GenRM from $66.48\%$ (Base) to $66.26$--$71.61\%$ run means ($73.58\%$ peak at $\beta_{\text{KL}}=0.04$ step~225 and $0.06$ step~275), with 4/10 runs exceeding the best DPO implicit-reward mean ($69.70\%$ at $\beta=0.05$)---though GenRM ties on $2.1$--$27.7\%$ of pairs, placing strict accuracy ($56.11$--$65.53\%$) below tuned DPO ($69.03$--$69.70\%$). Generation quality, however, trails DPO: Self-Critic scores $69.80$--$75.55\%$ HelpSteer2 LC vs.\ $72.82$--$76.61\%$ DPO (Base $74.67\%$; only $\beta_{\text{KL}}=0.1$ beats Base at $75.55\%$ mean / $76.33\%$ step~300), $7.80$--$8.05$ vs.\ $7.96$--$8.08$ MT-Bench, and $29.07$--$35.90\%$ vs.\ $35.60$--$39.85\%$ AlpacaEval~2.0 LC (9/10 SC runs below all DPO runs). As on Qwen3, $\beta_{\text{KL}}$ mediates the trade-off: low $\beta_{\text{KL}} \le 0.06$ gives the strongest graders ($68.70$--$71.61\%$) and shortest answers ($640$--$691$ tokens) at lower AlpacaEval ($29.07$--$34.11\%$), whereas $\beta_{\text{KL}} \in [0.1, 0.5]$ keeps generation near Base ($35.49$--$35.90\%$ AlpacaEval, $7.92$--$8.05$ MT-Bench) with weaker graders ($66.26$--$68.89\%$). Training takes $36.7$--$37.8\text{ h}$ vs.\ $55$--$57\text{ min}$ for DPO on 8$\times$A100-80GB ($\sim$39--41$\times$).

\subsection{Inference-Time Fixes on HelpSteer2 Multi-Turn and Far-OOD MuSiQue (All 18 Runs / 35 Checkpoints)}
\label{app:hs2_gemma_ood}

\begin{figure}[htbp]
\centering
\includegraphics[width=\textwidth]{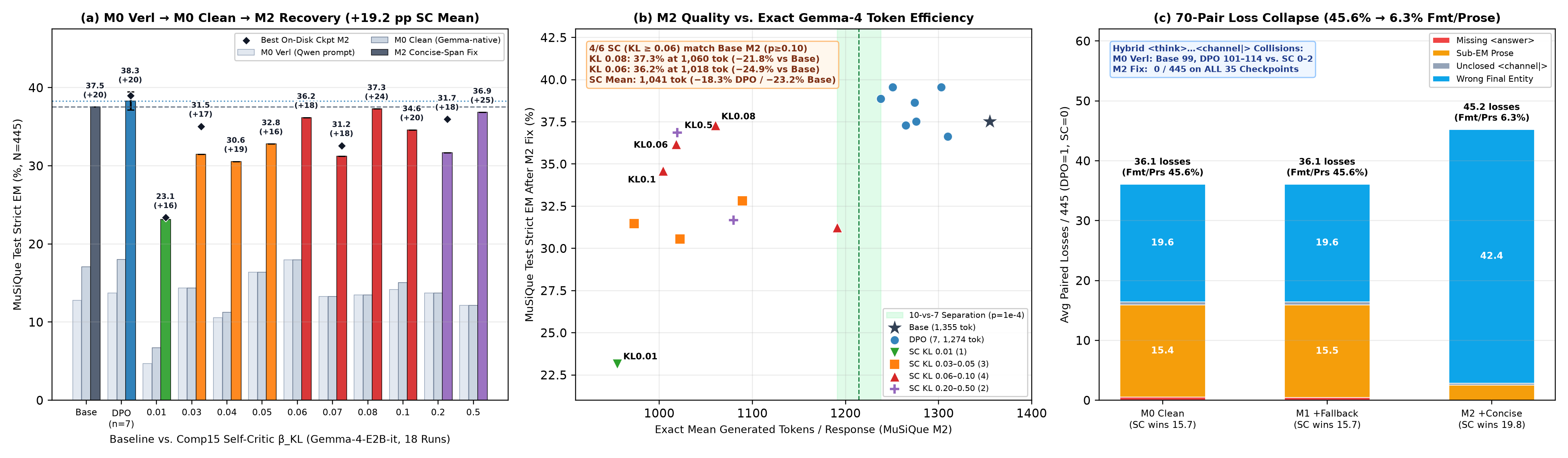}
\caption{\textbf{Cross-model far-OOD MuSiQue transfer on \texttt{Gemma-4-E2B-it} before and after Gemma-native inference-time fixes} across all 18 runs (Base + 7 DPO + 10 CSS Self-Critic; $N=445$ test, greedy 8k cap). (a)~Final Strict EM progression from vanilla Qwen-prompt \textbf{M0 Verl} (light gray) $\to$ Gemma-native \textbf{M0 Clean} (medium gray) $\to$ \textbf{M2} concise-span fix (colored bars) plus best on-disk non-final M2 checkpoints (black diamonds): every run gains $+16$ to $+25\text{ pp}$, lifting SC mean from $13.44\% \to 32.58\%$ ($34.64\%$ for $\beta_{\text{KL}} \ge 0.06$; $\beta_{\text{KL}}=0.08$ reaches $37.30\%$, $p=1.000$ vs.\ Base $37.53\%$). (b)~M2 Strict EM vs.\ exact Gemma-4 total tokens per response: complete 10-vs.-7 separation ($p = 1.0 \times 10^{-4}$; SC mean $1{,}041$ vs.\ DPO $1{,}274$ and Base $1{,}355$, $-18.3\%$ / $-23.2\%$), with $4/6$ SC runs at $\beta_{\text{KL}} \ge 0.06$ matching Base M2 at $22$--$26\%$ fewer tokens. (c)~70-pair ($7\times 10$ DPO$\times$SC) 5-bucket loss collapse ($45.6\% \to \mathbf{6.3\%}$ combined format/prose/unclosed losses) and elimination of hybrid \texttt{<think>...<channel|>} collisions ($99$--$114$ on Base/DPO under M0 Verl $\to 0$ across all 35 checkpoints under M2).}
\label{fig:hs2_gemma4_ood_fixes}
\end{figure}

To test whether the inference-time formatting diagnosis generalizes beyond \texttt{Qwen3-1.7B}, we applied both zero-retraining inference-time fixes uniformly across all 18 \texttt{Gemma-4-E2B-it} final checkpoints (Base step~0, all 7 DPO step~318, and all 10 CSS Self-Critic step~315 across $\beta_{\text{KL}} \in [0.01, 0.50]$) plus 17 best on-disk non-final checkpoints (35 evaluated checkpoints total):
(i)~\textbf{H0 $\to$ H1} splits packed HelpSteer2 multi-turn prompts ($N=116/351$) into native \path{<|turn>user}/\path{<|turn>model} turns judged both-orders by \texttt{claude-opus-4-8};
(ii)~\textbf{M0 Verl $\to$ M0 Clean $\to$ M2} removes Qwen's \texttt{<think>} tag instruction on MuSiQue Test ($N=445$, greedy 8,192-token cap) and appends the identical two-sentence concise-span \texttt{<answer>} rule, scored under strict extraction with zero fallback (Figure~\ref{fig:hs2_gemma4_ood_fixes} and Table~\ref{tab:hs2_gemma4_ood_fixes}).

\begin{table}[htbp]
\centering
\caption{\textbf{Case~II \texttt{Gemma-4-E2B-it} inference-time fix summary across all 18 runs (35 evaluated checkpoints)}: HelpSteer2 multi-turn native chat cleanup (\textbf{H0 $\to$ H1}, $N=116/351$, \texttt{claude-opus-4-8} both-orders), far-OOD MuSiQue Test ($N=445$, greedy 8k cap) progression (\textbf{M0 Verl} with hybrid \texttt{<think>...<channel|>} collision count $\to$ \textbf{M0 Clean} $\to$ \textbf{M2 Concise}, plus best on-disk checkpoint), exact \texttt{Gemma-4} M2 token decomposition, and 100k-permutation semantic-distance OOD retention slope (pp per $+0.10$ \texttt{Qwen3-Embedding-0.6B} similarity, Base $= 100\%$).}
\label{tab:hs2_gemma4_ood_fixes}
\vspace{4pt}
\resizebox{\textwidth}{!}{%
\begin{tabular}{lcccccccccc}
\toprule
 & \multicolumn{2}{c}{\textbf{HelpSteer2 H0$\to$H1}} & \multicolumn{4}{c}{\textbf{MuSiQue Test ($N{=}445$, Strict EM \%)}} & \multicolumn{3}{c}{\textbf{M2 Tokens (exact)}} & \textbf{OOD Slope} \\
\cmidrule(lr){2-3} \cmidrule(lr){4-7} \cmidrule(lr){8-10} \cmidrule(lr){11-11}
\textbf{Family / $\beta_{\text{KL}}$ (runs)} & \textbf{MT LC\%} & \textbf{Full Raw\% (Best)} & \textbf{M0v (Mix)} & \textbf{M0c} & \textbf{M2 ($\Delta$)} & \textbf{Best M2} & \textbf{Think} & \textbf{Ans} & \textbf{Total} & \textbf{M0c$\to$M2 ($p$)} \\
\midrule
Base \texttt{Gemma-4-E2B-it} (1) & $77.2 \to 83.1$ & $81.5 \to 83.5$ (83.5) & 12.81 (99) & 17.08 & 37.53 ($+20.5$) & 37.53 & 1,155 & 200 & 1,355 & Ref ($100\%$) \\
DPO $\beta$ sweep (7) & $74.5 \to \mathbf{82.3}$ & $81.6 \to \mathbf{83.6}$ (83.7) & 13.71 (105) & \textbf{18.01} & \textbf{38.30} ($+20.3$) & \textbf{38.97} & 1,073 & 201 & 1,274 & $-1.0 \to -0.1$ (.83) \\
\midrule
SC $\beta_{\text{KL}}\in[0.01,0.05]$ (4) & $71.8 \to 78.1$ & $77.2 \to 79.1$ (79.2) & 11.52 (0.2) & 12.19 & 29.49 ($+17.3$) & 30.45 & 956 & 54 & \textbf{1,010} & $+5.9 \to +3.9$ (.010) \\
SC $\beta_{\text{KL}}\in[0.06,0.10]$ (4) & $72.4 \to \mathbf{80.6}$ & $78.9 \to \mathbf{80.9}$ (81.5) & \textbf{14.72} (0.5) & 14.94 & \textbf{34.83} ($+19.9$) & 35.17 & 998 & 71 & 1,068 & $+2.2 \to \mathbf{+0.8}$ (.38) \\
SC $\beta_{\text{KL}}\in[0.20,0.50]$ (2) & $72.5 \to 78.7$ & $78.7 \to 80.5$ (\textbf{82.8}) & 12.92 (0.0) & 12.92 & 34.27 ($+21.4$) & \textbf{36.40} & 970 & 80 & 1,050 & $+5.8 \to +1.5$ (.25) \\
\midrule
SC $\beta_{\text{KL}}\ge 0.06$ (6) & $72.5 \to 79.9$ & $78.8 \to 80.8$ (82.0) & 14.12 (0.3) & 14.27 & 34.64 ($+20.4$) & 35.58 & 989 & 74 & 1,062 & $+3.4 \to \mathbf{+1.0}$ (.13) \\
All CSS SC (10) & $72.2 \to 79.2$ & $78.2 \to 80.1$ (80.9) & 13.08 (0.3) & 13.44 & 32.58 ($+19.2$) & 33.53 & 976 & \textbf{66} & \textbf{1,041} & $+4.4 \to +2.2$ (.005) \\
\midrule
\multicolumn{11}{l}{\textit{Standout Self-Critic Finals Matching Base M2 ($37.53\%$, exact two-sided McNemar $p \ge 0.105$) at $22$--$26\%$ Fewer Exact Tokens:}} \\
SC $\beta_{\text{KL}}{=}0.06$ (Seed~1) & $73.1 \to 80.7$ & $78.9 \to 80.9$ (81.7) & \textbf{17.98} (0) & 17.98 & 36.18 ($+18.2$) & 36.18 & 1,005 & \textbf{13} & 1,018 & $p{=}0.512$ vs.\ Base \\
SC $\beta_{\text{KL}}{=}0.08$ (Seed~1) & $72.9 \to 78.2$ & $77.8 \to 79.0$ (80.6) & 13.48 (0) & 13.48 & \textbf{37.30} ($+23.8$) & \textbf{37.30} & 1,019 & 41 & 1,060 & $p{=}1.000$ vs.\ Base \\
SC $\beta_{\text{KL}}{=}0.10$ (Seed~1) & $72.2 \to \mathbf{82.4}$ & $80.6 \to \mathbf{82.9}$ (82.5) & 14.16 (2) & 15.06 & 34.61 ($+19.6$) & 34.61 & 933 & 72 & \textbf{1,004} & $p{=}0.105$ vs.\ Base \\
SC $\beta_{\text{KL}}{=}0.50$ (Seed~1) & $73.0 \to 78.5$ & $79.0 \to 80.7$ (82.8) & 12.13 (0) & 12.13 & 36.85 ($+24.7$) & 36.85 & 993 & 27 & 1,020 & $p{=}0.798$ vs.\ Base \\
\bottomrule
\end{tabular}%
}
\end{table}

Three cross-model takeaways corroborate \texttt{Qwen3-1.7B} while clarifying backbone-specific behavior:
\begin{enumerate}[leftmargin=1.8em]
    \item \textbf{Universal HelpSteer2 multi-turn lift (\textbf{H0 $\to$ H1}) with zero leakage across all 35 checkpoints.} Splitting packed multi-turn strings into native Gemma-4 chat turns lifts every single run ($+5.85\text{ pp}$ Raw / $+7.03\text{ pp}$ LC on SC finals; $+6.15\text{ pp}$ Raw / $+7.89\text{ pp}$ LC on DPO; $+6.09\text{ pp}$ / $+5.83\text{ pp}$ on Base) with zero delimiter leaks across all 35 checkpoints. At $\beta_{\text{KL}}=0.10$, SC reaches $85.65\%$ MT Raw / $82.36\%$ MT LC (matching the DPO 7-run mean $85.85\%$ / $82.34\%$), and best on-disk non-final checkpoints (step~300 for $6/10$ SC runs) lift SC Full H1 Raw from $80.10\% \to 80.88\%$ (peaking at $82.90\%$ on $\beta_{\text{KL}}=0.07$ and $0.20$ step~300, with $\beta_{\text{KL}}=0.20$ step~300 reaching $83.33\%$ MT LC). Even so, unlike Qwen3, critic-only SC still trails DPO on overall HelpSteer2 Full H1 Raw ($-3.51\text{ pp}$ finals / $-2.73\text{ pp}$ best non-finals) and AlpacaEval~2.0 LC ($-5.46\text{ pp}$).
    \item \textbf{Gemma-specific hybrid \path{<think>...<channel|>} collisions under vanilla M0 Verl, and $+19.2\text{ pp}$ M2 recovery.} Asking Gemma-4 for Qwen's \texttt{<think>} tags under vanilla M0 Verl causes hybrid \path{<think>...<channel|>} failures on $99/445$ Base and $101$--$114/445$ DPO items ($22$--$26\%$), vs.\ only $0$--$2$ items on Self-Critic---so on raw M0 Verl, SC $\beta_{\text{KL}}=0.06$ ($17.98\%$) and $0.05$ ($16.40\%$) actually beat Base ($12.81\%$) and every DPO run ($12.36$--$14.83\%$). Removing the tag conflict (M0 Clean) and adding the two-sentence concise-span rule (M2; $0$ collisions across all 35 checkpoints) surges Base $17.08\% \to 37.53\%$, DPO $18.01\% \to 38.30 \pm 1.15\%$ (peak $40.22\%$ at $\beta=1$ step~300), and SC $13.44\% \to 32.58 \pm 4.14\%$ ($34.64 \pm 2.63\%$ for $\beta_{\text{KL}} \ge 0.06$), collapsing $7\times 10 = 70$-pair combined format/prose/unclosed losses from $45.6\% \to \mathbf{6.3\%}$ ($93.7\%$ residual losses are genuine wrong-entity errors) and again isolating $\beta_{\text{KL}}=0.01$ ($23.15\%$, McNemar $p < 10^{-4}$) as the sole severe reasoning-compression regime.
    \item \textbf{Complete 10-vs.-7 exact token separation on MuSiQue M2 and $3.4\times$ semantic-slope flattening.} Every SC final ($955$--$1{,}191$ exact tokens; mean $1{,}041 = 976\text{ think} + 66\text{ ans}$) spends fewer tokens than every DPO final ($1{,}238$--$1{,}310$; mean $1{,}274 = 1{,}073 + 201$, $-18.3\%$, exact Mann--Whitney $p = 1.0 \times 10^{-4}$) and Base ($1{,}355$, $-23.2\%$), with $-67.2\%$ shorter visible answers because SC obeys concise-span formatting cleanly while Base/DPO prepend conversational preambles. Four of six SC finals with $\beta_{\text{KL}} \ge 0.06$ match Base M2 ($p \ge 0.105$; $\beta_{\text{KL}}=0.08$ at $37.30\%$, $p=1.000$ in $1{,}060$ tokens), and M2 lifts SC $\beta_{\text{KL}} \ge 0.06$ MuSiQue retention from $83.6\% \to \mathbf{92.3\%}$ of Base while flattening the semantic-distance slope $3.4\times$ ($+3.4 \to +1.0\text{ pp}/+0.10\text{ sim}$, $r=+0.61, p=0.0019 \to r=+0.32, p=0.129$---statistically flat, mirroring Qwen3's $\beta_{\text{KL}} \in [0.06, 0.20]$ operating zone).
\end{enumerate}

\clearpage
\section{Case II: Cross-Judge Validation (\texttt{gemini-4-carbon} vs.\ \texttt{claude-opus-4-8})}
\label{app:hs2_cross_judge}

To verify that our Case~II open-ended findings do not depend on a single LLM judge family, we re-evaluated the \emph{exact same saved greedy generations} ($T=0$, thinking enabled, no system prompt, thinking traces stripped) with a second frontier judge from a distinct provider family, \texttt{gemini-4-carbon}~\cite{gemini4carbon} (\texttt{thinkingLevel=LOW}), across \textbf{44 trained runs plus both untrained bases (222 checkpoints total)} on all three open-ended suites (HelpSteer2 held-out $N=351$ in both orders, MT-Bench $80\times 2$ turns, and AlpacaEval~2.0 $N=805$):
(i)~on \texttt{Qwen3-1.7B}, all 9 DPO runs ($\beta \in [0.001, 1]$) and 18 CSS Self-Critic runs spanning $\beta_{\text{KL}} \in [0.01, 0.10]$ (3 seeds each at $0.01, 0.03, 0.05$; 1 seed each at $0.04, 0.06$; 5 seeds at $0.08$; 2 seeds at $0.10$; 164 checkpoints plus Base, matching the exact runs in Table~\ref{tab:hs2_scoreboard}; the later $\beta_{\text{KL}} \in \{0.20, 0.30\}$ and extra $0.04$/$0.06$ seeds were judged by \texttt{claude-opus-4-8} only); and
(ii)~on \texttt{Gemma-4-E2B-it}, all 17 trained runs (7 DPO runs $\beta \in [0.001, 1]$ and all 10 CSS Self-Critic runs $\beta_{\text{KL}} \in [0.01, 0.5]$; 58 checkpoints including Base, $100\%$ overlap with Appendix~\ref{app:hs2_gemma}).
Because both judges score identical response files, inference token counts and preference-classifier accuracies are unchanged; all score differences isolate judge-family sensitivity.

\begin{figure}[htbp]
\centering
\includegraphics[width=\textwidth]{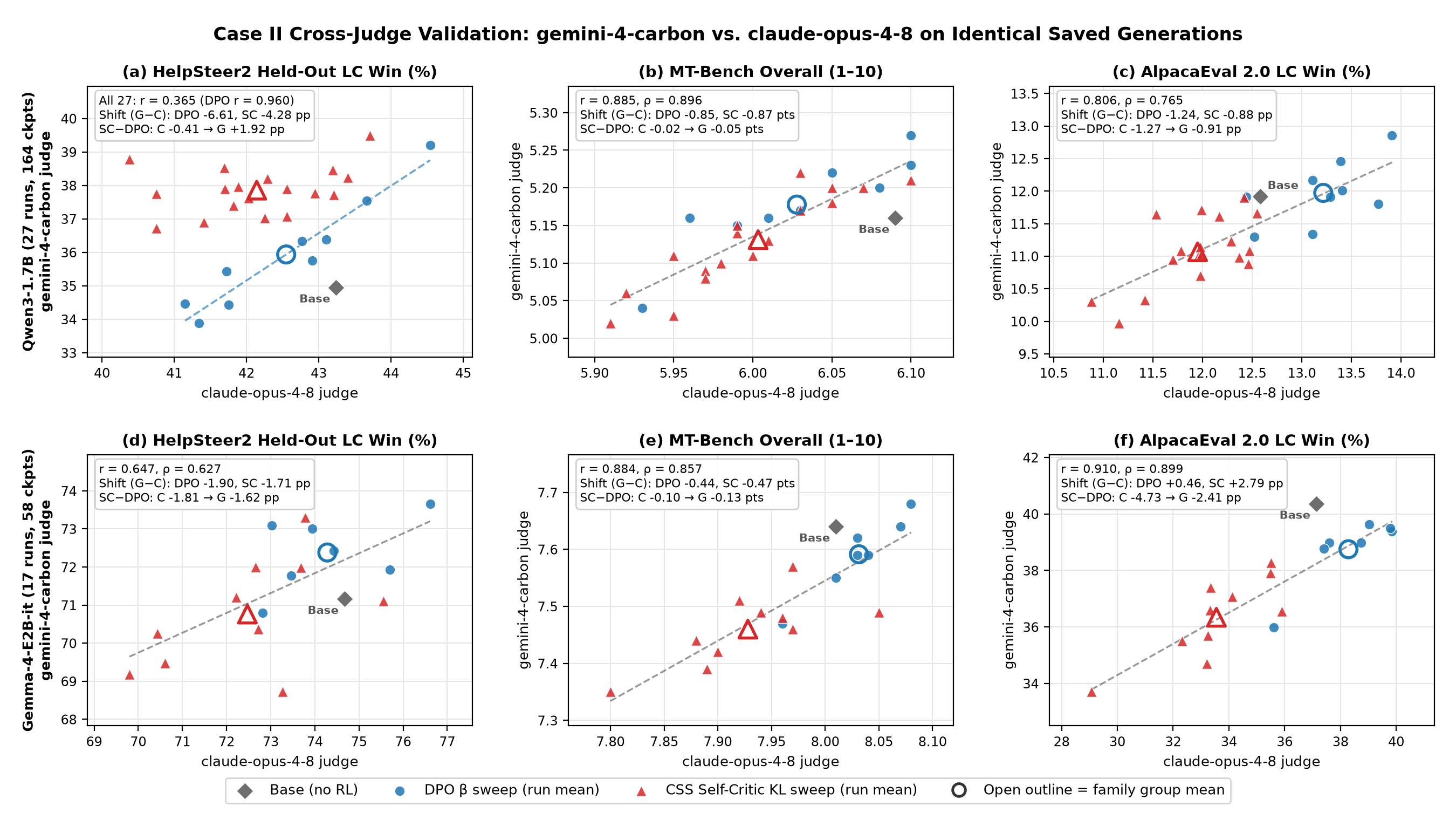}
\caption{\textbf{Case~II cross-judge agreement: \texttt{gemini-4-carbon} vs.\ \texttt{claude-opus-4-8} on identical saved generations} across \texttt{Qwen3-1.7B} (top row: 27 matched trained runs / 164 checkpoints + Base) and \texttt{Gemma-4-E2B-it} (bottom row: all 17 trained runs / 58 checkpoints + Base). Each marker is a run's checkpoint mean (open outlines = DPO and Self-Critic family means; gray diamond = Base; dashed line = OLS trend across trained runs, or within-DPO fit $r=0.960$ in panel~a). Both judges correlate strongly on MT-Bench ($r=0.885$ / $0.884$) and AlpacaEval~2.0 LC ($r=0.806$ / $0.910$), while \texttt{gemini-4-carbon} shifts \texttt{Qwen3-1.7B} Self-Critic upward by $+2.33\text{ pp}$ relative to DPO on HelpSteer2 LC (panel~a), placing all 18/18 Self-Critic runs above Base.}
\label{fig:hs2_cross_judge}
\end{figure}

\begin{table}[htbp]
\centering
\caption{\textbf{Cross-judge summary across both Case~II backbones and all three open-ended benchmarks} (\texttt{claude-opus-4-8} [C] vs.\ \texttt{gemini-4-carbon} [G] on identical saved generations). Correlations (Pearson $r$, Spearman $\rho$) are computed across trained run means ($n=27$ on \texttt{Qwen3-1.7B}, $n=17$ on \texttt{Gemma-4-E2B-it}); $\Delta_{\text{G}-\text{C}}$ reports the mean judge shift (Gemini minus Claude); $p$-values are two-sided run-level permutation tests (100,000 draws) on $\text{SC}-\text{DPO}$.}
\label{tab:hs2_cross_judge_summary}
\vspace{4pt}
\resizebox{\textwidth}{!}{%
\begin{tabular}{llcccccc}
\toprule
\textbf{Backbone} & \textbf{Benchmark} & \textbf{Rank Agreement} & \textbf{Base} & \textbf{DPO Mean} & \textbf{SC Mean} & \textbf{$\text{SC}-\text{DPO}$ (Opus 4.8)} & \textbf{$\text{SC}-\text{DPO}$ (Gemini 4)} \\
 & & $r$ / $\rho$ (within-DPO $r$) & C $\to$ G ($\Delta$) & C $\to$ G ($\Delta$) & C $\to$ G ($\Delta$) & diff ($p$) & diff ($p$) \\
\midrule
\multirow{3}{*}{\shortstack[l]{\texttt{Qwen3-1.7B}\\($n=27$: 9 DPO,\\18 SC; 164 ckpts)}}
 & HelpSteer2 LC (\%) & 0.365 / 0.324 (0.960) & 43.24 $\to$ 34.95 ($-$8.29) & 42.55 $\to$ 35.94 ($-$6.61) & 42.14 $\to$ \textbf{37.86} ($-$4.28) & $-$0.41 pp ($p=0.335$) & \textbf{$+$1.92 pp ($p=0.0003$)} \\
 & MT-Bench (1--10) & \textbf{0.885} / \textbf{0.896} (0.901) & 6.09 $\to$ 5.16 ($-$0.93) & 6.03 $\to$ 5.18 ($-$0.85) & 6.00 $\to$ 5.13 ($-$0.87) & $-$0.02 pts ($p=0.311$) & $-$0.05 pts ($p=0.085$) \\
 & AlpacaEval 2.0 LC (\%) & \textbf{0.806} / 0.765 (0.596) & 12.58 $\to$ 11.92 ($-$0.66) & 13.22 $\to$ 11.97 ($-$1.24) & 11.95 $\to$ 11.07 ($-$0.88) & $-$1.27 pp ($p=10^{-5}$) & $-$0.91 pp ($p=0.0002$) \\
\midrule
\multirow{3}{*}{\shortstack[l]{\texttt{Gemma-4-E2B-it}\\($n=17$: 7 DPO,\\10 SC; 58 ckpts)}}
 & HelpSteer2 LC (\%) & 0.647 / 0.627 (0.495) & 74.67 $\to$ 71.16 ($-$3.51) & 74.28 $\to$ 72.38 ($-$1.90) & 72.47 $\to$ 70.76 ($-$1.71) & $-$1.81 pp ($p=0.040$) & $-$1.62 pp ($p=0.023$) \\
 & MT-Bench (1--10) & \textbf{0.884} / \textbf{0.857} (0.971) & 8.01 $\to$ 7.64 ($-$0.37) & 8.03 $\to$ 7.59 ($-$0.44) & 7.93 $\to$ 7.46 ($-$0.47) & $-$0.10 pts ($p=0.0027$) & $-$0.13 pts ($p=0.0015$) \\
 & AlpacaEval 2.0 LC (\%) & \textbf{0.910} / \textbf{0.899} (0.880) & 37.13 $\to$ 40.36 ($+$3.23) & 38.29 $\to$ 38.75 ($+$0.46) & 33.55 $\to$ 36.34 ($+$2.79) & $-$4.73 pp ($p=0.0001$) & $-$2.41 pp ($p=0.0033$) \\
\bottomrule
\end{tabular}%
}
\end{table}

\begin{table}[htbp]
\centering
\caption{\textbf{Per-$\beta_{\text{KL}}$ matched cross-judge comparison on \texttt{Qwen3-1.7B}} (exact same 27 trained runs + Base = 164 checkpoints; means over runs within each group). Every CSS Self-Critic KL level beats both Base and the DPO mean on HelpSteer2 LC and MT-Bench Coding under \texttt{gemini-4-carbon}.}
\label{tab:hs2_cross_judge_kl}
\vspace{4pt}
\resizebox{\textwidth}{!}{%
\begin{tabular}{lc|cc|cc|cc|c}
\toprule
 & & \multicolumn{2}{c|}{\textbf{HelpSteer2 LC (\%)}} & \multicolumn{2}{c|}{\textbf{MT-Bench (1--10)}} & \multicolumn{2}{c|}{\textbf{AlpacaEval 2.0 LC (\%)}} & \textbf{MT-Bench Coding} \\
\textbf{Group} & \textbf{Runs} & Opus 4.8 & Gemini 4 & Opus 4.8 & Gemini 4 & Opus 4.8 & Gemini 4 & Gemini 4 (range) \\
\midrule
Base \texttt{Qwen3-1.7B} & 1 & 43.24 & 34.95 & 6.09 & 5.16 & 12.58 & 11.92 & 3.75 \\
DPO $\beta \in [0.001, 1]$ & 9 & 42.55 & 35.94 & 6.03 & \textbf{5.18} & \textbf{13.22} & \textbf{11.97} & 4.03 (3.88--4.15) \\
\midrule
SC $\beta_{\text{KL}}=0.01$ & 3 & 41.38 & 37.71 & 5.94 & 5.07 & 11.15 & 10.20 & 4.45 (4.39--4.49) \\
SC $\beta_{\text{KL}}=0.03$ & 3 & \textbf{42.67} & 37.52 & 6.01 & 5.13 & 12.04 & 11.26 & 4.39 (4.31--4.45) \\
SC $\beta_{\text{KL}}=0.04$ (Seed 1) & 1 & 40.75 & 37.76 & 5.97 & 5.08 & 11.98 & 10.70 & \textbf{4.49} \\
SC $\beta_{\text{KL}}=0.05$ & 3 & 42.22 & \textbf{38.72} & 6.03 & 5.16 & 12.14 & 11.36 & 4.39 (4.26--4.62) \\
SC $\beta_{\text{KL}}=0.06$ (Seed 1) & 1 & 41.41 & 36.89 & 5.99 & 5.14 & 12.37 & 10.98 & 4.41 \\
SC $\beta_{\text{KL}}=0.08$ & 5 & 42.56 & 37.95 & \textbf{6.04} & 5.17 & 11.95 & 11.31 & 4.47 (4.37--4.57) \\
SC $\beta_{\text{KL}}=0.10$ & 2 & 42.39 & 37.58 & 5.97 & 5.09 & 12.51 & 11.27 & 4.40 (4.24--4.56) \\
\midrule
\textit{All matched SC ($\beta_{\text{KL}} \le 0.10$)} & \textit{18} & \textit{42.14} & \textit{\textbf{37.86}} & \textit{6.00} & \textit{5.13} & \textit{11.95} & \textit{11.07} & \textit{\textbf{4.43} (4.24--4.62)} \\
\bottomrule
\end{tabular}%
}
\end{table}

Figure~\ref{fig:hs2_cross_judge} and Tables~\ref{tab:hs2_cross_judge_summary}--\ref{tab:hs2_cross_judge_kl} establish four cross-judge conclusions:
\begin{enumerate}[leftmargin=1.8em]
    \item \textbf{Strong cross-judge ranking agreement with predictable scale offsets.} Across the 27 matched \texttt{Qwen3-1.7B} runs, \texttt{gemini-4-carbon} correlates closely with \texttt{claude-opus-4-8} on MT-Bench ($r=0.885$, $\rho=0.896$; within-DPO $r=0.901$, within-SC $r=0.879$) and AlpacaEval~2.0 LC ($r=0.806$, $\rho=0.765$), applying a nearly constant strictness offset on MT-Bench ($-0.85$ pts on DPO vs.\ $-0.87$ pts on SC) that leaves the $\text{SC}-\text{DPO}$ contrast virtually unchanged ($-0.02 \to -0.05$ pts, statistically matched under both judges) while confirming DPO's edge on AlpacaEval~2.0 LC ($-1.27 \to -0.91\text{ pp}$, $p \le 0.0002$). On \texttt{Gemma-4-E2B-it} ($n=17$), both judges agree strongly across all three benchmarks ($r=0.910$ AlpacaEval~2.0 LC, $r=0.884$ MT-Bench, $r=0.647$ HelpSteer2 LC).
    \item \textbf{On \texttt{Qwen3-1.7B} HelpSteer2 LC, \texttt{gemini-4-carbon} rewards Self-Critic's conciseness more strongly than \texttt{claude-opus-4-8}.} Under \texttt{claude-opus-4-8}, the 18 matched Self-Critic runs sit statistically tied with DPO on checkpoint-averaged HelpSteer2 LC ($42.14\%$ vs.\ $42.55\%$, $-0.41\text{ pp}$, $p=0.335$, both slightly below Base $43.24\%$). Under \texttt{gemini-4-carbon}, Base drops $-8.29\text{ pp}$ ($43.24\% \to 34.95\%$) and DPO drops $-6.61\text{ pp}$ ($42.55\% \to 35.94\%$), whereas Self-Critic drops only $-4.28\text{ pp}$ ($42.14\% \to 37.86\%$)---a \textbf{$+2.33\text{ pp}$ relative shift favoring Self-Critic's $15$--$17\%$ shorter responses}. As a result, \textbf{all 18/18 Self-Critic runs beat Base} ($36.72$--$39.50\%$ vs.\ $34.95\%$) and Self-Critic significantly beats DPO overall ($+1.92\text{ pp}$, $p=0.00033$, led by $\beta_{\text{KL}}=0.05$ Seed~2 at $39.50\%$ mean vs.\ best DPO $39.21\%$ at $\beta=0.01$, and $\beta_{\text{KL}}=0.03$ Seed~2 hitting $42.96\%$ at step~315). The lower pooled correlation on Qwen3 HelpSteer2 LC ($r=0.365$) arises specifically from this between-family shift rather than evaluation noise: within the 9 DPO runs alone, both judges correlate at \textbf{$r=0.960$} (dashed blue fit in Figure~\ref{fig:hs2_cross_judge}a).
    \item \textbf{Judge-invariant 18/18 MT-Bench Coding separation on \texttt{Qwen3-1.7B}.} Mirroring the \texttt{claude-opus-4-8} result (22/22 SC runs at $\beta_{\text{KL}} \le 0.10$ exceeding all 9/9 DPO runs), under \texttt{gemini-4-carbon} \textbf{every single one of the 18 Self-Critic runs ($4.24$--$4.62$, mean $4.43$) beats all 9/9 DPO runs ($3.88$--$4.15$, mean $4.03$) and Base ($3.75$)}---complete non-overlapping separation (exact two-sided Mann--Whitney $p = 2/\binom{27}{9} = 4.3 \times 10^{-7}$), verifying that critic-only GRPO's coding transfer is genuine rather than a judge artifact.
    \item \textbf{Cross-vendor symmetry on \texttt{Gemma-4-E2B-it} rules out single-vendor judge bias.} Evaluating a Google backbone (\texttt{Gemma-4-E2B-it}) under both an Anthropic judge (\texttt{claude-opus-4-8}) and a Google judge (\texttt{gemini-4-carbon}) preserves every qualitative conclusion of Appendix~\ref{app:hs2_gemma}. While \texttt{gemini-4-carbon} scores Gemma~4 higher on AlpacaEval~2.0 LC ($+0.46\text{ pp}$ DPO, $+2.79\text{ pp}$ SC, halving the $\text{SC}-\text{DPO}$ gap from $-4.73$ to $-2.41\text{ pp}$), it grades Gemma~4 stricter on MT-Bench ($-0.44$ to $-0.47$ pts) and HelpSteer2 LC ($-1.71$ to $-1.90\text{ pp}$), preserves DPO's modest open-ended quality edge across all three benchmarks ($p \le 0.023$), and reproduces the same high-$\beta_{\text{KL}}$ recovery pattern ($\beta_{\text{KL}} \in [0.1, 0.5]$ reaching $71.11$--$73.31\%$ HelpSteer2 LC, $7.49$--$7.57$ MT-Bench, and $36.55$--$38.27\%$ AlpacaEval~2.0 LC at $10.3$--$11.5\%$ shorter visible answers).
\end{enumerate}

\clearpage
\section{Case III: Additional MuSiQue 8k Figures and Setup}
\label{app:musique_extra}

\begin{figure}[htbp]
\centering
\includegraphics[width=\textwidth]{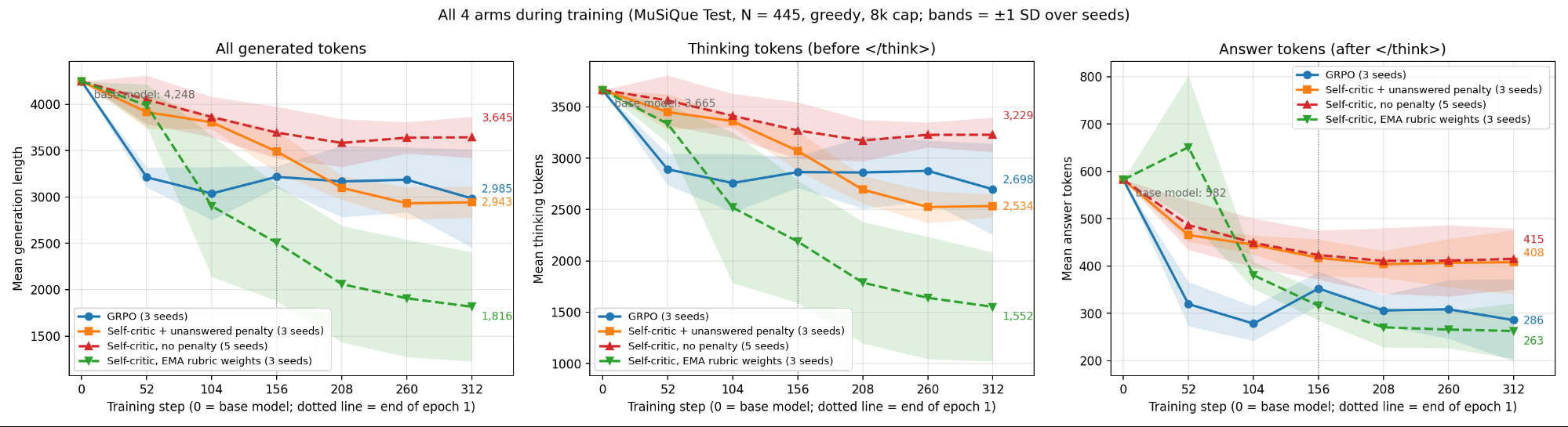}
\caption{\textbf{In-domain MuSiQue Test token decomposition across training} ($N=445$, greedy, 8k cap; bands = $\pm$1 SD over seeds): all generated tokens (left), thinking tokens before \texttt{</think>} (middle), and visible-answer tokens after \texttt{</think>} (right). Both \texttt{pen} and \texttt{sc} preserve $408$--$415$ visible-answer tokens versus $286$ for GRPO.}
\label{fig:musique_indomain_decomp}
\end{figure}

\begin{figure}[htbp]
\centering
\includegraphics[width=\textwidth]{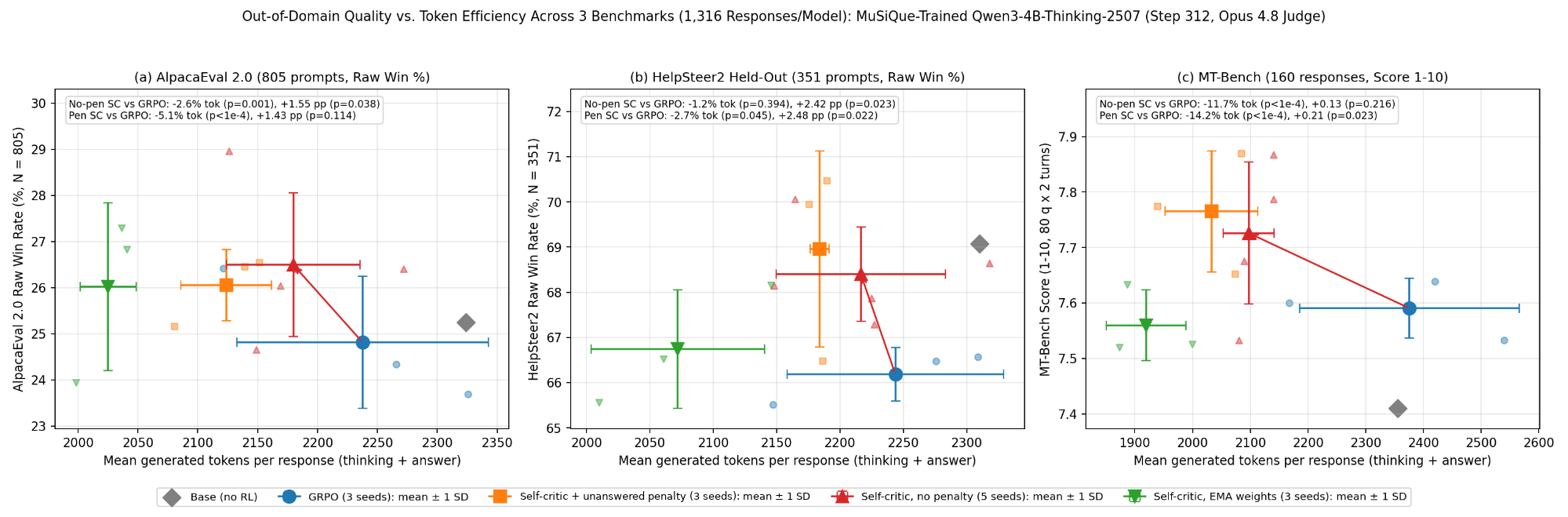}
\caption{\textbf{Out-of-domain Raw Win \% and MT-Bench score vs.\ inference tokens} (companion to Figure~\ref{fig:musique_ood_pareto_lc}; step 312, Opus~4.8 judge, 1,316 responses/model; up-left is better).}
\label{fig:musique_ood_pareto_raw}
\end{figure}

\begin{figure}[htbp]
\centering
\includegraphics[width=\textwidth]{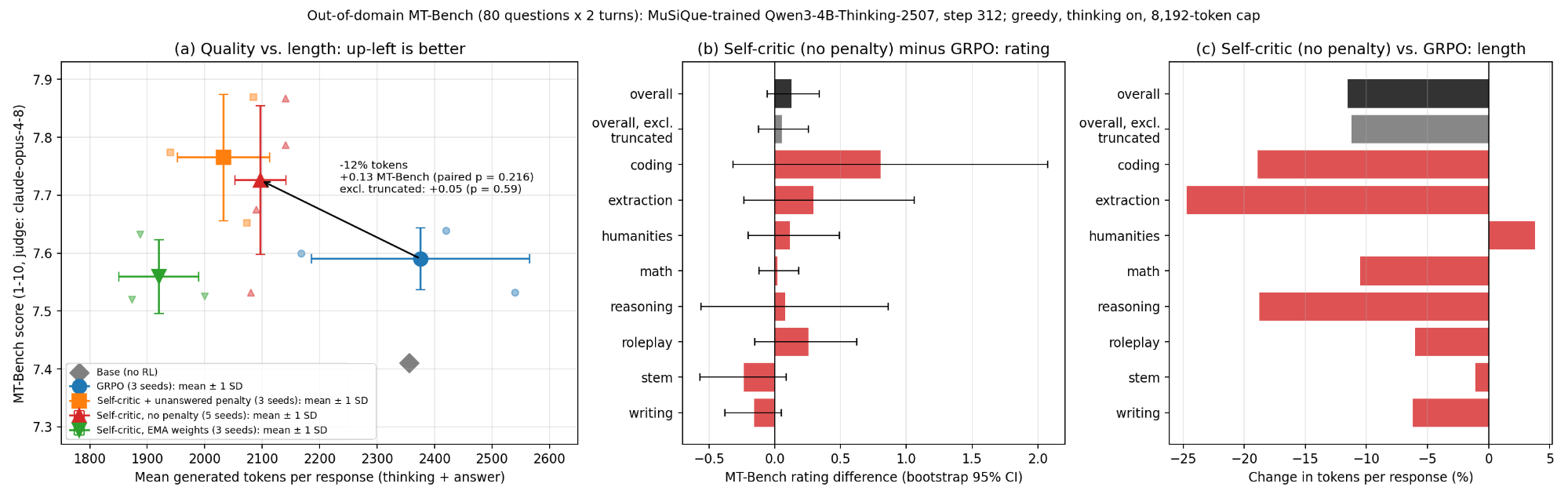}
\caption{\textbf{Out-of-domain MT-Bench category breakdown} (step 312, greedy, thinking on, 8,192-token cap). (a)~Overall score vs.\ mean generated tokens; (b)~No-penalty SC minus GRPO rating difference by category (95\% bootstrap CIs); (c)~percentage change in inference tokens per response by category, showing the largest reductions in extraction ($-25\%$), coding ($-19\%$), and reasoning ($-19\%$).}
\label{fig:musique_ood_mtbench_breakdown}
\end{figure}

Table~\ref{tab:musique_8k_registry} summarizes the four training arms and 14 RL runs in the budget-matched 8,192-token MuSiQue study of Sections~\ref{sec:musique_8k}--\ref{sec:musique_ood} (8$\times$H100 80GB, $\text{lr}=10^{-6}$, batch $64 \times 8$, low-variance KL penalty $\beta_{\text{KL}}=0.001$, 2 epochs $= 312$ steps). Figures~\ref{fig:musique_indomain_decomp}--\ref{fig:musique_ood_mtbench_breakdown} provide the in-domain thinking-vs.-answer token trajectories, the raw-win-rate OOD Pareto frontier, and the per-category MT-Bench rating and token-length breakdowns.

\begin{table}[htbp]
\centering
\caption{\textbf{Case~III 8,192-token MuSiQue training arms and seed replicates} (14 RL runs; replicates within each arm vary only the data-shuffling random seed).}
\label{tab:musique_8k_registry}
\vspace{4pt}
\resizebox{\textwidth}{!}{%
\begin{tabular}{>{\raggedright\arraybackslash}p{0.24\textwidth}>{\raggedright\arraybackslash}p{0.56\textwidth}>{\raggedright\arraybackslash}p{0.18\textwidth}}
\toprule
\textbf{Arm} & \textbf{Key Configuration (beyond common 8k settings)} & \textbf{Replicates} \\
\midrule
GRPO (\texttt{grpo}) & Outcome-only exact-match GRPO, 8,192-token response budget & 3 (Seeds 1--3) \\
SC + penalty (\texttt{pen}) & Joint Self-Critic ($\alpha=0.5$), R7A checklist, unanswered gating, alias critic labels, class-balanced advantages, $p_{\text{fp}}=1.0$, $r_{\text{unans}}=-0.1$ & 3 (Seeds 1--3) \\
SC, no penalty (\texttt{sc}) & Same as \texttt{pen} except $r_{\text{unans}}=0.0$ & 5 (Seeds 1--5) \\
SC, EMA (\texttt{ema}) & Joint Self-Critic ($\alpha=0.5$), 6-rubric default QA prompt with online correlation EMA weights, unanswered gating, alias critic labels, class-balanced advantages, $r_{\text{unans}}=-0.1$ & 3 (Seeds 1--3) \\
\bottomrule
\end{tabular}%
}
\end{table}

\clearpage
\section{Case I: Cross-Model Check on \texttt{Qwen3-4B}}
\label{app:math_q4b}

We repeated the Case~I math study on \texttt{Qwen/Qwen3-4B}~\cite{qwen3} (thinking mode on) with the data, 80 steps, $16 \times 8$ layout, LoRA (rank~64, $\alpha=128$), learning rate ($10^{-5}$ with cosine decay), KL ($\beta_{\text{KL}}=0.1$), and length limits of Section~\ref{sec:math_setup}, training GRPO and our label-free grader-only method with 3 seeds each and grading strictly as for \texttt{Qwen3-1.7B}.

\begin{table}[htbp]
\centering
\caption{\texttt{Qwen/Qwen3-4B}, same recipe as \texttt{Qwen3-1.7B} (80 steps), final step-80 checkpoint, strict grading (last \texttt{\textbackslash boxed\{\}}); AIME avg@12, HMMT avg@12, and MPFG avg@16 mean $\pm$ SD over 3 training seeds (untrained: one model). Bottom rows: paired bootstrap 95\% intervals over problems ($^{*}$interval excludes zero).}
\label{tab:q4b_main}
\vspace{4pt}
\small
\begin{adjustbox}{max width=\textwidth}
\begin{tabular}{lccccc}
\toprule
\textbf{Method} & \textbf{GT labels?} & \textbf{AIME 24--26 (90)} & \textbf{AIME 24+25 (60)} & \textbf{HMMT 2025 (30)} & \textbf{MPFG 2025+2026 (38)} \\
\midrule
Untrained & -- & 66.67 & 68.61 & 45.00 & 71.71 \\
GRPO & Yes & 67.47\,{\scriptsize$\pm$1.10} & 69.44\,{\scriptsize$\pm$0.64} & 43.33\,{\scriptsize$\pm$2.10} & 69.96\,{\scriptsize$\pm$2.03} \\
\textbf{Ours} (grader training) & No & \textbf{69.88}\,{\scriptsize$\pm$0.57} & \textbf{72.08}\,{\scriptsize$\pm$0.28} & 43.52\,{\scriptsize$\pm$1.12} & 70.18\,{\scriptsize$\pm$1.58} \\
\midrule
Ours $-$ Untrained & -- & $+3.21^{*}$ {\scriptsize$[+1.11, +5.43]$} & $+3.47^{*}$ {\scriptsize$[+1.11, +6.25]$} & $-1.48$ {\scriptsize$[-4.44, +1.76]$} & $-1.54$ {\scriptsize$[-3.67, +0.55]$} \\
Ours $-$ GRPO & -- & $+2.41^{*}$ {\scriptsize$[+1.08, +3.77]$} & $+2.64^{*}$ {\scriptsize$[+0.88, +4.58]$} & $+0.19$ {\scriptsize$[-1.48, +1.57]$} & $+0.22$ {\scriptsize$[-1.64, +1.97]$} \\
\bottomrule
\end{tabular}
\end{adjustbox}
\end{table}

\begin{table}[htbp]
\centering
\caption{\texttt{Qwen/Qwen3-4B} across all three checkpoint choices (step~80 / AIME26-picked / AMC23-picked), mean over 3 training seeds. Bottom rows: Ours $-$ Untrained and Ours $-$ GRPO in pp ($^{*}$paired bootstrap 95\% interval over problems excludes zero).}
\label{tab:q4b_picks}
\vspace{4pt}
\small
\begin{adjustbox}{max width=\textwidth}
\begin{tabular}{lcccc}
\toprule
\textbf{Method} & \textbf{AIME 24--26 (90)} & \textbf{AIME 24+25 (60)} & \textbf{HMMT 2025 (30)} & \textbf{MPFG 2025+2026 (38)} \\
\midrule
Untrained & 66.67 & 68.61 & 45.00 & 71.71 \\
GRPO & 67.47 / 68.24 / 67.25 & 69.44 / 70.46 / 69.03 & 43.33 / 43.06 / 44.26 & 69.96 / 68.70 / 68.86 \\
\textbf{Ours} (grader training) & \textbf{69.88} / \textbf{69.17} / \textbf{69.23} & \textbf{72.08} / \textbf{71.25} / \textbf{70.93} & 43.52 / \textbf{45.46} / 44.35 & 70.18 / 70.89 / 68.75 \\
\midrule
Ours $-$ Untrained & $+3.21^{*}$ / $+2.50^{*}$ / $+2.56^{*}$ & $+3.47^{*}$ / $+2.64^{*}$ / $+2.31^{*}$ & $-1.48$ / $+0.46$ / $-0.65$ & $-1.54$ / $-0.82$ / $-2.96^{*}$ \\
Ours $-$ GRPO & $+2.41^{*}$ / $+0.93$ / $+1.98^{*}$ & $+2.64^{*}$ / $+0.79$ / $+1.90^{*}$ & $+0.19$ / $+2.41$ / $+0.09$ & $+0.22$ / $+2.19$ / $-0.11$ \\
\bottomrule
\end{tabular}
\end{adjustbox}
\end{table}

\paragraph{Results.} Without ground-truth labels, our method significantly improves AIME 2024--2026 accuracy on \texttt{Qwen3-4B} over both the untrained model ($+3.21$ pp, $[+1.11, +5.43]$) and ground-truth GRPO ($+2.41$ pp, $[+1.08, +3.77]$) at step~80, and also significantly beats both at the held-out AMC23-picked checkpoint ($69.23\%$ vs.\ $66.67\%$ and $67.25\%$, $+2.56$ and $+1.98$ pp; Table~\ref{tab:q4b_picks}). At the AIME26-picked checkpoint, our method ($69.17\%$) significantly beats the untrained model ($+2.50$ pp, $[+0.49, +4.60]$) and matches ground-truth GRPO without labels ($68.24\%$, $+0.93$ pp, $[-0.06, +1.94]$). The same pattern holds on held-out AIME 2024+2025. Because \texttt{Qwen3-4B} starts much stronger than \texttt{Qwen3-1.7B} ($66.67\%$ vs.\ $41.30\%$ on AIME 24--26; $45.00\%$ vs.\ $24.44\%$ on HMMT~25; $71.71\%$ vs.\ $41.94\%$ on MPFG~38), the AIME gains are smaller ($+2.41$ vs.\ $+5.86$ pp over GRPO). Importantly, even on HMMT~2025 and MPFG 2025+2026 where neither method improves over the untrained model, our label-free method matches the quality of ground-truth GRPO ($43.52\%$ vs.\ $43.33\%$ on HMMT~25 and $70.18\%$ vs.\ $69.96\%$ on MPFG~38 at step~80; never significantly worse at any checkpoint choice) without using any reference answers. On AMC~23 (40 problems) and MATH-500 (500 problems), \texttt{Qwen3-4B} already starts above $95\%$ ($96.56\%$ and $95.40\%$), so all methods stay near ceiling ($96.98\%$--$97.71\%$ on AMC~23 and $95.07\%$--$95.60\%$ on MATH-500) with no significant differences.

\clearpage
\section{Case I: Cross-Model Check on \texttt{Qwen3-8B}}
\label{app:math_q8b}

We repeated the Case~I math study on \texttt{Qwen/Qwen3-8B}~\cite{qwen3} (thinking mode on) with the data, 80 steps, $16 \times 8$ layout, LoRA (rank~64, $\alpha=128$), learning rate ($10^{-5}$ with cosine decay), KL ($\beta_{\text{KL}}=0.1$), and length limits of Section~\ref{sec:math_setup}, training GRPO and our label-free grader-only method with 3 seeds each and grading strictly (last \texttt{\textbackslash boxed\{\}}) at $T=1.0$, as for \texttt{Qwen3-1.7B} and \texttt{Qwen3-4B}.

\begin{table}[htbp]
\centering
\caption{\texttt{Qwen/Qwen3-8B}, same recipe as \texttt{Qwen3-1.7B} and \texttt{Qwen3-4B} (80 steps), final step-80 checkpoint, strict grading (last \texttt{\textbackslash boxed\{\}}); AIME avg@12, HMMT avg@12, and MPFG avg@16 mean $\pm$ SD over 3 training seeds (untrained: one model). Bottom rows: paired bootstrap 95\% intervals over problems ($^{*}$interval excludes zero). \texttt{AIME 24+25 (60)} is never used for checkpoint selection.}
\label{tab:q8b_main}
\vspace{4pt}
\small
\begin{adjustbox}{max width=\textwidth}
\begin{tabular}{lccccc}
\toprule
\textbf{Method} & \textbf{GT labels?} & \textbf{AIME 24--26 (90)} & \textbf{AIME 24+25 (60)} & \textbf{HMMT 2025 (30)} & \textbf{MPFG 2025+2026 (38)} \\
\midrule
Untrained & -- & 70.00 & 71.25 & 43.89 & 68.59 \\
GRPO & Yes & 70.59\,{\scriptsize$\pm$0.88} & 71.99\,{\scriptsize$\pm$1.71} & 44.72\,{\scriptsize$\pm$1.00} & 69.57\,{\scriptsize$\pm$0.16} \\
\textbf{Ours} (grader training) & No & 70.06\,{\scriptsize$\pm$1.73} & 71.53\,{\scriptsize$\pm$2.64} & 41.94\,{\scriptsize$\pm$2.94} & \textbf{69.74}\,{\scriptsize$\pm$0.92} \\
\midrule
Ours $-$ Untrained & -- & $+0.06$ {\scriptsize$[-1.73, +1.94]$} & $+0.28$ {\scriptsize$[-1.76, +2.41]$} & $-1.94$ {\scriptsize$[-5.00, +1.20]$} & $+1.15$ {\scriptsize$[-1.48, +4.17]$} \\
Ours $-$ GRPO & -- & $-0.52$ {\scriptsize$[-2.07, +0.96]$} & $-0.46$ {\scriptsize$[-2.45, +1.44]$} & $-2.78^{*}$ {\scriptsize$[-5.28, -0.37]$} & $+0.16$ {\scriptsize$[-1.97, +2.58]$} \\
\bottomrule
\end{tabular}
\end{adjustbox}
\end{table}

\begin{table}[htbp]
\centering
\caption{\texttt{Qwen/Qwen3-8B} across all three checkpoint choices (step~80 / AIME26-picked / AMC23-picked), mean over 3 training seeds. Checkpoint picks: GRPO Seed~1 (step~20 / step~75), Seed~2 (step~75 / step~80), Seed~3 (step~25 / step~80); Ours Seed~1 (step~15 / step~35), Seed~2 (step~40 / step~55), Seed~3 (step~65 / step~80). Bottom rows: Ours $-$ Untrained and Ours $-$ GRPO in pp ($^{*}$paired bootstrap 95\% interval over problems excludes zero).}
\label{tab:q8b_picks}
\vspace{4pt}
\small
\begin{adjustbox}{max width=\textwidth}
\begin{tabular}{lcccc}
\toprule
\textbf{Method} & \textbf{AIME 24--26 (90)} & \textbf{AIME 24+25 (60)} & \textbf{HMMT 2025 (30)} & \textbf{MPFG 2025+2026 (38)} \\
\midrule
Untrained & 70.00 & 71.25 & 43.89 & 68.59 \\
GRPO & 70.59 / 70.59 / 70.49 & 71.99 / 71.85 / 72.41 & 44.72 / 45.93 / 45.19 & 69.57 / 70.12 / 70.29 \\
\textbf{Ours} (grader training) & 70.06 / \textbf{71.17} / \textbf{71.20} & 71.53 / \textbf{72.41} / \textbf{73.19} & 41.94 / 44.35 / 43.43 & \textbf{69.74} / \textbf{70.61} / 70.29 \\
\midrule
Ours $-$ Untrained & $+0.06$ / $+1.17$ / $+1.20$ & $+0.28$ / $+1.16$ / $+1.94$ & $-1.94$ / $+0.46$ / $-0.46$ & $+1.15$ / $+2.03$ / $+1.70$ \\
Ours $-$ GRPO & $-0.52$ / $+0.59$ / $+0.71$ & $-0.46$ / $+0.56$ / $+0.79$ & $-2.78^{*}$ / $-1.57$ / $-1.76$ & $+0.16$ / $+0.49$ / $+0.00$ \\
\bottomrule
\end{tabular}
\end{adjustbox}
\end{table}

\paragraph{Results.} On \texttt{Qwen3-8B}, the untrained model already starts higher than \texttt{Qwen3-4B} on AIME ($70.00\%$ vs.\ $66.67\%$ on AIME~24--26) and near ceiling on AMC~23 ($97.81\%$) and MATH-500 ($95.60\%$). Under the same 80-step recipe, neither ground-truth GRPO nor our label-free grader training improves significantly over the untrained model on AIME ($70.59\%$ and $70.06\%$ vs.\ $70.00\%$ at step~80), HMMT~2025 ($44.72\%$ and $41.94\%$ vs.\ $43.89\%$), or MPFG~2025+2026 ($69.57\%$ and $69.74\%$ vs.\ $68.59\%$).

Importantly, even though our method does not improve over the untrained \texttt{Qwen3-8B} baseline on these benchmarks, it \textbf{matches ground-truth GRPO without using any ground-truth labels}: on AIME~24--26 and AIME~24+25, our method is statistically indistinguishable from GRPO at all three checkpoint choices ($-0.52$ to $+0.71$~pp on AIME~24--26; $-0.46$ to $+0.79$~pp on AIME~24+25), and on post-release MPFG~2025+2026 it matches GRPO at every checkpoint ($+0.16$, $+0.49$, and $0.00$~pp). On HMMT~2025 (30 problems), our method is lower than GRPO at step~80 ($-2.78$~pp, $[-5.28, -0.37]$) and statistically indistinguishable at both selected checkpoints ($-1.57$ and $-1.76$~pp). On AMC~23 (40 problems) and MATH-500 (500 problems), all methods remain near ceiling ($95.21\%$--$97.81\%$ on AMC~23 and $95.33\%$--$95.73\%$ on MATH-500) with no significant differences.

\end{document}